\pdfoutput=1
\documentclass[10pt,twocolumn,letterpaper]{article}
\usepackage[letterpaper,top=0.85in,bottom=0.95in,left=0.67in,right=0.67in,columnsep=12pt]{geometry}
\usepackage[T1]{fontenc}
\usepackage{times}
\usepackage{amsmath,amssymb,amsfonts}
\usepackage{graphicx}
\usepackage{placeins}
\usepackage{float}
\usepackage{dblfloatfix}
\usepackage{booktabs}
\usepackage{multirow}
\usepackage{array}
\usepackage[font=small,labelfont=bf,skip=4pt]{caption}
\usepackage[font=footnotesize]{subfig}
\usepackage{capt-of}
\usepackage{algorithmic}
\usepackage{algorithm}
\usepackage{enumitem}
\usepackage{xcolor}
\usepackage{adjustbox}
\usepackage{microtype}
\usepackage{needspace}
\usepackage{titlesec}
\usepackage[numbers,sort&compress]{natbib}
\usepackage{xurl}
\usepackage[colorlinks=true,linkcolor=blue,citecolor=blue,urlcolor=blue]{hyperref}
\hypersetup{pdftitle={A Common Language for Robot Task Comparison: Similarity Metrics Built on Timed Automata},
  pdfauthor={Aditya Narendra, Grik Tadevosyan, Hugo Tadashi Kussaba, Matteo Saveriano, Fares J. Abu-Dakka, Abdalla Swikir}}
\titleformat{\section}{\large\bfseries}{\thesection}{0.6em}{}
\titleformat{\subsection}{\normalsize\bfseries}{\thesubsection}{0.6em}{}
\titlespacing*{\section}{0pt}{1.6ex plus 0.6ex minus 0.3ex}{0.8ex plus 0.2ex}
\titlespacing*{\subsection}{0pt}{1.3ex plus 0.5ex minus 0.2ex}{0.6ex plus 0.2ex}
\renewcommand{\floatpagefraction}{0.85}
\renewcommand{\dbltopfraction}{0.8}

\newcommand{\preprintnote}[1]{\begingroup\renewcommand{\thefootnote}{}\footnotetext{#1}\endgroup}

\begin{document}

\twocolumn[{%
\begin{center}
{\LARGE\bfseries A Common Language for Robot Task Comparison:\\[2pt] Similarity Metrics Built on Timed Automata\par}
\vskip 1.1em
{\large \mbox{Aditya Narendra$^{1,*}$},\quad \mbox{Grik Tadevosyan$^{1,*}$},\quad \mbox{Hugo Tadashi Kussaba$^{2}$},\\[3pt]
\mbox{Matteo Saveriano$^{3}$},\quad \mbox{Fares J.~Abu-Dakka$^{4}$},\quad \mbox{Abdalla Swikir$^{1}$}\par}
\vskip 0.5em
{\small $^{1}$Mohamed bin Zayed University of Artificial Intelligence (MBZUAI)\qquad $^{2}$University of Bras\'{\i}lia\par
$^{3}$University of Trento\qquad $^{4}$New York University Abu Dhabi (NYUAD)\par}
\end{center}
\vskip 0.4em
\begin{center}
\begin{minipage}{0.9\textwidth}
\small
\textbf{Abstract.}
Checking a rollout against a demonstration, a simulator against the real robot, or one controller against another means comparing two task executions. This comparison relies on success labels, which hide how the executions differ, or on signal distances, whose scale changes with every task. We propose timed automata as a common language for it. Each execution becomes a one-clock timed automaton built from its multimodal signals: locations are the observed task phases, edges are detected events, a clock carries the phase durations, and locations store physical features. Two automata are compared with seven bounded similarity metrics covering state correspondence, labels, timing, physical features, transitions, structure, and a fixed-weight composite, on one scale for every task. Each score is a deterministic computation on the recorded signals that takes milliseconds and needs no video, model query, or learned detector. The scores quantify how tasks differ across simulators, embodiments, and controllers, and similarity to one successful reference verifies task completion. Using only 131 references, we verify 469 real and 2,200 simulated executions from two robots and five simulators, covering manipulators and mobile, legged, aerial, and underwater robots, with over 99\% accuracy, ahead of signal baselines and a vision-language judge on held-out executions.

\end{minipage}
\end{center}
\vskip 1.4em
}]
\preprintnote{$^{*}$Equal contribution.}
\preprintnote{Code: \url{https://github.com/Ozzey/Automata}. Project page: \url{https://ozzey.github.io/papers/automata/}.}
\preprintnote{This work has been submitted to the IEEE for possible publication. Copyright may be transferred without notice, after which this version may no longer be accessible.}
\section{Introduction}
\label{sec:introduction}
\begin{figure*}[t]
    \centering
    \includegraphics[width=0.86\textwidth]{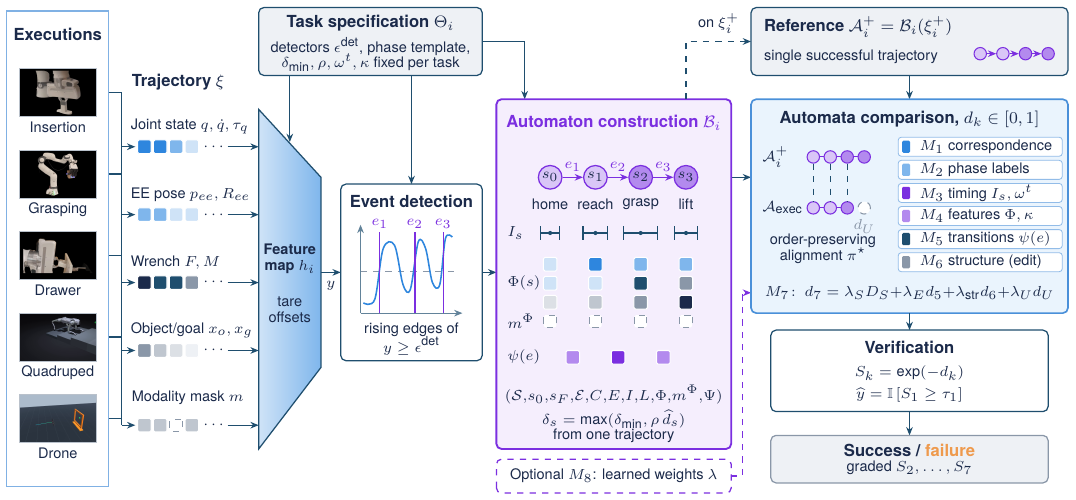}\\[0.4ex]
    \includegraphics[width=0.92\textwidth]{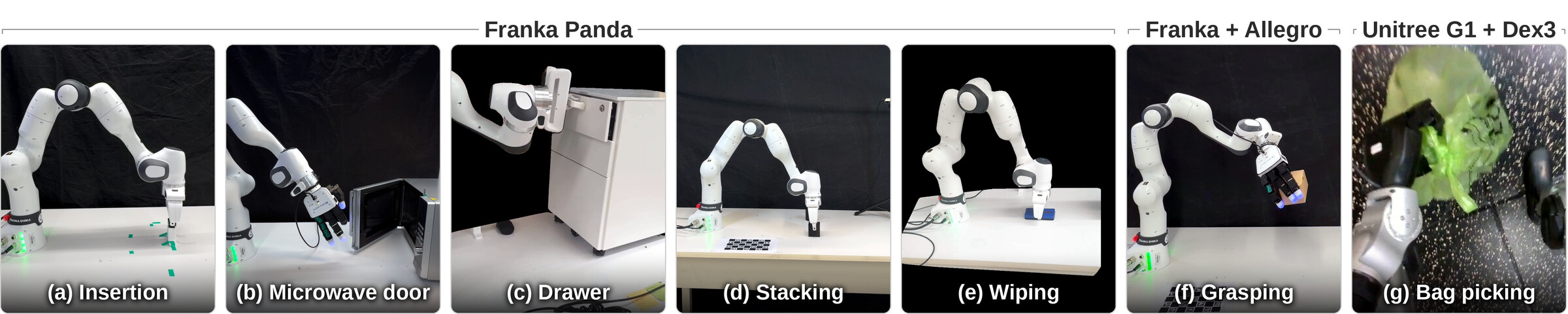}
    \caption{Top: overview of the proposed approach. Executions become timed automata, two automata are compared with the similarity metrics $M_1$--$M_8$, and the similarity to one successful reference decides task completion; every block is a fixed computation on the recorded signals, so the same execution always gives the same automaton and the same scores.
    Bottom: real-robot environments, grouped by robot (reaching is not shown); (g) is
    the view from the G1's head camera.}
    \label{fig:framework_overview}\label{fig:real_environments}
\end{figure*}

Robotic task execution proceeds through ordered phases, e.g., approach, contact,
alignment, interaction, and release in manipulation, whose sequence, duration, and physical
effect determine completion. Such executions are compared all the
time: an attempt with a successful one, a simulated run with its real
counterpart, one controller or embodiment with another. A final pose can hide an incorrect orientation or an unfinished interaction.
Executions with similar end-effector poses can therefore have different
physical outcomes, particularly when an interaction terminates prematurely.
The two obvious comparisons each miss part of this: direct trajectory distances are sensitive to speed and
geometry, and their scale changes with every task and robot, while symbolic labels alone do not establish the forces, moments,
or task progress realized during execution. Hence, a reliable comparison must
connect what the robot was expected to do with what physically occurred,
in terms that keep their meaning from one task and robot to the next. No
such common language exists yet.

The comparison studied most is that of an attempt with a successful execution, i.e., task verification, and its tools show why. Current approaches typically learn decision functions from demonstrations or rely on large foundation models. However, learned monitors generally require extensive failure-training examples or an additional collection of successful rollouts to fit a classifier, reward model, success distribution, or calibration band. Alternatively, large language or vision-language models such as GPT-4~\cite{OpenAI2023GPT4}, Gemini~\cite{GeminiTeam2023}, and Claude~\cite{Anthropic2024Claude3} can reason about failures~\cite{Liu2023REFLECT,Guan2024TaskSuccess}, but they introduce severe computational delays, demand continuous video streams, and struggle to guarantee the detection of subtle physical failures (e.g., an applied grasp without sufficient force). Either way, the result is a verdict tied to one task and one trained model: it does not say how two executions differ, and it does not carry over to another task, robot, or simulator.

We propose timed automata as this common language
(Fig.~\ref{fig:framework_overview}). We encode each execution as a timed automaton built from its own signals and compare two executions through their automata: which phases they share, how long each phase lasted, and what physical effect it had. Seven
bounded scores compare state correspondence, labels, timing, physical
features, transition conditions, structure, and their composite, and an
optional eighth score, the composite with learned weights, completes the set.
Because every score lies in the same interval and is built from the same
components, a value is read on the same scale for a drone landing as for a peg
insertion. One set of scores therefore compares an attempt with a reference,
two tasks with each other, and the same task across simulators, embodiments,
and controllers. Every comparison uses the available physical measurements rather than vision-language inference or policy confidence, so it is deterministic, runs on the signals that the robot already logs,
and needs no expensive foundation-model inference on a video stream.

The most direct use of this language is task verification: we verify completion by the similarity of an execution to one successful \textit{reference}. The state correspondence ($M_1$), which we call the structural similarity, is the completion
check, whereas the graded scores quantify how and how much an execution differs from
the reference and support interpretable decisions. The central advantage is a training-free verifier constructed from exactly one successful reference, together with a short task specification of predicates and physical tolerances, set once per task. No model is trained on failure examples or on extra successful rollouts. Symbolic phase labels, physical signals, and automaton structure jointly expose missing phases, timing deviations, and, where interaction is measured, insufficient interaction without learning a new monitor. These features lead to an extremely efficient verifier that runs in milliseconds per execution
(Section~\ref{subsec:baselines}). %

Evaluation spans both real-robot and simulation experiments across
manipulation, navigation, and locomotion tasks. Real-world experiments are
conducted with the Franka manipulator on manipulation tasks and
use public recordings~\cite{GenON2026G1Dex3Trash} of the G1 humanoid on a trash-bag picking task. Simulation experiments use five simulators:
Isaac Sim \cite{NVIDIAIsaacSim,NVIDIA2025IsaacLab} (with the OceanSim
BlueROV2 model \cite{Song2025OceanSim} for underwater navigation), MuJoCo
\cite{Todorov2012MuJoCo}, Gym-PyBullet-Drones \cite{Panerati2021GymPybulletDrones}
and PyFlyt \cite{Tai2023PyFlyt} (both built on PyBullet \cite{Coumans2016PyBullet}),
and Unity \cite{Juliani2018Unity}. 
Every task is recorded in up to three scenarios, i.e., start and goal configurations, each with its own successful reference; the thresholds are chosen on the first scenario and the other two are held out. In total, 131 references, one per scenario, verify the other 2,669 executions without training a monitor.
The real-robot environments are shown in
Fig.~\ref{fig:real_environments} (bottom), and the simulators,
embodiments, and tasks in Section~\ref{subsec:sim_setup}. On the held-out scenarios the completion check is right for more than 99\% of the executions, and Section~\ref{sec:experiments} reports what the graded scores add on top of that verdict and how tasks compare across simulators, embodiments, and controllers.

The main contributions are summarized as follows:

1)
timed automata as a representation for task similarity:
one automaton per multimodal execution, whose states are the
observed phases, whose transitions are detected events with
their measured evidence, whose clocks carry phase durations,
and whose states store physical features. The result is a deterministic timed automaton,
whose phase word, timed event word, and underlying signals
are the objects over which temporal-logic requirements would 
typically be monitored: sequential ordering rules 
using Linear Temporal Logic on finite traces (LTL$_f$) \cite{DeGiacomoVardi2013LTLf}, time-bounded 
constraints using Metric Temporal Logic (MTL) \cite{Koymans1990MTL}, and continuous 
physical thresholds using Signal Temporal Logic (STL) \cite{MalerNickovic2004Monitoring};

2) seven bounded, reproducible similarity metrics between two timed automata,
on one scale across tasks, robots, simulators, and controllers,
plus an optional learned-weight variant of the composite; %

3) task-completion verification as similarity to exactly one successful
reference per known task instance, without detector training or fitting
success statistics or metric weights from extra demonstrations; %

4) a comparison of task references with the same metrics across simulators,
embodiments, controllers, and tasks;

5) a benchmark of 2,800 executions (131 references and
2,669 labeled successes and failures) on two real robots and five
simulators, in one storage format. %

\section{Related Work}
\label{sec:related}
\subsection{Learned Success and Failure Detection}
Learned monitoring spans few-shot task-success classification
\cite{mohtasib2021}, instruction-conditioned open-vocabulary prediction
\cite{goko2024task}, fault-aware prediction~\cite{Ma2024MultimodalFailure}, and video failure detection using task knowledge
\cite{thoduka2025}. These methods improve the recognition of task outcomes,
but still learn a decision function from demonstrations, annotated
observations, or fault-injection samples.%

Vision-language models broaden the semantic scope of success/failure detection.
SuccessVQA~\cite{Du2023SuccessVQA} formulates task completion as visual
question answering using a pretrained Flamingo model~\cite{Alayrac2022Flamingo} and human reward
annotations. AHA~\cite{Duan2025AHA} extends binary detection to natural-language failure
reasoning from more than 49,000
instruction-tuning pairs across 79 simulated tasks. These approaches offer semantic explanations and transfer across settings, but
rely on learned visual representations rather
than direct comparison with a single physical execution.
Zero-shot judges remain unreliable on physical failures: Sentinel
\cite{Agia2024Sentinel} reports accuracies of 0.40--0.87 for GPT-4o, Gemini,
and Claude video question answering depending on the task, and FailBench
\cite{Navasardyan2026FailBench} finds that no detector exceeds a balanced
accuracy of 0.60 on contact-rich Franka assembly, with a bias toward
predicting success when evidence is ambiguous.

Recent vision-language-action (VLA) systems~\cite{Kawaharuzaka2025} also
incorporate learned monitoring: SAFE~\cite{gu2025safe} reuses
internal VLA features, trains on successful and failed rollouts, and
calibrates decision bands using conformal prediction, so it detects
failures on unseen tasks only after training and calibration on other tasks;
Foresight~\cite{Zhang2026Foresight} uses action-conditioned world-model
latents, VLAConf~\cite{Huang2026VLAConf} learns calibrated task-success
confidence, and FPC-VLA~\cite{YANG2026FPCVLA} adds a vision-language
supervisor trained with failure-prediction and correction data. Semantic
monitoring and action correction do not automatically provide direct
verification of contact-sensitive physical effects.

Avoiding failure examples reduces a different part of the data burden: the
failure-data-free detector of~\cite{Xu2025FAILDetect} calibrates a flow-based
score on successful policy rollouts, which removes labeled failure modes but
not the collection of successes, model fitting, and calibration.
Likewise, Choi and Kim~\cite{Choi2026DistanceAware} combine proprioceptive
state and object-relative geometry in a lightweight temporal model with a
rollout-calibrated prediction band. This avoids visual appearance but
still learns a trajectory model from calibration rollouts. Geometric
proximity alone also cannot establish orientation, contact force, or applied
moment, which motivates explicit orientation measurements  and,
where interaction is measured, force and moment evidence.
Self-supervised reward learning reduces manual supervision but does not
remove learning: PROGRESSOR~\cite{Ayalew2025PROGRESSOR} estimates task
progress from videos with a reward model pretrained on about 1.29 million
EPIC-KITCHENS frames and refines it during online reinforcement learning,
and this progress estimate is a reward for training a policy, not a completion
check for a recorded execution.

Two other tools, temporal alignment and symbolic structure, touch
the same problem without learning a monitor: dynamic time warping~\cite{SakoeChiba1978} aligns multivariate signals under
speed variation but does not specify phase completion or contact
requirements, finite-state and skill or symbol models provide reusable task
structure~\cite{Niekum2015IJRR,Konidaris2012IJRR,Konidaris2018JAIR}, and
VLA-SP~\cite{Zhang2026VLASP} checks symbolic plans against a Planning Domain Definition Language (PDDL) domain. Yet a
valid plan does not establish that its execution produced the required contact
force, orientation history, or sustained physical effect.

\subsection{Execution Monitoring from Robot Signals}
Execution monitoring from robot signals usually learns a model of
nominal behavior and flags deviations from it. Several detectors illustrate this. Park et
al.~\cite{Park2016ICRA} fit a hidden Markov model (HMM) to about twenty nominal
manipulation runs and threshold its progress-dependent likelihood. In
later work, Park et al.~\cite{Park2018LSTMVAE} train a long short-term memory (LSTM) variational
autoencoder that scores the
reconstruction likelihood of multimodal force, sound, and kinematic signals.
This detector has become the standard learned baseline. Brockmann et
al.~\cite{Brockmann2024voraus} propose a normalizing-flow detector
and compare it with learned baselines on their voraus-AD
dataset. Force signatures aligned to one
successful assembly and classified with a support vector machine (SVM) detect assembly failures from
about ten successes and ten failures~\cite{Rodriguez2010Force}; warped
distances to a barycenter of a few nominal cycles detect anomalies of
repetitive robot motions~\cite{Lacoquelle2024WETSAND}; and per-skill force
models learned from six demonstrations monitor hierarchical
tasks~\cite{Willibald2025IJRR}. Closest to the single-reference setting,
Azzalini et al.~\cite{Azzalini2020HMM} fit one HMM to a single nominal run
and one to each new run and compare them with a bounded Hellinger distance.
None of these detectors was designed to verify completion of a known
task from exactly one reference with a threshold that transfers to new start
and goal configurations, and their scores are not bounded across tasks. In Section~\ref{subsec:baselines}, we adapt the single-reference HMM distance of~\cite{Azzalini2020HMM} and, as a supervised baseline, the classifier of~\cite{Rodriguez2010Force} to this setting, and compare them against our approach.

\subsection{Timed Automata, Temporal Logic, and Runtime Verification}
Timed automata have also been learned for anomaly detection in production
systems. BUTLA, OTALA, and the ANODA detectors~\cite{Maier2015Thesis} learn a
timed automaton from many normal cycles and reject a run with an unknown
event or a timing outside the learned interval, and HyBUTLA
\cite{Niggemann2012HyBUTLA} adds a model of the continuous signals in each
state.
They return a Boolean anomaly decision from many cycles, whereas we build
an automaton from each single execution and grade its similarity to one
reference with bounded metrics. STL offers another route:
formulas can be fitted to one trace~\cite{Asarin2011PSTL} or learned from
normal and anomalous traces~\cite{Kong2017TAC} and monitored either for
Boolean satisfaction~\cite{MalerNickovic2004Monitoring} or through their
robustness~\cite{FainekosPappas2009TCS,DonzeMaler2010Robust}, at the price of a formula
written or searched for each task. Conformance distances between
signals~\cite{Abbas2014Conformance,Deshmukh2017Skorokhod} and between timed
words or automata~\cite{Chatterjee2014EditDistance,Asarin2018Distance}
measure how far two behaviors lie apart in time and value, whereas our scores
grade two executions phase by phase.

Runtime monitors address robotic safety and temporal requirements
\cite{Desai2017RuntimeVerification,Zudaire2021AssumptionMonitoring,Pek2023SpaTiaL},
and SafeManip~\cite{huang2026} evaluates finite-trace safety properties.
Temporal logic has long specified robot missions~\cite{KressGazit2009TRO}.
Runtime verification of LTL and timed LTL on finite prefixes of a
run~\cite{Bauer2011RV} and LTL on finite traces~\cite{DeGiacomoVardi2013LTLf}
give such properties a finite-trace semantics.
Our objective is complementary: we encode each observed execution as a
timed automaton~\cite{AlurDill1994}, whose states represent phases and
physical features, transitions observed events, and clocks duration, in the
sense of timed-system verification~\cite{Behrmann2004UPPAAL}, and compare it
with one successful reference of the same known task, returning continuous
similarity with phase-level physical evidence
(Section~\ref{sec:problem_formulation}).

\section{Problem Formulation}
\label{sec:problem_formulation}
\begin{table*}[t]
\centering
\caption{The metrics: what each compares, its inputs, when it is
not applicable, and its fixed decision threshold.}
\label{tab:metrics}
\resizebox{\textwidth}{!}{%
\begin{tabular}{llp{5.2cm}p{4.2cm}p{2.6cm}c}
\toprule
\textbf{Metric} & \textbf{Name} & \textbf{Compares} & \textbf{Inputs} & \textbf{Not applicable when} & $\boldsymbol{\tau}$ \\
\midrule
$M_1$ & State correspondence & order-preserving alignment of the phase sequences & phase labels & -- & 0.90 \\
$M_2$ & Symbolic label & active phase labels over the normalized task time & phase labels, durations & -- & 0.80 \\
$M_3$ & Timing & clock bands of matched phases, weighted by timing relevance & phase durations, $\rho$, $\delta_{\min}$, $\omega^t$ & reference has no timed phase & 0.70 \\
$M_4$ & Physical feature & phase features $\Phi(s)$ against fixed tolerances; unmatched phases count 1 & speed, force, moment, displacement, exit pose, tilt, $\kappa^{\phi}$ & -- & 0.70 \\
$M_5$ & Transition and guard & event types and measured signatures $\psi(e)$ of matched transitions & event labels, $\psi(e)$, $\kappa^{G}$ & no transition in either automaton & 0.70 \\
$M_6$ & Structural & edit distance of the phase sequences & phase labels & -- & 0.90 \\
$M_7$ & Composite & $\lambda$-weighted $D_S$, $d_5$, $d_6$, $d_U$ over the applicable terms & all of the above, fixed $\alpha$, $\lambda$ & -- & 0.80 \\
$M_8$ & Composite, learned weights & as $M_7$ with $\lambda$ fit by cross-validation & all of the above, labeled executions & -- & 0.70 \\
\bottomrule
\end{tabular}
}
\end{table*}
In our setting, the robot attempts to perform a task $T$, and, during the execution, we collect a task trajectory 
$\xi=\{x(t_k)\}_{k=0}^{N}$, where $x(\cdot)$ is the 9-tuple (multimodal observation)
\begin{equation}
x(t)\!=\!\big[q(t),\dot q(t),\tau_q(t),p_{ee}(t),R_{ee}(t),F(t),M(t),x_o(t),x_g\big].
\label{eq:robot_state}
\end{equation}
In \eqref{eq:robot_state}, $q$, $\dot q$, and $\tau_q$ are joint position, velocity,
and torque; $p_{ee}$ and $R_{ee}$ are the end-effector position and
orientation; and $F\in\mathbb{R}^{3}$ and $M\in\mathbb{R}^{3}$ are the
measured external force and moment. The object or
environment state is $x_o$, always containing the object position $p_o$, and $x_g$ is the task goal.

Let $T_i$ denote a known robotic task (or task scenario, i.e., one start and goal configuration of a task), with  $i=1,\ldots,N_T$, where $N_T$ is the number of
task scenarios in the benchmark,  and let
$\xi_i^{+}$ be its \emph{single} successful reference trajectory. The
reference automaton $\mathcal{A}_i^{+}$ is constructed only from this trajectory:
\begin{equation}
   \mathcal{A}_i^{+}=\mathcal{B}_i(\xi_i^{+}),
    \label{eq:single_reference_automaton}
\end{equation}
where $\mathcal{B}_i$ is the task-specific automaton construction
map. We write $\Theta_i$ and $\mathcal{B}_i$ for
the specification and construction map of the task to which scenario $i$
belongs, shared by all scenarios of that task. In practice, $\Theta_i$ is a
short list of task constants: the predicates that detect the events, the
order of the phases, the tolerances on their durations, and the physical scales
used to compare them (Section~\ref{sec:automata_construction}). It carries the
same information a person would give a video judge, written as numbers. The
detector is the same for every task; $\Theta_i$ only sets the signal, the
threshold, and the hold time of each event.

Each execution is represented by an execution timed automaton
\begin{equation}
    \mathcal{A}=(\mathcal{S},s_0,s_F,\mathcal{E},C,E,I,L,\Phi,m^{\Phi},\Psi),
\label{eq:task_automaton}
\end{equation}
where $\mathcal{S}$ is a finite set of locations (the observed phases), $s_0$ and $s_F$
are the initial and the final location (the first and the last observed
phase), $\mathcal{E}$ is the event alphabet, and the set $C=\{c\}$ contains a single clock $c$.
The timing of the phases is encoded by the set of edges $E$ and the
\emph{clock bands} $I=(I_s)_{s\in\mathcal{S}}$, an indexed family of closed
intervals $I_s\subset\mathbb{R}_{\ge 0}$, where $I_s$ contains the admissible
durations of the phase represented by location $s$ and is defined in
Eq.~\eqref{eq:single_reference_duration_interval}. Each edge $e \in E$ is
assigned an event $\ell^{E}(e)\in \mathcal{E}$ and a clock guard.
Specifically, if $e$ is the edge from $s_a$ to $s_b$, the clock guard is the
condition $c \in I_{s_a}$. When the event $\ell^{E}(e)$ occurs in location
$s_a$ while $c\in I_{s_a}$, the automaton moves along $e$ to $s_b$ and resets
the clock $c$ to $0$, i.e., its reset set is $R(e)=\{c\}$.
Moreover, the clock band $I_{s}$ constrains the duration of phase
$s$ to remain within its tolerated range. The lower bound of $I_{s}$ prevents
the phase from ending too early, and the upper bound, which is also
the invariant of $s$, prevents the phase from being prolonged
beyond a pre-defined tolerance. The final location $s_F$ is exempt
from this duration constraint.
We write \emph{state} for a location when no clock valuation is involved
and \emph{transition} for an edge of $E$. 
Let $\Sigma$ denote the finite alphabet of phase labels induced by
the specification $\Theta_i$. The function $L:\mathcal{S}\to\Sigma$ assigns a
phase label to each location, while $\Phi:\mathcal{S}\to\mathbb{R}^{d_\phi}$
and $m^{\Phi}:\mathcal{S}\to\{0,1\}^{d_\phi}$ map each location to its
physical feature vector and corresponding observation mask, respectively.
$\Psi$ annotates every edge with its measured transition signature $\psi(e)$ and mask $m^{\psi}(e)$. Note that $\Psi$ is evidence recorded with the edge, not a constraint on it.  

Built from one execution, the graph of $\mathcal{A}$ is a simple path from $s_0$ to $s_F$ with one edge per detected phase-starting event, so $\mathcal{A}$ is a deterministic, acyclic real-time automaton~\cite{Dima2001RTA,Verwer2012RTI}, i.e., a one-clock timed automaton~\cite{AlurDill1994} whose clock is reset on every edge, with finite timed words accepted at $s_F$, upper-bound invariants in the sense of~\cite{Behrmann2004UPPAAL}, and labels, features, and signatures that annotate it without affecting its language. 
By construction, every phase duration observed in the source execution satisfies the corresponding clock band of the automaton. Therefore, the automaton accepts the timed word from which it was generated.
The similarity metrics $M_1$--$M_8$ compare the components of two such automata. Table~\ref{tab:metrics} summarizes them, and Section~\ref{sec:task_similarity} defines them.

For every applicable metric $M_k$, $k\in\{1,\ldots,7\}$, let
$d_k(\mathcal{A}_i^+,\mathcal{A}_{\mathrm{exec}})\in[0,1]$ be its distance,
with the reference first, and define
\begin{equation}
    S_k(\mathcal{A}_i^+,\mathcal{A}_{\mathrm{exec}})
    =\exp\!\left[-d_k(\mathcal{A}_i^+,\mathcal{A}_{\mathrm{exec}})\right]
    \in[e^{-1},1].
\label{eq:metric_score_definition}
\end{equation}
The $d_k$ are bounded dissimilarities:
$d_3$, $d_4$, $d_5$, and hence $d_7$ take their tolerances and weights from
the specification $\Theta_i$ of the first argument and are not symmetric in
general. The metric-specific completion decision is
\begin{equation}
    \widehat y_k=
    \mathbb{I}\!\left[S_k(\mathcal{A}_i^+,\mathcal{A}_{\mathrm{exec}})
    \geq\tau_k\right],\qquad k=1,\ldots,7,
\label{eq:verification_decision}
\end{equation}
where $\tau_k$ is the similarity threshold of metric $k$, fixed before
evaluation (Section~\ref{sec:experiments}). Verification is used in the
robotics sense of deciding task completion: an offline check of one finite
recorded execution against one reference, as in offline trace
monitoring, not model checking of a system model. We use the
structural decision $\widehat y_1$
(Section~\ref{sec:task_similarity}) as the completion check, whereas $M_2$--$M_5$ and the
composite $M_7$ grade how and how much an execution differs from the
reference. Under the 0/1 label similarity used in our experiments, $\widehat y_1=1$
means exactly that the execution's phase word lies in the untimed
language of $\mathcal{A}_i^+$, a language-membership test on the reference
automaton; timing is graded rather than tested, since $M_3$ compares the clock
bands of the two automata by their overlap.

\emph{Relation to temporal-logic specification.} The objects that
$\mathcal{A}$ records are those over which temporal-logic requirements are
monitored: its phase word by LTL$_f$~\cite{DeGiacomoVardi2013LTLf}, its timed
event word by MTL, with interval bounds in the role of the clock bands, and
the underlying signals by STL~\cite{MalerNickovic2004Monitoring}, the
temporal logic over real-valued signals. The fixed-threshold events of
Section~\ref{sec:automata_construction} are STL formulas of the form
$\mathbf{G}_{[0,\delta]}\big(f(y)\ge\epsilon\big)$, a threshold on a derived
signal held for a minimum duration $\delta$. Specifically, an event instant is
the first time at which such a formula holds after the preceding event, and an
ordered template of $n$ phases corresponds to the sequential composition
$\varphi_1\wedge\mathbf{F}\big(\varphi_2\wedge\mathbf{F}(\cdots\varphi_n)\big)$.
The reference supplies what a formula would otherwise have to state: the
order of the phases, their durations, and the physical quantities inside them.
The phase-word equality that $\widehat y_1$ tests
(Section~\ref{subsec:m1}), between the execution's label sequence
$\sigma_{\mathrm{exec}}$ and the reference's $\sigma^+=a_1\cdots a_n$, is the
statement that $\sigma_{\mathrm{exec}}$ satisfies the LTL$_f$ formula
$\varphi_{\sigma^+}=a_1\wedge\mathbf{X}\big(a_2\wedge\mathbf{X}(\cdots\wedge
\mathbf{X}(a_n\wedge\neg\mathbf{X}\top)\cdots)\big)$ over the atomic
propositions $\Sigma$, where $\neg\mathbf{X}\top$ marks the last phase. This is
the only temporal-logic property the structural decision checks; the
metrics $M_2$--$M_7$ replace that Boolean verdict with bounded, graded distances
per aspect, which resemble the robust semantics of temporal
logic~\cite{FainekosPappas2009TCS,DonzeMaler2010Robust} in returning a real
number, but measure the dissimilarity to one recorded execution rather than the
distance to the boundary of a formula's satisfaction set.
A task is thus specified by its predicates and tolerances $\Theta_i$ and one
recorded success, not by a formula written per task. Requirements that a
reference cannot express, such as a safety bound that must hold throughout
($\mathbf{G}\,\|F\|\le F_{\max}$ in STL) or a deadline independent of the
reference's own duration ($\mathbf{F}_{[0,D]}\,\mathit{goal}$ in MTL), would
be stated as formulas and monitored on the recorded signal or timed
word of the execution with standard offline
monitors~\cite{MalerNickovic2004Monitoring,DonzeMaler2010Robust,Bauer2011RV},
which is outside the scope of this paper.

\section{Timed-Automata Construction}
\label{sec:automata_construction}
\begin{figure*}[t]
    \centering
    \includegraphics[width=0.94\textwidth]{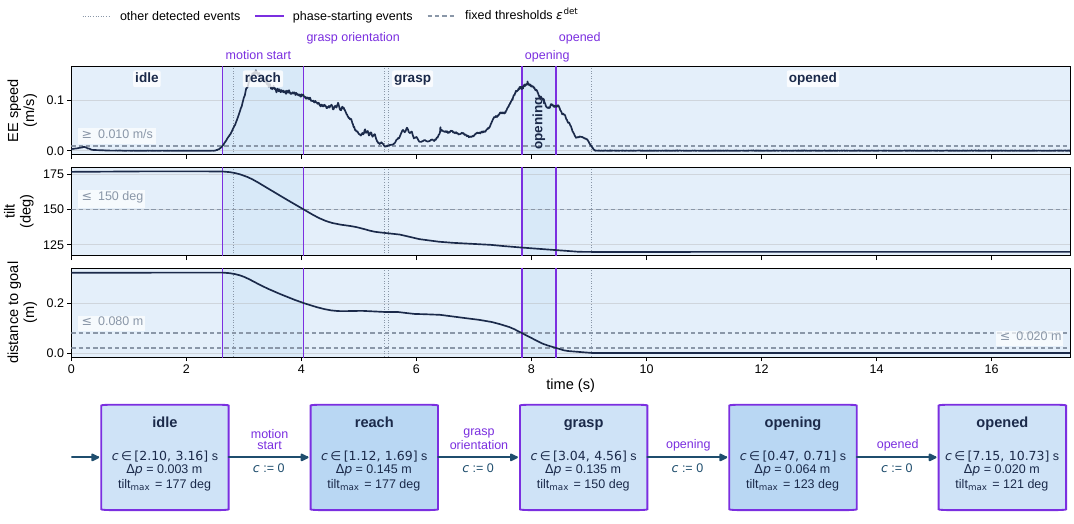}
    \caption{From signals to a timed automaton: the reference
    execution of real drawer opening (scenario~1). Top: end-effector speed,
    tilt, and distance to the goal with the detection thresholds (dashed),
    the detected events (vertical lines), and the phases (bands).
    Bottom: the automaton, one state per observed
    phase with its clock band and physical features, and one transition per
    phase-starting event, which resets the clock.}
    \label{fig:automaton_example}
\end{figure*}
\begin{algorithm}[t]
\caption{Single-Reference Execution Automaton Construction}
\label{alg:construct_automaton}
\begin{algorithmic}[1]
\REQUIRE One trajectory $\xi$; task specification $\Theta_i$ containing event detectors, timing tolerances, timing-relevance weights, and feature and signature scales
\ENSURE Execution automaton $\mathcal{A}=\mathcal{B}_i(\xi)$
\STATE \label{alg:line:sync}Synchronize and filter the signals using fixed task-level preprocessing.
\STATE \label{alg:line:features}Compute the continuous feature signals $y(t)=h_i(x(t))$.
\STATE \label{alg:line:events}Detect event edges and their occurrence times.
\STATE \label{alg:line:segment}Segment the trajectory at the detected event times.
\STATE \label{alg:line:phases}Instantiate only phases supported by observed %
events and assign their labels.
\STATE \label{alg:line:phasedata}Compute each phase duration, clock band from Eq.~\eqref{eq:single_reference_duration_interval}, feature vector, and modality mask.
\STATE \label{alg:line:edges}Add observed transitions, event labels, physical transition signatures, clock guards, and resets.
\RETURN $\mathcal{A}$
\end{algorithmic}
\end{algorithm}
Algorithm~\ref{alg:construct_automaton} summarizes the construction of
an execution automaton from one trajectory. The following subsections explain
its lines.
\subsection{Features, Events, and Segmentation}
Each trajectory, the reference or an execution to be verified (the \textit{query} hereafter), is processed independently.
Figure~\ref{fig:automaton_example} follows one execution through the steps of
this section.
Signals are synchronized and filtered while remaining in physical
units (Algorithm~\ref{alg:construct_automaton}, line~\ref{alg:line:sync});
any normalization uses constants fixed for the task before evaluation and
applied identically to the reference and all queries.
Sensor offsets are removed by subtracting each channel's median
reading over the rest window that precedes the first motion onset (tare).
For a robot that moves from the first sample, the median is taken over a
fixed initial window set in $\Theta_i$. The tare removes an offset without
rescaling and uses no other execution.
A task-specific feature map $h_i$ maps $x(t)$ in
Eq.~\eqref{eq:robot_state} to the features
$y(t)$${}=h_i(x(t))$, extracting the motion, force, object, goal,
effort, and contact signals required by task $T_i$ (line~\ref{alg:line:features}).

Events are detected from threshold crossings or learned boundaries (line~\ref{alg:line:events}).
For example,
\begin{align}
 e_{\mathrm{motion}} &: \|\dot p_{ee}(t)\|\geq\epsilon_v^{\mathrm{det}}, &
 e_{\mathrm{contact}} &: \|F(t)\|\geq\epsilon_F^{\mathrm{det}}, \\
 e_{\mathrm{move}} &: \|\dot p_o(t)\|\geq\epsilon_o^{\mathrm{det}}, &
 e_{\mathrm{goal}} &: \|p_o(t)-p_g\|\leq\epsilon_g^{\mathrm{det}}.
\end{align}
The superscript ``$\mathrm{det}$'' marks detection thresholds: they decide where
the signals are cut into phases, but they are not themselves compared by the
transition metric. An event predicate may be defined on any
signal derived from $x(t)$: the distance to the goal and the fraction of the
initial goal distance covered for navigation and flight, the displacement,
rise, and speed of the object for manipulation, and the height and the tilt of
the base from the vertical for legged robots, and it may include a fixed
task-geometry condition, e.g., contact is admissible only within the object
region. The goal $p_g$ is the target
that the task defines or, where none is given, the final position of the
reference execution, so it is fixed per scenario without any outcome label. Rising
edges are extracted after task-defined
hysteresis and minimum-duration filtering, producing
the timed word $(e_1,t_1),\ldots,(e_K,t_K)$, $0<t_1<\cdots<t_K<T$, of the
execution over $\mathcal{E}$.
The event times divide the trajectory (line~\ref{alg:line:segment}) into
$\mathcal{I}_0=[0,t_1),\ldots,\mathcal{I}_K=[t_K,T]$.
Each nonempty interval receives a phase label such as approach,
contact, alignment, manipulation, release, or goal (line~\ref{alg:line:phases}), and the
sequence of these labels is the phase word $\sigma$ of the execution over
$\Sigma$ (Section~\ref{sec:task_similarity}). A nominal task template
constrains admissible labels and their semantics, but it does not force the
complete successful sequence into every execution: a state is instantiated
only when its supporting %
event is observed. When the template also fixes the phase order,
each phase starts at the first admissible occurrence of its event after the
preceding phase began, which suppresses spurious events from intermittent
sensing, such as tactile contact during free motion, and a missing event ends the sequence. Consequently, later phases are
not instantiated. %
When fixed event thresholds are unavailable, phase boundaries can be learned using
hidden Markov models, switching dynamical systems, or change-point
methods~\cite{Rabiner1989ProcIEEE,Fox2008NIPS,AdamsMacKay2007}.

\subsection{States, Clocks, and Single-Reference Timing Tolerances}

Each detected phase becomes a location, and each phase-starting event an edge
$s_a\xrightarrow{\;\ell^E(e),\;c\in I_{s_a},\;\{c\}\;}s_b$
that carries the signature $\psi(e)$ of
Eq.~\eqref{eq:transition_signature}. A repeated phase becomes a new location,
so the graph stays a simple path.

For a phase $s$ observed in trajectory $\xi$, its duration (line~\ref{alg:line:phasedata}) is
$\widehat d_s(\xi)=t_{\mathrm{exit}}(s)-t_{\mathrm{enter}}(s)$.
A single trajectory provides one observed duration but cannot
estimate the distribution of valid successful durations. Therefore, the clock
interval is formed using a task-defined prior tolerance,
\begin{equation}
\begin{split}
    \delta_{i,s}(\xi)&=\max\!\left(\delta_{\min,i,s},
                         \rho_{i,s}\widehat d_s(\xi)\right),\\
    I_s(\xi)&=\left[
       \max\!\left(0,\widehat d_s(\xi)-\delta_{i,s}(\xi)\right),
       \widehat d_s(\xi)+\delta_{i,s}(\xi)
       \right].
\end{split}
\label{eq:single_reference_duration_interval}
\end{equation}
The parameters $\rho_{i,s}\geq0$ and
$\delta_{\min,i,s}>0$ are fixed per task before evaluation from
sensor resolution or task-level timing tolerance, and $\delta_{\min,i,s}>0$
rules out a zero-width band. Thus $I_s$ is an admissible
clock band imposed by the verifier, not a confidence interval estimated from
multiple demonstrations. The task specification also assigns a timing-relevance
weight $\omega_{i,s}^{t}\in[0,1]$ to each phase. Geometry-dependent
free-space phases such as approach may use $\omega_{i,s}^{t}=0$, whereas
minimum contact, insertion, or sustained-interaction durations use nonzero
weights, so that benign changes in approach duration do not count as
failures.

\subsection{State and Transition Features}
For state $s$ with time interval $\mathcal{I}_s$, define the feature vector of line~\ref{alg:line:phasedata} as
\begin{equation}
\begin{aligned}
\phi(s)=\bigl[
&\bar v_{ee}(s),\bar F(s),F_{\max}(s),\Delta p_{ee}(s),\Delta x_o(s),\bar M(s),\\[-1pt]
&J_M(s),p_{ee}(t_{\mathrm{exit}}),p_o(t_{\mathrm{exit}}),\theta_{\max}(s)
\bigr].
\end{aligned}
\label{eq:state_feature_vector}
\end{equation}
The components are
\begin{align}
    \bar v_{ee}(s)&=\tfrac{1}{\widehat d_s}
        \textstyle\int_{\mathcal{I}_s}\|\dot p_{ee}(t)\|\,\mathrm{dt}, &
    \bar F(s)&=\tfrac{1}{\widehat d_s}
        \textstyle\int_{\mathcal{I}_s}\|F(t)\|\,\mathrm{dt},\\
    \bar M(s)&=\tfrac{1}{\widehat d_s}
        \textstyle\int_{\mathcal{I}_s}\|M(t)\|\,\mathrm{dt}, &
    J_M(s)&=\textstyle\int_{\mathcal{I}_s}\|M(t)\|^2\,\mathrm{dt},
\end{align}
$F_{\max}(s)=\max_{t\in\mathcal{I}_s}\|F(t)\|$,
$\Delta p_{ee}(s)=\|p_{ee}(t_{\mathrm{exit}})-p_{ee}(t_{\mathrm{enter}})\|$, and
$\Delta x_o(s)=\|x_o(t_{\mathrm{exit}})-x_o(t_{\mathrm{enter}})\|$; the
integrals are evaluated numerically from the sampled signals. The exit positions of the tracked frame and of the
object, $p_{ee}(t_{\mathrm{exit}})$ and $p_o(t_{\mathrm{exit}})$, and the
largest tilt $\theta_{\max}(s)$ of the tracked frame from the vertical during
the phase measure where a phase ended relative to the reference. Their
tolerances $\kappa^{\phi}$, used by the feature distance of
Section~\ref{subsec:m4}, are the task's own geometry (goal radius, placement
tolerance, admissible lean). $J_M$ grows with the phase duration, which is
scored separately (Section~\ref{subsec:m3}), so it receives weight zero unless a task states otherwise.
Because the
automaton is built from one trajectory, $\Phi(s)$ is simply the observed
$\phi(s)$; a statistical model of the features, such as a mean and covariance
over several demonstrations, is never needed. Missing modalities are recorded by $m^{\Phi}(s)$ and
are omitted, rather than replaced by a physical zero, during feature
comparison.

For each transition $e$ occurring at time $t_e$, the automaton also
stores an observed physical transition signature $\psi(e)$ (line~\ref{alg:line:edges}), whose components
depend on the task $T_i$. Specifically,
\begin{equation}
\begin{aligned}
\psi(e)=\bigl[
&\|F(t_e)\|,\|M(t_e)\|,v_{xy}(t_e),\Delta z_{ee}(t_e),\\[-1pt]
&\|p_o(t_e)-p_g\|,\|p_{ee}(t_e)-p_g\|
\bigr]_{\mathcal{R}_i^G},
\end{aligned}
\label{eq:transition_signature}
\end{equation}
where $[\,\cdot\,]_{\mathcal{R}_i^{G}}$ denotes the projection onto
the coordinates indexed by
$\mathcal{R}_i^{G}\subseteq\{1,\ldots,6\}$, corresponding to the
quantities relevant to task $T_i$. Here, $v_{xy}$ denotes the horizontal
speed, and $\Delta z_{ee}$ denotes the vertical displacement of the tracked
frame relative to its position at the beginning of the execution. The
signature $\psi(e)$ contains measured transition evidence, whereas the
segmentation thresholds $\epsilon^{\mathrm{det}}$ only locate $t_e$ and are
not compared by $M_5$.

\section{Timed-Automata-Based Task Similarity}
\label{sec:task_similarity}
\begin{figure*}[t]
    \centering
    \includegraphics[width=0.94\textwidth]{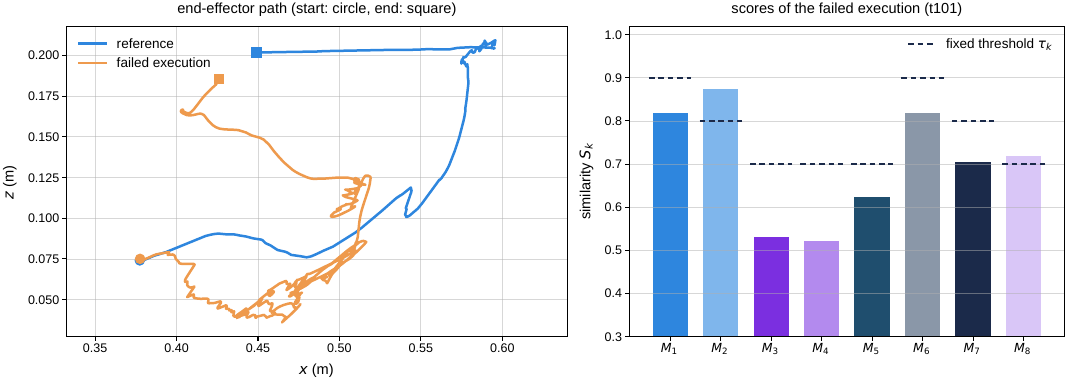}
    \caption{Failed execution of the microwave-door opening task
    (scenario 3, trial 101): end-effector path against the reference (left)
    and its similarity scores (right). The execution reaches the phases idle,
    reach, grasp, and opening but not opened; $M_3$ and $M_4$ are the lowest
    scores, $M_7=0.70$.}
    \label{fig:failure_trajectories}
\end{figure*}
\begin{figure*}[t]
    \centering
    \includegraphics[width=0.94\textwidth]{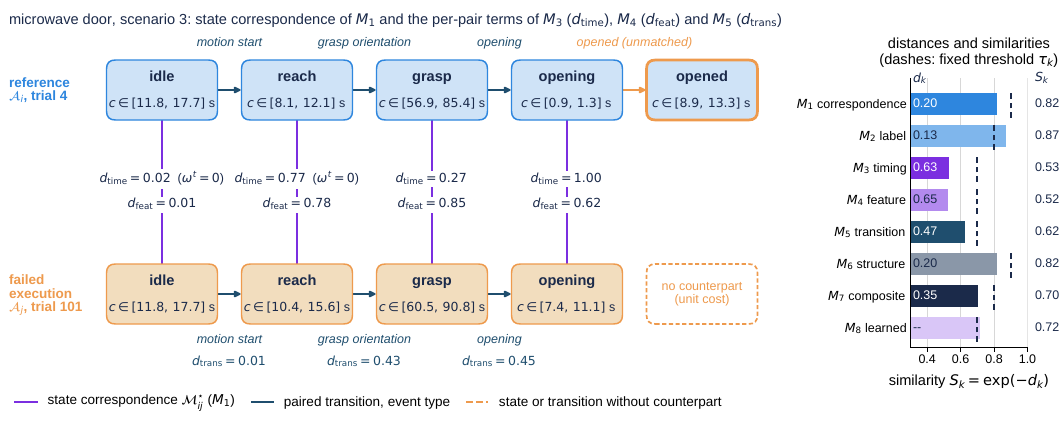}
    \caption{How two automata are compared: the reference of
    microwave-door opening (scenario~3) and the failed execution of
    Fig.~\ref{fig:failure_trajectories}. Vertical lines: the state
    correspondence of $M_1$, annotated with $d_\mathrm{time}$ ($M_3$) and
    $d_\mathrm{feat}$ ($M_4$) of each matched pair; paired transitions
    carry the transition distance of $M_5$; the reference state \emph{opened}
    has no counterpart and counts with unit cost. Right: the distances $d_k$
    and similarities $S_k$ of this pair against the fixed thresholds.}
    \label{fig:comparison_example}
\end{figure*}

Let $\mathcal{A}_i$ and $\mathcal{A}_j$ be two execution automata,
with the reference $\mathcal{A}_i$ first. We assume that tasks are
sequential: exactly one phase is active at every instant, so an execution
visits its phases one after the other. This assumption holds for all tasks of
the benchmark. Tasks with concurrent phases, such as two arms acting in
parallel, are outside the scope of this paper. Under this assumption, we write
the ordered state sequences of the two automata as
$\mathbf{s}_i=(s_{i,1},\ldots,s_{i,n_i})$ and
$\mathbf{s}_j=(s_{j,1},\ldots,s_{j,n_j})$. All distances below are normalized
to $[0,1]$, so their weights have a consistent interpretation
(Table~\ref{tab:metrics}).
Figure~\ref{fig:failure_trajectories} shows the scores of a
failed microwave-door opening execution that is analyzed in
Section~\ref{sec:experiments}, and Fig.~\ref{fig:comparison_example} shows
every quantity of this section on that pair of automata.
\subsection{State Correspondence Between Automata (First Metric, $\mathbf{M}_1$)}
\label{subsec:m1}

Let $\Pi_{ij}$ be the set of one-to-one, order-preserving sequence
alignments. An alignment $\pi\in\Pi_{ij}$ consists of matched state
pairs $\pi_M$, insertions $\pi_I$, and deletions $\pi_D$. The correspondence
cost uses only symbolic phase semantics, so timing and physical evidence are
not counted once during matching and again in their own metrics:
\begin{equation}
\begin{gathered}
c_{\mathrm{corr}}(s_a,s_b)
=1-\operatorname{sim}_{\Sigma}(L_i(s_a),L_j(s_b))\\
\end{gathered}
\label{eq:correspondence_substitution_cost}
\end{equation}
where $\operatorname{sim}_{\Sigma}\in[0,1]$ is a label similarity fixed before evaluation. In all experiments, it is the 0/1 label similarity (one for identical labels, zero otherwise). %
Insertion and deletion each have unit cost. Hence
\begin{equation}
C(\pi)
=\sum_{(s_a,s_b)\in\pi_M}c_{\mathrm{corr}}(s_a,s_b)
+|\pi_I|+|\pi_D|.
\label{eq:alignment_cost}
\end{equation}
The selected alignment is a minimum-cost alignment. Among equal
minima, the one with the largest number of exact-label matches is selected,
and remaining ties are resolved by a fixed lexicographic dynamic-programming
order, so all downstream metrics are deterministic. Let $\pi^\star$ denote
that alignment and $\mathcal{M}_{ij}^\star=\pi_M^\star$ its matched-state set.
The $M_1$ distance is
\begin{equation}
d_1(\mathcal{A}_i,\mathcal{A}_j)
=\frac{C(\pi^\star)}{\max(n_i,n_j,1)}.
\label{eq:m1_distance}
\end{equation}
With the 0/1 label similarity, $C(\pi^\star)$ is the
unit-cost edit distance of the phase-label sequences, so $M_1$ reduces to the structural distance $M_6$
(Eq.~\eqref{eq:structural_edit_distance}). At $\tau_1=0.90$, $S_1\geq0.90$ holds exactly when the phase
sequences are equal, for automata with at most nine phases (since
$d_1\in\{0\}\cup[1/\max(n_i,n_j),1]$ and $e^{-1/9}<0.90$). All 2,669 executions evaluated in this work are in this regime, with at most six phases per automaton.

\subsection{Symbolic Label Distance (Second Metric, $\mathbf{M}_2$)}
\begin{figure*}[t]
    \centering
    \includegraphics[width=0.94\textwidth]{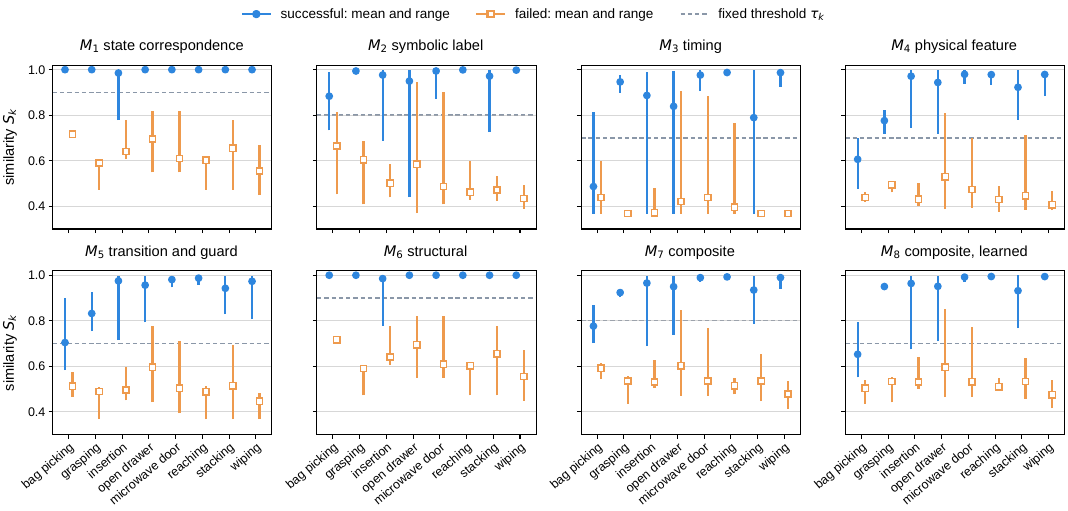}
    \caption{Real robot: mean (marker) and range (bar) of the
    similarity of successful (blue) and failed (orange) executions per task
    for metrics $M_1$--$M_8$; dashed: fixed threshold $\tau_k$ of each metric. The corresponding figures for the simulators are in Appendix~\ref{sec:appendix_classification}.}
    \label{fig:similarity_ranges}
\end{figure*}
Let each automaton lay its phase sequence on its own clock
normalized by the total duration, so that $L_i(u)$ is the label of the phase
active at the fraction $u\in[0,1]$ of execution $i$. The label distance is the
fraction of the normalized execution during which the active labels differ, i.e.,
\begin{equation}
    d_2(\mathcal{A}_i,\mathcal{A}_j)=
    \int_0^1 \mathbb{I}\!\left[L_i(u)\neq L_j(u)\right]\mathrm{du} .
\label{eq:m2_distance}
\end{equation}
Because the clocks are normalized, the pace of an execution does not change
$d_2$. Conversely, a missing, additional, repeated, or substituted phase shifts or changes
the labels and raises it, independently of the correspondence used by
$M_1$.

\subsection{Timing Distance (Third Metric, $\mathbf{M}_3$)}
\label{subsec:m3}
Phase duration is deliberately kept out of the feature vector $\phi$ and scored
only here, so that timing is counted once.

For matched phases, let $I_{s_a}$ and $I_{s_b}$ be the clock bands from
Eq.~\eqref{eq:single_reference_duration_interval}. Define
\begin{equation}
 d_{\mathrm{time}}(s_a,s_b)=1-\frac{|I_{s_a}\cap I_{s_b}|}{|I_{s_a}\cup I_{s_b}|}.
\label{eq:timing_iou_distance}
\end{equation}
Because $\delta_{\min,i,s}>0$, every band has positive length, even
for a phase of zero duration (possible only for a final phase starting at
the last sample, for which $I_s=[0,\delta_{\min,i,s}]$), so the ratio is always defined.
Identical bands give 0 and disjoint bands 1.
The band of the final location $s_F$, which constrains no edge, is
compared in the same way.
The automaton-level timing distance uses only task-semantic phase timing. Let
\begin{equation}
    W_{ij}^{t}=\sum_{(s_a,s_b)\in\mathcal{M}_{ij}^{\star}}
    \omega_{i,s_a}^{t}.
\end{equation}
Then
\begin{equation}
d_3(\mathcal{A}_i,\mathcal{A}_j)=
\left\{
\begin{aligned}
&(W_{ij}^{t})^{-1}
\sum\limits_{(s_a,s_b)\in\mathcal{M}_{ij}^{\star}}
\omega_{i,s_a}^{t}
d_{\mathrm{time}}(s_a,s_b),
\\[-1pt]
&\qquad \text{if } W_{ij}^{t}>0,
\\[4pt]
&1,\qquad \text{if } W_{ij}^{t}=0.
\end{aligned}
\right.
\label{eq:m3_distance}
\end{equation}
A free-space approach phase is excluded unless its duration
is itself a task requirement. The weights are those of the
reference's phases. A timed reference phase without a counterpart does not
enter $d_3$ when another timed phase is matched. However, its absence is penalized by
$d_1$, $d_4$, $d_5$, $d_6$, and $d_U$. Finally, if the reference has no phase with nonzero
$\omega_{i,s}^{t}$, $M_3$ is not applicable and is left out of the composite
(Section~\ref{subsec:m7}).

\subsection{Physical Feature Distance (Fourth Metric, $\mathbf{M}_4$)}
\label{subsec:m4}
For each task and feature coordinate $r$, let
$\kappa_{i,r}^{\phi}>0$ be a fixed physically meaningful tolerance or scale,
such as an acceptable force, velocity, or displacement deviation. It is fixed
before evaluation and is never estimated from the reference--query pair. For a
matched state pair, let $\mathcal{R}_{ab}^{\phi}$ be the coordinates observed
in both states and define
\begin{equation}
    \delta_r^{\phi}(s_a,s_b)=
    \min\!\left(1,
    \frac{|\Phi_{i,r}(s_a)-\Phi_{j,r}(s_b)|}
         {\kappa_{i,r}^{\phi}}
    \right).
\end{equation}
The bounded weighted feature distance is
\begin{equation}
    d_{\mathrm{feat}}(s_a,s_b)=
    \begin{cases}
    \left(
    \dfrac{\sum_{r\in\mathcal{R}_{ab}^{\phi}}
          w_r^{\phi}(\delta_r^{\phi})^2}
         {W_{ab}^{\phi}}
    \right)^{1/2},
    & W_{ab}^{\phi}>0,\\[2ex]
    1,&W_{ab}^{\phi}=0,
    \end{cases}
\label{eq:feature_distance}
\end{equation}
where $w_r^{\phi}\geq0$  and
$W_{ab}^{\phi}=\sum_{r\in\mathcal{R}_{ab}^{\phi}}w_r^{\phi}$ (zero if
$\mathcal{R}_{ab}^{\phi}=\varnothing$). A coordinate observed in only one of
the two states is not compared. If no weighted coordinate is shared, the pair
receives the maximal distance rather than an undefined one. The clipping of $\delta_r^{\phi}$ at one gives $d_{\mathrm{feat}}\in[0,1]$ and prevents a
large disagreement from enlarging its own normalization scale. 
The
execution-level distance is
\begin{equation}
\begin{aligned}
d_4(\mathcal{A}_i,\mathcal{A}_j)&=
\frac{\sum_{(s_a,s_b)\in\mathcal{M}_{ij}^\star}
      d_{\mathrm{feat}}(s_a,s_b)+n_U}
     {|\mathcal{M}_{ij}^\star|+n_U},\\
n_U&=|\mathcal{S}_i|+|\mathcal{S}_j|-2|\mathcal{M}_{ij}^\star|,
\end{aligned}
\label{eq:m4_distance}
\end{equation}
where every unmatched state counts with the maximal distance 1, because a phase that is missing or additional has
no physical evidence that agrees with the reference.
Because $M_4$ compares phase-level end poses, displacements,
tilt, and, where they are measured, forces rather than whole paths, it
separates tasks whose motions look alike: the references of real drawer
and microwave-door opening (scenarios 2 and 3) share the phase sequence
($M_1=M_6=1.00$) but reach a physical-feature similarity of only
0.44--0.51.

\subsection{Transition and Guard Distance (Fifth Metric, $\mathbf{M}_5$)}
 For a matched
transition pair $(e_a,e_b)$, define the event mismatch
\begin{equation}
    d_{\mathrm{event}}(e_a,e_b)
    =\mathbb{I}[\ell_i^E(e_a)\neq\ell_j^E(e_b)],
\end{equation}
where $\ell_{i}^E(e)$ denotes the event type associated with the transition $e$ of robotic task (or task scenario) $i$.
The \emph{guard distance} $d_G$ used in $M_5$ refers to the measured
signature $\psi(e)$ at the instant the edge is taken, not to the clock guard
$c\in I_{s_a}$, which is scored only through $M_3$.
Using fixed task-specific guard scales
$\kappa_{i,r}^{G}>0$ and the coordinates $\mathcal{R}_{ab}^{G}$ observed in
both signatures, define
\begin{equation}
d_G(e_a,e_b)=
\left\{
\begin{aligned}
&0,\quad \text{if }\psi(e_a)=\psi(e_b)=\varnothing,\\[2pt]
&1,\quad
  \begin{gathered}
  \text{if }\mathcal{R}_{ab}^{G}=\varnothing \quad\text{or}\quad \textstyle\sum_{r\in\mathcal{R}_{ab}^{G}}w_r^{G}=0,
  \end{gathered}\\[5pt]
&\begin{gathered}
\dfrac{
  \sum\limits_{r\in\mathcal{R}_{ab}^{G}} w_r^{G}
  \min\!\left(
    1,
    \dfrac{|\psi_r(e_a)-\psi_r(e_b)|}
          {\kappa_{i,r}^{G}}
  \right)}
  {\sum\limits_{r\in\mathcal{R}_{ab}^{G}} w_r^{G}},\\[-2pt]
\text{otherwise}.
\end{gathered}
\end{aligned}
\right.
\label{eq:guard_signature_distance}
\end{equation}
Here, the observed physical transition signature  $\psi$ is restricted to $\mathcal{R}_i^G$, so the
signature is empty when no relevant quantity is observed, and the second case
covers one empty signature and two signatures without a shared coordinate.
Event types define the semantics of the guard signature, so
signatures from different event types are not compared. The bounded
transition-pair distance is
\begin{equation}
d_{\mathrm{trans}}(e_a,e_b)=
\left\{
\begin{aligned}
&1, \quad \text{if}\quad \ell_i^E(e_a)\neq \ell_j^E(e_b),\\[3pt]
&\beta_G d_G(e_a,e_b)+\beta_R d_R(e_a,e_b), ~\text{otherwise.}
\end{aligned}
\right.
\label{eq:trans_distance}
\end{equation}
Here, $d_R(e_a,e_b)$ is the reset-set distance, defined as the Jaccard distance
$1-|R(e_a)\cap R(e_b)|/|R(e_a)\cup R(e_b)|$ (zero if both sets are empty).
Because every edge resets the single clock, $d_R\equiv0$ in all our
experiments. The term is kept for automata with several clocks.
We use $\beta_G=0.75$ and $\beta_R=0.25$, so a pair of edges
with the same event contributes at most $0.75$.

Let $\mathcal{P}_{ij}^E$ be the one-to-one transition pairs induced by
$\mathcal{M}_{ij}^\star$, and let $\mathcal{U}_{ij}^E$ contain transitions
with no counterpart. An unmatched transition has unit cost. Thus
\begin{equation}
d_5(\mathcal{A}_i,\mathcal{A}_j)=
\left\{
\begin{aligned}
&\dfrac{
   \sum\limits_{(e_a,e_b)\in\mathcal{P}_{ij}^E}
   d_{\mathrm{trans}}(e_a,e_b)
   +|\mathcal{U}_{ij}^E|
}{
   |\mathcal{P}_{ij}^E|+|\mathcal{U}_{ij}^E|
},\\[-1pt]
&\qquad
\text{if }|\mathcal{P}_{ij}^E|+|\mathcal{U}_{ij}^E|>0,\\[4pt]
&\text{not applicable},\qquad \text{if }|E_i|=|E_j|=0.
\end{aligned}
\right.
\label{eq:m5_distance}
\end{equation}

\subsection{Structural Distance (Sixth Metric, $\mathbf{M}_6$)}

Let the observed phase-label sequences be
$\sigma_i=(L_i(s_{i,1}),\ldots,L_i(s_{i,n_i}))$ and
$\sigma_j=(L_j(s_{j,1}),\ldots,L_j(s_{j,n_j}))$. The structural distance is
\begin{equation}
    d_6(\mathcal{A}_i,\mathcal{A}_j)
    =\frac{d_{\mathrm{edit}}(\sigma_i,\sigma_j)}
    {\max(|\sigma_i|,|\sigma_j|,1)},
\label{eq:structural_edit_distance}
\end{equation}
where insertion, deletion, and label substitution have unit cost.
Because states are instantiated only from observed phases, $M_6$ can respond to
missing, repeated, and incorrectly ordered phases (missing phases
only, for tasks with an ordered template) rather than comparing two
forced copies of the same task template.

\subsection{Composite Automata Distance (Seventh Metric, $\mathbf{M}_7$)}

\label{subsec:m7}

The normalized state-evidence distance is
\begin{equation}
    D_S=\alpha_{\ell}d_2+\alpha_t d_3+\alpha_{\phi}d_4,
    \qquad
    \alpha_{\ell}+\alpha_t+\alpha_{\phi}=1,
\label{eq:state_distance}
\end{equation}
with nonnegative weights. The unmatched-state fraction is
\begin{equation}
 d_U(\mathcal{A}_i,\mathcal{A}_j)=
 \frac{|\mathcal{S}_i|+|\mathcal{S}_j|-2|\mathcal{M}_{ij}^\star|}
      {\max(|\mathcal{S}_i|+|\mathcal{S}_j|,1)}.
\label{eq:unmatched_penalty}
\end{equation}
The composite distance is
\begin{equation}
\begin{aligned}
d_7={}&
\lambda_S D_S+
\lambda_E d_5+
\lambda_{\mathrm{str}} d_6+
\lambda_U d_U,\\[-1pt]
&\lambda_S+\lambda_E+\lambda_{\mathrm{str}}+\lambda_U=1,
\end{aligned}
\label{eq:full_automata_distance}
\end{equation}
where all weights are nonnegative. Since every component lies in $[0,1]$,
$d_7\in[0,1]$. A component that is not applicable to a scenario, like $d_3$ when the reference has no timed phase, or $d_5$ when neither automaton has
a transition, is left out and the remaining weights of $D_S$ or $d_7$ are
renormalized to sum to one.
We use
weights and physical and timing tolerances fixed before evaluation rather than
learning them from additional successful or failed executions. The state weights are
$(\alpha_{\ell},\alpha_t,\alpha_{\phi})=(1/3,1/3,1/3)$ and the composite
weights are $(\lambda_S,\lambda_E,\lambda_{\mathrm{str}},\lambda_U)
=(0.40,0.20,0.25,0.15)$.
Because every $d_k$, $M_8$ included, lies in $[0,1]$ and
Eq.~\eqref{eq:metric_score_definition} adds no scale parameter, a given
threshold value has the same meaning for each score.

\emph{Properties.} (i)~Every applicable $d_k$ lies in $[0,1]$ by
construction, so $S_k\in[e^{-1},1]$ and one threshold
grid serves every metric. (ii)~The distances are reflexive: an automaton
compared with itself has only exact matches, identical clock bands, features,
and signatures, so $d_k(\mathcal{A},\mathcal{A})=0$ for every applicable
metric whenever every location observes a feature coordinate of positive
weight and every nonempty signature has a coordinate of positive weight
(otherwise the pair receives the maximal distance by
Eqs.~\eqref{eq:feature_distance} and~\eqref{eq:guard_signature_distance}).
Conversely, $d_k=0$, even for every $k$ at once, does not imply equal
automata: a modality that is missing in one automaton is masked out of
every distance, so the two automata can differ there while all $d_k$ stay zero.
(iii)~$d_1$ (with a symmetric $\operatorname{sim}_\Sigma$), $d_2$, $d_6$, and
$d_U$ are symmetric. In contrast, $d_3$, $d_4$, $d_5$, and hence $d_7$ are not, because
their tolerances, weights, and timing relevance come from $\Theta_i$ of the
first argument, which is always the reference. Accordingly, comparisons between two
references average both directions (Section~\ref{subsec:comparison_study}).
(iv)~Every step is a deterministic function of the recorded signals and
$\Theta_i$ (the tie-breaking of $\pi^\star$ is fixed). (v)~The
computational cost is small: construction is a fixed sequence of
linear-time passes over the samples, the alignment is a dynamic program over
the phase sequences with time complexity $\mathcal{O}(n_i n_j)$ in the numbers
of phases $n_i$ and $n_j$ (at most six per automaton in the
benchmark), $d_2$ merges the two sets of phase boundaries in
$\mathcal{O}(n_i+n_j)$, and the remaining distances are sums over the matched
pairs. Measured times are given in Section~\ref{subsec:baselines}.

\subsection{Learning the Distance Weights (Optional Eighth Score, $\mathbf{M}_8$)}
\label{subsec:m8_learned_weights}
$M_8$, namely the composite with learned weights, is an optional eighth score computed from the distance of Eq.~\eqref{eq:full_automata_distance} with the
weights $\lambda$ learned instead of fixed. It is not a separate metric
and is reported for comparison only. The weights are fit to labeled executions so that successes score high and failures low:
\begin{subequations}\label{eq:weight_learning}
\begin{align}
\underset{\lambda}{\text{minimize}}
~& \sum_{(i,j)}
    \left(
    y_{ij}
    -
    \exp\left(-d_{\lambda}(\mathcal{A}_i,\mathcal{A}_j)\right)
    \right)^2
    +
    \eta \|\lambda\|_2^2, \\
\text{subject to}~&
    \lambda_k \geq 0,\\
& \sum_k \lambda_k=1,
\end{align}
\end{subequations}
where $y_{ij}\in[0,1]$ is a target similarity or completion label and
$\eta\geq0$ weights the ridge term;
for completion, $y_{ij}=1$ for a success and $y_{ij}=e^{-1}$, the lowest
attainable score since every $d_\lambda\le1$, for a failure. Because $M_8$ uses outcome labels, its weights are fit by cross-validation within each platform (on the other scenarios, or on the other folds of a five-fold split for a single-scenario platform), so no execution is scored with weights fit on its own label. Learning the weights did not improve on the fixed weights (held-out mean per-task accuracy 0.98 against 0.99 for $M_7$).

\emph{Why a timed automaton.} The metrics use the components of
$\mathcal{A}$, not its language: the clock bands $I_s$ give $M_3$ a bounded
overlap with a tolerance that one reference can set, the per-location features
$\Phi$ and per-edge signatures $\Psi$ give $M_4$ and $M_5$ physical evidence
that a phase word does not carry and locate a difference in a phase or at a
transition, and two references recorded on different platforms, embodiments,
or controllers are comparable with the same bounded scores
(Section~\ref{subsec:comparison_study}), which task-scaled signal distances
are not. The language is what makes the representation a standard object for
the monitoring described in Section~\ref{sec:problem_formulation}.

\section{Experimental Results}
\label{sec:experiments}
The evaluation is split into simulation and real-robot experiments,
because the real robots require different assumptions; in particular,
the force estimates of the Franka are too unreliable to be used as evidence
(Section~\ref{subsec:real_setup}). Section~\ref{subsec:data_collection}
describes what is common to both.

\subsection{Data and Task Specifications}
\label{subsec:data_collection}
\begin{table}[t]
\centering
\caption{Accuracy of every metric at its fixed threshold
$\tau_k$, pooled per platform group. Top: held-out scenarios 2 and 3 of the 43
three-scenario tasks; middle: development scenario~1, on which $\tau_k$ was
chosen and whose labeled executions were used to set $\Theta_i$; bottom: the two single-scenario real tasks,
which have no held-out scenario. The held-out values of $M_8$ use the labels
of the other scenarios of the platform. Best metric per row in bold.}
\label{tab:classification_summary}
\scriptsize\setlength{\tabcolsep}{2.2pt}
\resizebox{\columnwidth}{!}{\begin{tabular}{lcccccccc}
\toprule
\textbf{Platform} & $N$ & $M_1$/$M_6$ & $M_2$ & $M_3$ & $M_4$ & $M_5$ & $M_7$ & $M_8$ \\
\midrule
\multicolumn{9}{l}{\emph{Held-out scenarios (scenarios 2 and 3)}} \\
\quad Real robot & 238 & \textbf{0.99} & 0.95 & 0.95 & 0.98 & 0.96 & 0.98 & 0.96 \\
\quad Isaac Sim & 439 & \textbf{1.00} & 0.97 & 0.97 & \textbf{1.00} & \textbf{1.00} & \textbf{1.00} & 0.99 \\
\quad MuJoCo & 230 & \textbf{0.99} & 0.93 & 0.85 & 0.98 & 0.98 & 0.98 & 0.96 \\
\quad Isaac Lab & 518 & \textbf{1.00} & 0.94 & 0.88 & 0.99 & \textbf{1.00} & 0.99 & 0.99 \\
\quad Gym-PyBullet-Drones / PyFlyt & 240 & \textbf{1.00} & 0.97 & \textbf{1.00} & \textbf{1.00} & \textbf{1.00} & \textbf{1.00} & \textbf{1.00} \\
\quad Unity & 40 & \textbf{1.00} & 0.85 & \textbf{1.00} & \textbf{1.00} & \textbf{1.00} & \textbf{1.00} & \textbf{1.00} \\
\midrule
\multicolumn{9}{l}{\emph{Development scenario (scenario~1, thresholds chosen here)}} \\
\quad Real robot & 119 & \textbf{1.00} & 0.99 & 0.91 & \textbf{1.00} & \textbf{1.00} & 0.99 & \textbf{1.00} \\
\quad Isaac Sim & 220 & \textbf{1.00} & 0.96 & 0.98 & \textbf{1.00} & \textbf{1.00} & \textbf{1.00} & 0.99 \\
\quad MuJoCo & 113 & \textbf{1.00} & 0.95 & 0.88 & \textbf{1.00} & 0.99 & \textbf{1.00} & 0.97 \\
\quad Isaac Lab & 260 & \textbf{1.00} & 0.97 & 0.89 & 0.99 & \textbf{1.00} & 0.99 & \textbf{1.00} \\
\quad Gym-PyBullet-Drones / PyFlyt & 120 & \textbf{1.00} & 0.98 & \textbf{1.00} & \textbf{1.00} & \textbf{1.00} & \textbf{1.00} & \textbf{1.00} \\
\quad Unity & 20 & \textbf{1.00} & 0.85 & 0.90 & \textbf{1.00} & \textbf{1.00} & \textbf{1.00} & 0.95 \\
\midrule
\multicolumn{9}{l}{\emph{Single-scenario real tasks (no held-out scenario)}} \\
\quad G1 bag picking & 94 & \textbf{1.00} & 0.89 & 0.26 & 0.23 & 0.59 & 0.40 & 0.33 \\
\quad Franka--Allegro grasping & 18 & \textbf{1.00} & \textbf{1.00} & \textbf{1.00} & \textbf{1.00} & \textbf{1.00} & \textbf{1.00} & \textbf{1.00} \\
\bottomrule
\end{tabular}
}
\end{table}

The code, the datasets in one common format, and scripts that regenerate every table and figure are released through the project page\footnote{\url{https://ozzey.github.io/papers/automata/}}, which also hosts the video, and the code repository\footnote{\url{https://github.com/Ozzey/Automata}}, and Table~\ref{tab:supp_data_collection} lists the platforms, tasks, controllers, training times, and executions used in this study.
Every scenario has one successful reference execution $\xi_i^+$, and
the automaton of an execution is built from
that execution alone and compared only with $\mathcal{A}_i^+$.
\begin{figure*}[t]
    \centering
    \subfloat[Simulators.\label{fig:sim_simulators}]{%
        \includegraphics[width=0.9\textwidth]{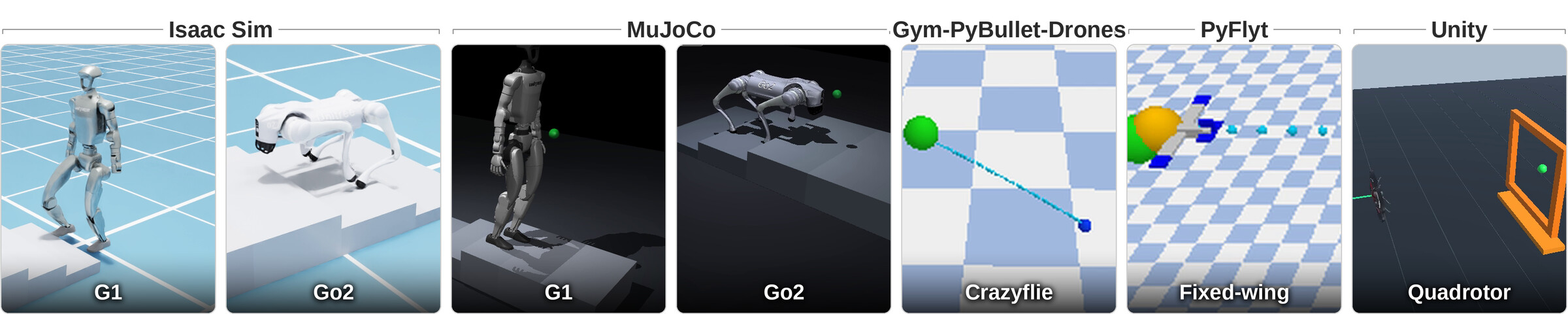}}\\[0.4ex]
    \subfloat[Embodiments.\label{fig:sim_embodiments}]{%
        \includegraphics[width=0.9\textwidth]{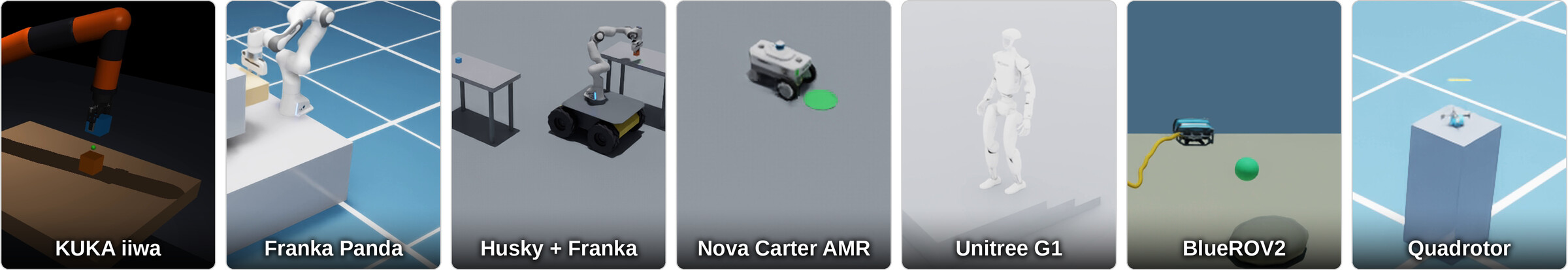}}\\[0.4ex]
    \subfloat[Tasks.\label{fig:sim_tasks}]{%
        \includegraphics[width=0.9\textwidth]{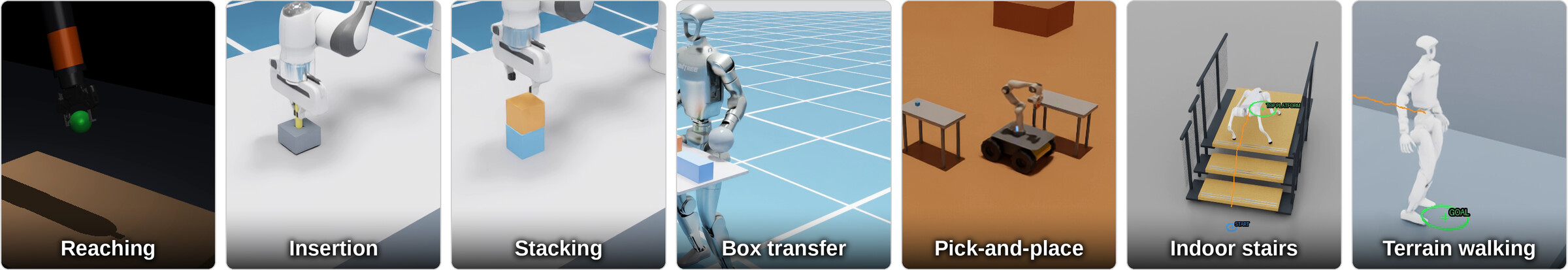}}
    \caption{(a)~Simulators: one frame of a successful execution of
    G1 and Go2 stair climbing in Isaac Sim and MuJoCo, of a Crazyflie in
    Gym-PyBullet-Drones, of a fixed-wing aircraft in PyFlyt, and of a quadrotor
    racing through a gate in Unity; (b)~representative simulated embodiments and (c)~tasks, one frame of a successful execution each.}
    \label{fig:sim_environments}\label{fig:sim_embodiments_tasks}
\end{figure*}

\emph{Task specifications.} One specification $\Theta_i$ is set per task (Appendix~\ref{sec:appendix_task_spec}), from the
references of all three scenarios of the task and the labeled executions of its
first scenario. Scenarios 2 and 3
are held out from the choice of $\tau_k$ and from the labeled executions used
to set $\Theta_i$ and are reported separately.

\subsection{Simulation Setup}
\label{subsec:sim_setup}
\begin{figure*}[t]
    \centering
    \includegraphics[width=0.84\textwidth]{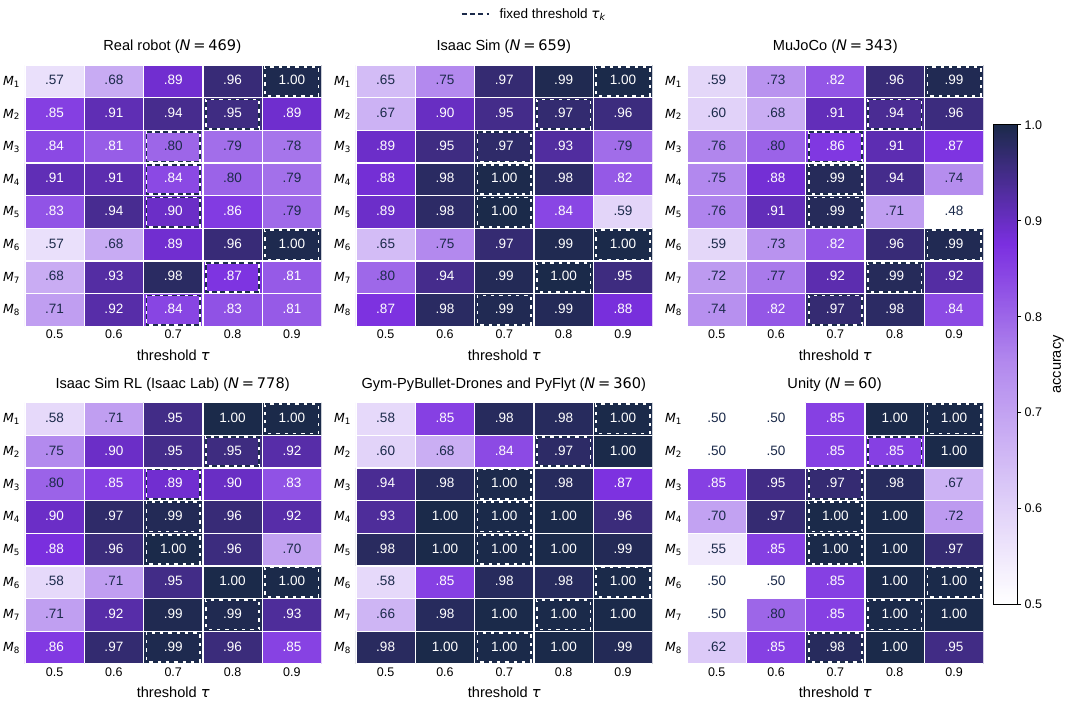}
    \caption{Accuracy of every metric (rows) at every similarity
    threshold (columns) on each platform; the fixed threshold $\tau_k$ of each
    metric is outlined. Precision and F1 score in the
    same format, and the confusion counts, are in Appendix~\ref{sec:appendix_classification}.}
    \label{fig:classification_threshold_trends}
\end{figure*}
Simulated data comprise 2,200
executions from five simulators. The simulators are Isaac Sim (with the OceanSim BlueROV2
model for underwater navigation), MuJoCo, Gym-PyBullet-Drones, PyFlyt, and Unity (Fig.~\ref{fig:sim_environments}). We use them
because they are among the most widely used simulators in robot learning and
because they differ in their physics engines and in their contact and rotor
models. The same task can therefore be verified, and its references compared
(Section~\ref{subsec:comparison_study}), under different simulated physics.
Throughout, Isaac Sim and Isaac
Lab (its reinforcement learning framework, with its own controllers and contact settings) are treated as two platforms, and Gym-PyBullet-Drones and PyFlyt
as one, which, with the real robot, gives the six platform rows of
Table~\ref{tab:classification_summary}. The simulated robots are Franka and KUKA LBR iiwa arms, a
Husky--Franka mobile manipulator, a differential-drive autonomous mobile robot (AMR, Nova
Carter), the
Unitree G1 humanoid, the Unitree Go2 \cite{UnitreeGo2} quadruped, quadrotors (including the
Crazyflie), a fixed-wing aircraft, and a BlueROV2 Heavy underwater vehicle.
\begin{figure*}[t]
    \centering
    \includegraphics[width=0.94\textwidth]{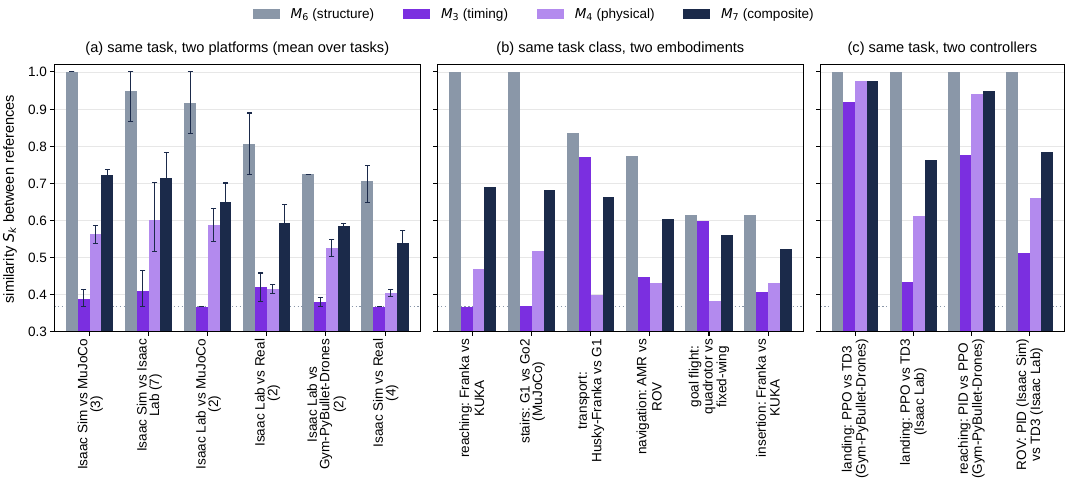}
    \caption{Similarity between the scenario-1 references of
    (a) the same task on two platforms, averaged over the tasks recorded on both
    (number of tasks in parentheses; whiskers: $\pm1$ standard deviation over the
    tasks), (b) the same task class with two embodiments, and (c) the same task
    with two controllers (mean over the three scenarios). Each pair is compared
    under the task specification of its first reference, in both directions. Dotted line: $e^{-1}$.}
    \label{fig:comparisons}
\end{figure*}
In every
simulated task, each of three scenarios (different start and goal
configurations) contains one successful execution that serves as the single reference $\xi_i^+$, ten further successful executions, and up to ten failures.
Within a scenario every execution starts from the reference's start
configuration and has its goal.
A reference therefore verifies executions of its own start and goal
configuration, and a new configuration needs its own reference. The
specification $\Theta_i$ and the thresholds $\tau_k$, in contrast, are shared
by all scenarios of a task, and the thresholds are chosen on scenario~1 only.
The simulated signals are perturbed with zero-mean Gaussian noise
(standard deviation 2\,mm for positions, 0.1\,N for forces, 0.01\,N\,m for moments,
0.002\,rad for joint angles, and a rotation of 0.005\,rad for orientations).

\begin{figure*}[t]
    \centering
    \includegraphics[width=0.94\textwidth]{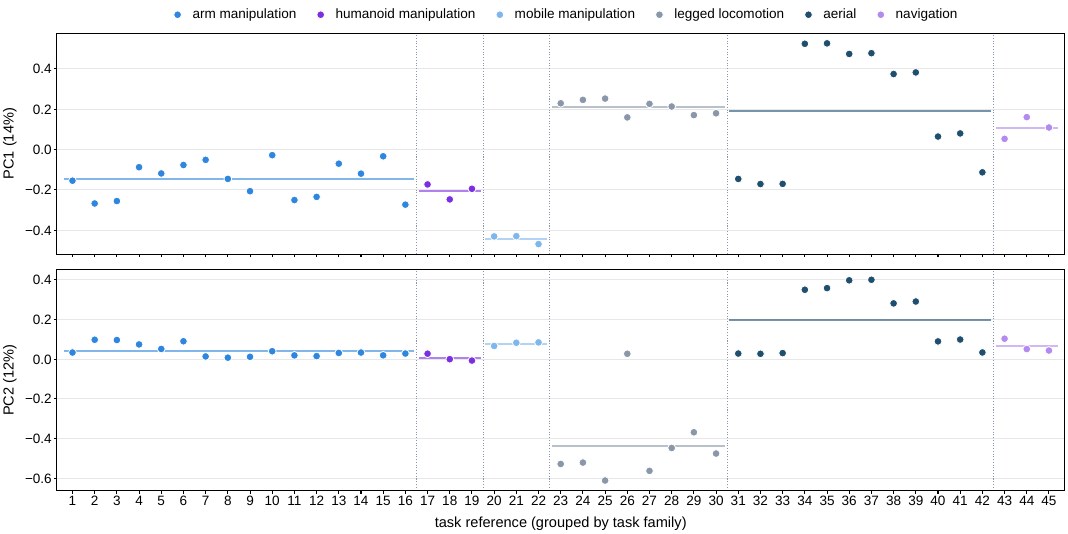}
    \caption{Comparison between different tasks: first two
    principal components of the similarity profile of every task reference
    (its row of the composite-similarity matrix, Fig.~\ref{fig:supp_cross_task}, where the tasks are numbered and named), for the 45 tasks spanning arm manipulation (1--16), humanoid manipulation (17--19), mobile manipulation (20--22), legged locomotion (23--30), aerial flight (31--42), and navigation (43--45); horizontal lines:
    family means.}
    \label{fig:cross_task_results}
\end{figure*}
\emph{Classical controllers.} The Isaac Sim and MuJoCo classical datasets use
joint-space proportional--derivative (PD) control for the manipulators (with inverse kinematics in Isaac Sim, and Cartesian impedance control for the MuJoCo insertion),
pose-feedback control for the wheeled robots, and cascaded position--attitude
PD control for the quadrotors, and the reaching task of
Gym-PyBullet-Drones under proportional--integral--derivative (PID) control uses the library's DSL-PID
cascade~\cite{Panerati2021GymPybulletDrones}; the controllers and their references are listed in Appendix~\ref{sec:appendix_controllers}.

\emph{Learned controllers.} The reinforcement learning policies cover three algorithm families (Table~\ref{tab:supp_data_collection}): proximal policy optimization (PPO)~\cite{Schulman2017PPO},
initialized by behavior cloning and refined with dataset-aggregation (DAgger) relabeling, for
the Franka, Husky--Franka, and Isaac Lab drone-reaching tasks; PPO and twin delayed deep deterministic policy gradient (TD3)~\cite{Fujimoto2018TD3}
for drone landing and TD3 for the BlueROV2 underwater navigation; and
DreamWaQ-style asymmetric actor--critic
learning~\cite{Nahrendra2023,Nahrendra2026} for the Go2 stair policies. Every
policy had to complete $10$ out of $10$ clean evaluation episodes per scenario before its data were recorded. The simulator settings, the hyperparameters, and the reward functions of every task are given in Appendix~\ref{sec:appendix_controllers}, and Appendix~\ref{sec:appendix_environments} shows the environments.

\emph{Failures.} Failed simulated executions were produced in ways that keep the motion
plausible: external pushes or gusts applied while a policy is running, reduced
actuator strength, obstacles placed on the path during execution, and scripted
controllers that drive the robot to a wrong goal. Many failures therefore
follow the reference closely for most of the execution and diverge only in one
phase, which is the case the verifier is designed for. The fault
of a scripted failure is recorded with the execution; for part of the
simulated failures, mostly in Isaac Lab, it was not.

\subsection{Real-Robot Setup}
\label{subsec:real_setup}
Real-world data comprise 469 executions: 357 Franka
executions of six manipulation tasks, 18 Franka--Allegro grasps, and
94 first grasp attempts of a Unitree G1 humanoid with Dex3-1 hands
picking a plastic bag off the floor, from a public
dataset~\cite{GenON2026G1Dex3Trash}, teleoperated through a whole-body
controller on real hardware at 50\,Hz (72 successes and 22
failures, plus one reference execution). The environments are shown in
Fig.~\ref{fig:real_environments} (bottom).
In the real-world data, the six Franka tasks comprise three
scenarios with ten successful and ten failed runs each (one failed run is
missing from scenario~2 of microwave-door opening, and one recording stored
as a failure of two tasks was removed from both,
hence 357), and grasping has ten successful and eight failed runs.
All Franka executions were produced by an expert controller deployed on the real robot.
For G1 bag picking, the phases are the reach and the grasp (closure of
the left hand), with a release and a new grasp for a further attempt.

\emph{Real-robot sensing.} In all six Franka task specifications
the logged wrench is the estimate of the Franka Control Interface (FCI), whose bias after the tare drifts by
roughly 5--10\,N during free motion, as large as the task forces, making it unreliable for verification. Therefore, force and moment receive weight zero in $\Phi$ and are not in $\psi$, and the
phases are detected from the end-effector pose, speed, tilt, and distance to
the goal (the final pose of the scenario reference).
For Franka--Allegro grasping, $F$ is the vector of the four fingertip tactile
readings, and for G1 bag picking it is the closure of the Dex3 hand (rad).

\emph{Failures.} The
22 G1 failures are staged by the operator, who deliberately misses
the grasp and releases the hand. For the 177 Franka and
8 Franka--Allegro failures the failure mode was not recorded.

\subsection{Verification Results}
\label{subsec:verification_results}
\begin{table}[t]
\centering
\caption{The three specification corrections made after the
held-out results were seen: held-out accuracy at the fixed thresholds before
and after, per task (scenarios 2 and 3, 40 or 38 executions) and for the
pooled MuJoCo row of Table~\ref{tab:classification_summary} ($N=230$).}
\label{tab:corrections}
\scriptsize\setlength{\tabcolsep}{4pt}
\begin{tabular}{lcccccc}
\toprule
& \multicolumn{2}{c}{$M_1$/$M_6$} & \multicolumn{2}{c}{$M_4$} & \multicolumn{2}{c}{$M_7$} \\
\cmidrule(lr){2-3}\cmidrule(lr){4-5}\cmidrule(lr){6-7}
\textbf{MuJoCo task} & before & after & before & after & before & after \\
\midrule
Stacking (tare) & 0.75 & 1.00 & 0.80 & 1.00 & 0.73 & 1.00 \\
Insertion (tare) & 0.95 & 1.00 & 0.95 & 1.00 & 1.00 & 1.00 \\
Reaching (hold phase) & 0.89 & 0.92 & 0.84 & 0.92 & 0.89 & 0.92 \\
\midrule
All MuJoCo (pooled) & 0.93 & 0.99 & 0.92 & 0.98 & 0.93 & 0.98 \\
\bottomrule
\end{tabular}
\end{table}

\begin{table*}[t]
\centering
\caption{Comparison with signal baselines, which receive
the signals of the execution and of the reference but not the task
specification $\Theta_i$ (the supervised one also the labels of scenario~1).
Area under the receiver operating characteristic curve (AUROC) and accuracy at one threshold per
method, shared by all tasks and chosen on scenario~1, on the held-out
executions (1,705): AUROC as the mean over the 6 real and 37
simulated three-scenario tasks, accuracy as the mean, worst, and best
per-task value; best value per column in bold (ties included).}
\label{tab:baselines}
\scriptsize\setlength{\tabcolsep}{2.5pt}
\resizebox{0.92\textwidth}{!}{\begin{tabular}{lcccccccc}
\toprule
& \multicolumn{2}{c}{\textbf{AUROC (mean)}} & \multicolumn{3}{c}{\textbf{Accuracy, real robot}} & \multicolumn{3}{c}{\textbf{Accuracy, simulation}} \\
\cmidrule(lr){2-3} \cmidrule(lr){4-6} \cmidrule(lr){7-9}
\textbf{Method} & real & sim & mean & worst & best & mean & worst & best \\
\midrule
\multicolumn{9}{l}{\emph{Baselines using the single reference (as the proposed metrics)}} \\
\quad Duration ratio & 0.99 & 0.95 & 0.97 & 0.87 & \textbf{1.00} & 0.89 & 0.55 & \textbf{1.00} \\
\quad DTW (all signals) & 0.97 & 0.98 & 0.88 & 0.65 & \textbf{1.00} & 0.79 & 0.50 & \textbf{1.00} \\
\quad Euclidean (all signals) & 0.97 & 0.98 & 0.92 & 0.73 & \textbf{1.00} & 0.81 & 0.50 & \textbf{1.00} \\
\quad HMM distance (Azzalini et al.)~\cite{Azzalini2020HMM} & 0.94 & 0.90 & 0.87 & 0.58 & \textbf{1.00} & 0.87 & 0.41 & \textbf{1.00} \\
\quad Timed-automaton conformance (ANODA)~\cite{Maier2015Thesis} & 0.93 & 0.85 & 0.80 & 0.65 & 0.95 & 0.74 & 0.48 & 0.98 \\
\midrule
\multicolumn{9}{l}{\emph{Supervised baseline using the labeled executions of scenario~1}} \\
\quad PCA + SVM (Rodriguez et al.)~\cite{Rodriguez2010Force} & 0.50 & 0.80 & 0.63 & 0.53 & 0.82 & 0.71 & 0.48 & \textbf{1.00} \\
\midrule
\multicolumn{9}{l}{\textbf{Proposed composite similarity (ours), single reference}} \\
\quad $M_7$ composite (ours) & \textbf{1.00} & \textbf{1.00} & \textbf{0.98} & \textbf{0.93} & \textbf{1.00} & \textbf{0.99} & \textbf{0.90} & \textbf{1.00} \\
\bottomrule
\end{tabular}
}
\end{table*}
\begin{table}[t]
\centering
\caption{The baselines of Table~\ref{tab:baselines}: the problem
each was designed for and how it was adapted to single-reference verification
(signals standardized by the reference's statistics and resampled to 100 steps
of normalized time; one threshold chosen on scenario~1; no access to
$\Theta_i$).}
\label{tab:baseline_adaptation}
\scriptsize\setlength{\tabcolsep}{3pt}
\begin{tabular}{@{}>{\raggedright\arraybackslash}p{0.215\columnwidth}p{0.33\columnwidth}p{0.40\columnwidth}@{}}
\toprule
\textbf{Baseline} & \textbf{Designed for} & \textbf{Adaptation here} \\
\midrule
Duration ratio & A one-number summary of pace, $|\log(T/T_{\mathrm{ref}})|$; not a verifier & Shared threshold only \\
\addlinespace[1.5pt]
DTW (all signals)~\cite{SakoeChiba1978} & Aligning two time series under speed variation & Multivariate DTW with a Sakoe--Chiba band of 10 steps; shared threshold \\
\addlinespace[1.5pt]
Euclidean (all signals) & Pointwise distance of time-normalized signals & Mean pointwise distance; shared threshold \\
\addlinespace[1.5pt]
HMM distance~\cite{Azzalini2020HMM} & Anomaly detection in autonomous robots from one nominal run & One diagonal-Gaussian HMM per run, its number of states chosen by the Bayesian information criterion on the reference; stationary-weighted Hellinger distance of emissions and transitions \\
\addlinespace[1.5pt]
ANODA~\cite{Maier2015Thesis} & Anomaly detection in production systems from many normal cycles of discrete controller events & Task-agnostic events (two principal components of the reference quantized at its tertiles, settings chosen on scenario~1); automaton learned from the single reference; conformance of the execution's events and timing to it \\
\addlinespace[1.5pt]
PCA + SVM~\cite{Rodriguez2010Force} & Supervised assembly-failure detection from about ten successes and ten failures of one setting & Trained on the labeled executions of scenario~1 (its own decision boundary), applied unchanged to scenarios 2 and 3 \\
\midrule
Proposed $M_7$ & Verification against one reference under $\Theta_i$ & $\tau_7$ chosen on scenario~1, shared by all tasks and platforms \\
\bottomrule
\end{tabular}
\end{table}
All scores \(S_k=\exp(-d_k)\) are tested at
\(\tau_k\in\{0.50,\allowbreak 0.60,\allowbreak 0.70,\allowbreak
0.80,\allowbreak 0.90\}\). Successes are the positive
class. A true positive (TP) is a successful execution that is accepted, and a
true negative (TN) is a failed execution that is rejected. With $N$ evaluated
executions, accuracy is $(\mathrm{TP}+\mathrm{TN})/N$. Precision, recall,
F1~\cite{Sokolova2009}, and the confusion counts are in Appendix~\ref{sec:appendix_classification}. The decision threshold of each metric is fixed
as the grid value with the highest mean per-task accuracy on the first
scenario of each task and applied unchanged to the held-out scenarios:
$\tau_1=\tau_6=0.90$, $\tau_2=\tau_7=0.80$, and
$\tau_3=\tau_4=\tau_5=\tau_8=0.70$ (the two single-scenario tasks do not change
this choice). Three MuJoCo specifications were corrected after the
held-out results were first seen; the results below use the corrected ones,
and the correction is described later in this section under \emph{Simulation results}.
Table~\ref{tab:classification_summary} reports
the accuracy at these thresholds, Fig.~\ref{fig:classification_threshold_trends} at every threshold, and Table~\ref{tab:supp_grid_best} the best accuracy over the grid. Over the 1,705 held-out executions of the
43 three-scenario tasks, the mean per-task accuracy is $>$0.99
for $M_1$ and $M_6$ ($>$0.99 denotes a value that rounds to 1.00 but
is not exact), 0.99 for $M_7$, $M_5$, and $M_4$,
0.98 for $M_8$, 0.95 for $M_2$, and 0.93
for $M_3$, with 95\% task-bootstrap intervals no wider than $\pm0.03$,
against 1.00, $>$0.99, $>$0.99,
$>$0.99, 0.97, and 0.93 for $M_1$, $M_7$,
$M_5$, $M_4$, $M_2$, and $M_3$ on the scenarios they were chosen on. The lowest held-out accuracy
of a task is 0.92 for $M_1$, on MuJoCo reaching, where three
successes stop just outside the 1\,cm hold radius (Table~\ref{tab:corrections}),
and 0.90
for $M_7$ and 0.85 for $M_4$, both on Isaac Lab drone disturbance,
where the random disturbances stretch a few successful flights beyond the
timing and feature tolerances of the reference;
of the 45 tasks (held-out scenarios, or all
executions of a single-scenario task), 44 reach at least 0.95 with
$M_1$ and $M_6$, 42 with $M_5$, 41 with $M_4$,
40 with $M_7$, and 38 with $M_8$.

\emph{Completion and graded difference.} The
1,297 failures are of many kinds, from wrong or offset
targets and missed grasps to disturbances, actuator faults, and
timeouts, yet the structural similarity alone correctly classifies more than
99\% of all 2,669 executions, rejecting only
5 of the 1,372 successes. The one failure it
accepts is detected by every graded metric, at the price of more false
rejections (from 43 for $M_5$ to 147 for $M_3$). We
therefore use
the structural similarity as the completion verifier, which classifies
every development-scenario execution correctly (1.00, against
$>$0.99 for $M_4$ and $M_7$), and $M_2$--$M_5$ and $M_7$ as graded
diagnostics of how and how much an execution differs.

For the 23 of the 45 tasks whose specification fixes
the phase order, a missing event ends the sequence
(Section~\ref{sec:automata_construction}), so $\widehat y_1$ is equivalent to
whether the execution ends in the terminal phase of the reference; for the other 22, an additional or repeated
phase also changes the word.

\emph{Simulation results} (Table~\ref{tab:classification_summary}). On
the held-out scenarios of Isaac Sim, Isaac Lab, Gym-PyBullet-Drones and PyFlyt,
and Unity, $M_1$, $M_5$, $M_6$, and $M_7$ reach at least 0.99.
MuJoCo is the hardest simulated platform ($M_1$ and $M_6$: 0.99, $M_7$
and $M_4$: 0.98). Three of its specifications were corrected after an
error analysis of the held-out results. In stacking and insertion the wrench
carries a 12--13\,N rest offset that the tare is meant to
remove, but the arm moves from the first sample, so the rest window before the
first motion was empty and the contact events fired at the wrong times; both now tare over the first 0.25\,s, when the gripper is empty. In
reaching, the hold phase required a speed below 1\,cm/s, which the injected
2\,mm position noise never allows once it is differentiated at 1\,kHz, so hold
failures were indistinguishable from successes; the hold phase now requires the
end effector to stay within 1\,cm of the goal for 0.5\,s, and the noise-dominated
mean-speed feature has weight 0. Every other constant and the thresholds
$\tau_k$ are unchanged, the new values were set on scenario~1 only, and
Table~\ref{tab:corrections} gives the accuracy before and after.

\emph{Real-robot results} (Table~\ref{tab:classification_summary}). On the held-out Franka scenarios ($N=238$),
$M_1$ and $M_6$ reach 0.99, while $M_4$ and $M_7$ reach 
0.98, and grasping is classified correctly by every metric (per-task values at the best threshold of the grid are in Table~\ref{tab:supp_per_task}); over all Franka and Franka--Allegro executions
(375), $M_7$ reaches 0.98 at its fixed threshold. The teleoperated G1 grasps vary in duration and hand
closure. Because a staged failure always contains a release, the phase word
separates all 94 executions (1.00), which is a property
of the staging rather than of the metric; the graded scores of many successes
fall below the fixed thresholds (accuracy $M_7$: 0.40, $M_4$:
0.23), since the G1 tolerances ($\rho=0.20$,
$\delta_{\min}=0.30$\,s) were not widened to the operator's variability.
The composite still ranks every success above every failure (area under the receiver operating characteristic curve, AUROC, of
1.00, as for $M_4$ and $M_5$), so the shortfall lies in the shared threshold: at 0.70,
$M_7$ classifies all 94 runs correctly.
Figure~\ref{fig:similarity_ranges} (real robot) and Appendix~\ref{sec:appendix_classification} (simulators) show that successes remain near the reference on every platform except the teleoperated G1 task, whereas failures vary more and, up to the phase they reach, may preserve the labels, order, and durations of the reference. One real failure illustrates the graded scores:
Fig.~\ref{fig:failure_trajectories} shows an
execution that reaches the handle but never completes the door motion, so the
missing phase \emph{opened} lowers the structural score below its threshold and
the timing and physical-feature scores are the lowest, and
Fig.~\ref{fig:comparison_example} shows the matched states behind these scores. The best accuracy of every metric on every task, with an example of the per-execution scores, is given in Appendix~\ref{sec:appendix_per_task_per_case_real}.

\emph{Reflexivity check.} As an empirical check of property~(ii) of
Section~\ref{subsec:m7}, each of the 45 scenario-1 task references scores $S_k=1$ against
itself for every applicable $k\in\{1,\ldots,7\}$.

\subsection{Comparison with Baselines}
\label{subsec:baselines}
We compare the proposed metrics with six baselines
(Table~\ref{tab:baselines}): 1)~the duration ratio
$|\log(T/T_{\mathrm{ref}})|$; 2)~multivariate dynamic time warping (DTW)
over all recorded signals; 3)~the time-normalized Euclidean
distance; 4)~the HMM distance of Azzalini et
al.~\cite{Azzalini2020HMM}, which fits one HMM to the reference and one to
each run; 5)~ANODA timed-automaton
conformance~\cite{Maier2015Thesis}; and 6)~a supervised baseline, principal component analysis (PCA)
and a linear SVM on the signals~\cite{Rodriguez2010Force}. The first
five receive the recorded signals of the execution and of the single
successful reference of its scenario, but not the task specification
$\Theta_i$ (event predicates, phase template, goal, and tolerances), which the
metrics receive. The supervised baseline additionally receives the
labels of scenario~1. ANODA
uses its own task-agnostic events (the principal components of the reference
quantized at their tertiles, with its settings chosen on scenario~1), so it
measures its event abstraction rather than conformance on $\Theta_i$.

\emph{Choice of baselines.} The HMM distance and the SVM are trained
models of a classical kind, whereas most recent failure detectors are deep
neural
networks~\cite{Park2018LSTMVAE,Brockmann2024voraus,gu2025safe,Xu2025FAILDetect}.
We use the classical models because they can be fit in the setting of this
paper, i.e., from one reference or from the roughly 20 labeled executions of
one scenario, whereas deep detectors and methods that learn a nominal
model from several successful
runs~\cite{Park2016ICRA,Park2018LSTMVAE,Niggemann2012HyBUTLA} need more
information than one reference. Recent large models are instead represented by a
frontier vision-language model that judges the videos of the executions
(Table~\ref{tab:vlm}). A temporal-logic monitor is complementary rather
than a further baseline: on the same events it returns the verdict of $M_1$ by
construction (Section~\ref{sec:problem_formulation}).

Every signal is normalized by the statistics of the reference alone, all
methods score every non-reference execution (2,669), and
Table~\ref{tab:baselines} averages the held-out executions over the 43
three-scenario tasks, with one threshold per method, shared by all tasks and
platforms and chosen on scenario~1, as for the metrics. $M_7$ is the graded
score; the verdict $M_1$ reaches 0.99 (real) and
$>$0.99 (simulated) under the same protocol
(Table~\ref{tab:classification_summary}) and is not repeated here. Building an
automaton takes a median of 2.4\,ms (at most 49\,ms),
and comparing two automata a median of 0.23\,ms (at most
2.2\,ms; single process on an Intel Core Ultra~9 285K CPU).

None of the
baselines was designed for the problem posed here, verifying completion of a
known task from exactly one successful execution with a threshold that
transfers to new start and goal configurations, so each was adapted to it as
faithfully as its design allows (Table~\ref{tab:baseline_adaptation}), and the
adaptation is part of what the comparison measures: the signal distances and
the HMM distance measure how far the recorded signals, or a statistical model
of them, lie from the reference's; the supervised classifier learns a decision
boundary from the labels of scenario~1 and is then asked to transfer, which it
was not designed to do; and the states of ANODA's automaton, built from its
task-agnostic events, carry no task meaning. None
therefore reports which phase failed or why, and none has a threshold whose
meaning is fixed across scenarios, which the specification $\Theta_i$ gives the
proposed metrics. Setting the constants of $\Theta_i$ is the cost of the proposed method,
paid once per task and platform (a median of 26 constants per task; Appendix~\ref{sec:appendix_task_spec} gives the size of every specification, and the released code its constants).

On the held-out scenarios, the composite $M_7$ reaches an accuracy of
0.98 on the real robot and 0.99 in simulation, against
0.97 and 0.89 for the duration ratio, the strongest
baseline; per task, $M_7$ is more accurate than DTW over all signals on
31 of the 43 tasks and less accurate on one, and its mean
advantage over each baseline lies between 0.09 and
0.29 with 95\% bootstrap intervals that exclude zero. Ranking is
not where the difference lies: on the real robot the AUROC of the duration
ratio (0.99) lies within 0.01 of that of $M_7$, and in simulation
those of the Euclidean distance and of DTW (0.98) within 0.02. The
gain is threshold transfer: the scales of signal distances change with the
start and goal configuration, so a threshold chosen on one scenario does not
carry over, and one chosen per task on the scenario-1 executions does not
close the gap (real/simulated: duration 0.87/0.88, DTW
0.84/0.85), whereas the bounded similarities and the
fixed tolerances of $\Theta_i$ keep their meaning across scenarios. The supervised classifier sees
the failures of scenario~1 but does not transfer to new configurations
(0.63 and 0.71); its mean AUROC of 0.50 on
the real robot is not a degenerate score but the mean of per-task values from
0.05 (reaching) to 1.00 (wiping). The single-scenario,
teleoperated G1 bag-picking task, which the table does not include, is the
exception: at its fixed threshold the composite reaches 0.40,
against 0.55 for the best baseline (ANODA), whereas the structural
similarity $M_1$ classifies all 94 runs correctly
(Section~\ref{subsec:verification_results}).

\emph{Worst and best tasks.} A high mean can hide tasks on which a method
fails, so Table~\ref{tab:baselines} also gives the worst and the best per-task
accuracy. Nearly every method is near-perfect on its best task
(0.95--1.00), so the methods differ in their worst
case. On the real robot, the worst task of $M_7$ (drawer opening) is at 0.93,
against at most 0.87 for every baseline; in simulation, the worst
task of $M_7$ (Isaac Lab drone disturbance, 0.897, rounded to 0.90 in the table) is the only one below 0.9, against at most 0.55 for every baseline, and the
baselines fall below 0.9 on 12 (HMM distance) to 33
(ANODA) of the 37 simulated tasks; on the worst task of nearly every
baseline, such as real stacking, $M_7$ classifies every held-out execution
correctly. A baseline is more accurate than $M_7$ on
3 of the 43 tasks only: real insertion and drawer opening, by at most
0.05, and MuJoCo reaching (HMM distance 0.97 against
0.92), which reflects a saturation of the HMM distance rather than
a model of the task: with about 20 reference-normalized signals the Hellinger
distance between the Gaussian state emissions reaches 1 for 18\%
of all executions, its threshold lies at that value, and on this task it
separates failures from successes by margins as small as $2\times10^{-4}$ (a
variance floor on the emissions does not help).

\emph{Successes that differ from the reference.} On the real Franka the
successful executions repeat the commanded trajectory within about
0.2--2\,mm, and many simulated controllers are deterministic, so successes
differ from the reference mainly by the injected sensor noise.
Successes vary substantially in 10 tasks: Isaac Lab indoor stair climbing,
drone disturbance, G1 terrain locomotion, Go2 stair climbing, and BlueROV2
navigation (TD3); Isaac Sim AMR navigation, Husky--Franka pick-and-place, and
BlueROV2 navigation; real G1 bag picking; and Unity drone racing. Nine of them have
three scenarios, and they are the decisive test of the representation: on
their held-out scenarios $M_7$ reaches 0.99, against
0.82 for the duration ratio, 0.78 for the HMM distance,
and 0.72 for DTW over all signals, whereas on the other 34 tasks,
whose successes nearly repeat the reference, the gap is smaller ($M_7$
0.99, against 0.93 and 0.89 for the
duration ratio and the HMM distance).

\emph{A vision-language judge} receives the videos instead of the signals
(Table~\ref{tab:vlm}). We gave a frontier multimodal model, Claude Opus 5.5,
16 frames of each of the 319 executions (160
successes, 159 failures) of scenario~2 of 16 simulated tasks, which
cover four of the five simulators and the task families with video (not every real Franka execution was recorded on video), together with the task description and
its success criterion, and asked whether the task was completed, either
zero-shot or after the 16 frames of the successful reference. The outcome text
that the simulator draws on the frames was masked, which also hides part of
the scene in two tasks, and each clip was judged once in a fresh context. The
judge reached a balanced accuracy of 0.86 zero-shot and
0.92 with the reference, against 0.99 for $M_7$ on the
same executions. Paired exact McNemar tests give
43 against 3 discordant executions zero-shot
($p=4.6\times10^{-10}$) and 26 against 3
with the reference ($p=1.5\times10^{-5}$). It accepted most
successes (true-positive rate 0.96--0.98) but missed
many failures (true-negative rate 0.77--0.86), the
success bias reported by FailBench~\cite{Navasardyan2026FailBench}, and it was
weakest where the failure is a contact outcome: on the two peg-insertion tasks
its balanced accuracy was 0.68 zero-shot and 0.70 with the reference, where $M_7$
classifies every execution correctly. The judge performs on par with or worse than $M_7$ on all 16 tasks, and it needs the video and a large-model query per
execution, against the milliseconds reported above for the automata.

\subsection{Comparison Study: Platforms, Embodiments, Tasks, and Controllers}
\label{subsec:comparison_study}
Beyond a single task, the same metrics compare references with each other.
Figure~\ref{fig:comparisons} uses the scenario-1 reference automaton of every
task (panel (c) averages the three scenarios): two references of the same task
on two platforms, with two embodiments, or under two controllers are compared
under one specification (the second is rebuilt with the $\Theta_i$ of the first
and the two directions are averaged), and references of different tasks as
built. One metric of each kind is reported: structure ($M_6$), timing ($M_3$),
physical features ($M_4$), and the composite ($M_7$); the dotted line marks
$e^{-1}$, the similarity of two references with no matched phase.
\begin{table}[t]
\centering
\caption{A vision-language judge on the videos of the
319 executions of scenario~2 of 16 simulated tasks, against the
proposed metrics on the same executions: balanced accuracy, true-positive rate
(successes accepted), true-negative rate (failures detected), and balanced
accuracy on the two peg-insertion tasks; best value per column in bold.}
\label{tab:vlm}
\scriptsize\setlength{\tabcolsep}{2.5pt}
\resizebox{\columnwidth}{!}{\begin{tabular}{lcccc}
\toprule
\textbf{Method} & \textbf{Bal. acc.} & \textbf{TPR} & \textbf{TNR} & \textbf{Insertion} \\
\midrule
\multicolumn{5}{l}{\emph{Video judge: Claude Opus 5.5, 16 frames per execution}} \\
\quad zero-shot & 0.86 & 0.96 & 0.77 & 0.68 \\
\quad with the reference video & 0.92 & \textbf{0.98} & 0.86 & 0.70 \\
\midrule
\multicolumn{5}{l}{\textbf{Proposed composite similarity (ours), logged signals}} \\
\quad $M_7$ composite (ours) & \textbf{0.99} & \textbf{0.98} & \textbf{1.00} & \textbf{1.00} \\
\bottomrule
\end{tabular}
}
\end{table}

\emph{Platforms.} Between simulators the phase structure is largely shared
($M_6$: 0.72--1.00) and the difference lies in
timing and physics ($M_3$: 0.37--0.41, $M_4$:
0.53--0.60, composite
0.58--0.72), because rotor and contact models and
controller rates change the phase durations and the forces inside them. Between the real robot and Isaac Sim or Isaac Lab
(6 task pairs) the structure also differs ($M_6$:
0.71--0.81), since the real executions begin at rest
and record no object or gripper state, and the physical gap is the largest
($M_4$: 0.40--0.42, composite
0.54--0.59); a reference recorded on another platform
is therefore not interchangeable.

\emph{Embodiments and controllers.} Where two embodiments share the phases of
a task class the structure is preserved and the composite is
0.68--0.69 (Franka against KUKA reaching, G1 against
Go2 stair climbing, both with $M_6=1.00$); where the embodiment
changes the phases it falls to 0.52--0.66. Across controllers the structure was
unchanged in all four pairs ($M_6=1.00$, and verifying the
executions of one controller against the reference of the other with $M_6$
gives 0.98--1.00), and the composite stays close to one
only where the two controllers produce similar physics: $M_7=0.98$
and 0.95 for the two Gym-PyBullet-Drones pairs, whose policies
modulate the same PID inner loop, against 0.76 where PPO and TD3
descend at different speeds in Isaac Lab ($M_3$: 0.43) and
0.78 for the BlueROV2, whose TD3 policy differs in thrust and drag
profile and in platform ($M_4$: 0.66), with cross-verification by $M_7$ at 0.50 and 0.67 (Table~\ref{tab:supp_controllers}).

\emph{Different tasks.} Across the 45 task references (Fig.~\ref{fig:supp_cross_task}) the mean composite similarity between different tasks
is 0.45, and only 40 of 1,980 ordered pairs
exceed 0.70: the same task on another platform or under another controller, two
tasks of one kind (e.g., drone reaching against drone disturbance rejection
0.90, Husky--Franka pick-and-place under Earth against Mars gravity
0.85), and drawer against microwave-door opening, whose
scenario-1 references follow the same commanded trajectory
(0.99; their scenario-2 and -3
references score 0.44--0.51 on $M_4$,
Section~\ref{subsec:m4}). The scores thus largely recover the relations between tasks that are known beforehand. The first two principal
components of the similarity profiles (Fig.~\ref{fig:cross_task_results}, 14\% and 12\% of the variance) place arm, humanoid, and mobile manipulation below legged locomotion, most aerial tasks, and navigation, and isolate all but one of the legged tasks.

\section{Discussion and Future Work}
\label{sec:discussion}
Timed automata give robot task executions a common language: they turn an
execution into phases, events, clock bands,
and physical evidence. Their structural similarity verifies completion from
a single successful reference for more than 99\% of the held-out executions,
with a threshold that transfers across
scenarios, which a threshold on a signal distance to the same reference does
only partly (worst task 0.87 real, 0.55 simulated),
while the graded metrics ($M_2$--$M_5$, $M_7$) quantify how and how much
executions differ, within a task and across tasks, platforms, embodiments, and
controllers, on one scale, in milliseconds, and without training a model.

\emph{Limitations.} Verification of the six Franka arm tasks is kinematic,
because the Franka wrench estimate drifts as much as the task forces; force
evidence was used in simulation and, as fingertip tactile readings, in
Franka--Allegro grasping. Outside the 10 tasks with varied successes, the
successful executions repeat the reference up to sensor noise or millimeters,
which favors any distance to it. The baselines were adapted from
methods designed for other problems (Section~\ref{subsec:baselines}), so the
comparison bounds what existing single-reference tools achieve here, and the
video judge is one model, queried once per clip, on simulation only. The composite needs a lower threshold on teleoperated
executions (G1). A
reference verifies executions of its own platform and of its own start and goal
configuration: a reference from another simulator is not interchangeable, and
robustness to a different start configuration was not evaluated. Two further
limits belong to the representation: the metrics assume sequential tasks
without concurrent phases, and tasks whose success depends on quantities that
are not measured, such as the internal state of a deformable object, remain
outside the scope. Future work will extract phases,
events, and completion evidence from VLA and video
observations~\cite{goko2024task,thoduka2025}, will use the metrics to measure
sim-to-real gaps phase by phase, and will state requirements that a reference
cannot express, such as safety bounds and deadlines, as temporal-logic formulas
monitored on the recorded signals and timed words.

\bibliographystyle{unsrtnat}
\bibliography{references}

\clearpage
\onecolumn
\appendix
\setcounter{table}{0}\setcounter{figure}{0}\setcounter{equation}{0}
\renewcommand{\thetable}{S\arabic{table}}
\renewcommand{\thefigure}{S\arabic{figure}}
\renewcommand{\theequation}{S\arabic{equation}}
\renewcommand{\theHtable}{S\arabic{table}}
\renewcommand{\theHfigure}{S\arabic{figure}}
\renewcommand{\theHequation}{S\arabic{equation}}
\renewcommand{\floatpagefraction}{0.7}
\renewcommand{\dbltopfraction}{0.95}
\setcounter{dbltopnumber}{3}
\makeatletter\setlength{\@fptop}{0pt}\makeatother
\setlength{\textfloatsep}{12pt plus 2pt minus 2pt}
\setlength{\floatsep}{10pt plus 2pt minus 2pt}
\begin{center}{\Large\bfseries Appendix}\end{center}
\noindent
Appendix~\ref{sec:appendix_controllers} lists the platforms, tasks,
and executions (Table~\ref{tab:supp_data_collection}), the controller of every
task (Table~\ref{tab:supp_controller_per_task}), the learned-policy pipeline,
its hyperparameters (Table~\ref{tab:rl_hyperparameters}) and training
(Table~\ref{tab:supp_training_summary}), how failures were produced, and the
recording protocol. Appendix~\ref{sec:appendix_environments} shows one frame
of every simulated task. Appendix~\ref{sec:appendix_classification} gives the
classification of every metric at its fixed threshold on each platform group
(Table~\ref{tab:supp_class_fixed}), the best accuracy of every metric on each
platform over the threshold grid (Table~\ref{tab:supp_grid_best}), the precision and F1 score at all
thresholds (Fig.~\ref{fig:supp_precision_f1}), and the spread of the scores
per task (Figs.~\ref{fig:supp_var_real}--\ref{fig:supp_var_unity}).
Appendix~\ref{sec:appendix_per_task_per_case_real} gives the best accuracy of
every metric on every task (Table~\ref{tab:supp_per_task}) and an example of
the per-execution scores (Fig.~\ref{fig:supp_per_execution_example}).
Appendix~\ref{sec:appendix_bluerov_controllers} compares the references of
the same task under different controllers,
Appendix~\ref{sec:appendix_task_similarity} gives the composite similarity
between all task references, Appendix~\ref{sec:appendix_task_table} lists every
task with its robot, controller, signals, and reference phases, and
Appendix~\ref{sec:appendix_task_spec} gives the size of every task
specification (Table~\ref{tab:supp_task_spec}).

\section{Simulation Controllers and Data Collection}
\label{sec:appendix_controllers}
\begin{table}[!htb]
\centering
\caption{Executions, controllers, and training time per platform. Training
times are wall-clock times of the final qualified run. IK: inverse
kinematics; PD and PID: proportional--derivative and
proportional--integral--derivative control; BC: behavior cloning; DAgger:
dataset aggregation; PPO: proximal policy optimization; TD3: twin delayed deep
deterministic policy gradient; SB3: Stable-Baselines3.}
\label{tab:supp_data_collection}
\scriptsize\setlength{\tabcolsep}{3pt}
\begin{tabular}{>{\raggedright\arraybackslash}p{2.1cm}>{\raggedright\arraybackslash}p{5.6cm}>{\raggedright\arraybackslash}p{4.9cm}>{\raggedright\arraybackslash}p{2.7cm}r}
\toprule
\textbf{Platform} & \textbf{Tasks (robot)} & \textbf{Controller / algorithm} & \textbf{Training time} & \textbf{N} \\
\midrule
Real robot & Insertion, wiping, drawer, microwave door, stacking, reaching, grasping (Franka); bag picking (Unitree G1 with Dex3-1 hands, public dataset~\cite{GenON2026G1Dex3Trash}) & Classical controllers; teleoperation through a whole-body controller & -- & 469 \\
Isaac Sim, classical & 10 manipulation, mobile-manipulation, locomotion, and aerial tasks; underwater navigation (BlueROV2, OceanSim) & IK + joint PD, pose feedback, cascaded PD; cascaded PID & -- & 659 \\
MuJoCo & Box transfer, Go2 stair climbing, insertion, reaching, stacking, stair climbing & \leavevmode Joint-waypoint PD (reaching, stacking); Cartesian force/impedance control (insertion); whole-body joint impedance (G1, Go2) & -- & 343 \\
\midrule
 Isaac Lab, learned policies & Reaching, drawer opening (Franka); pick-and-place (Husky--Franka); drone reaching & BC/DAgger + PPO & 1--11\,min (CPU) & 778 \\
 & Pick-and-place on Mars (Husky--Franka, $g=3.721$\,m/s$^2$) & BC/DAgger + PPO, fine-tuned from the Earth policies & 5--10\,min (CPU) & \\
 & Drone disturbance & Residual PPO & -- & \\
 & Drone landing & PPO; TD3 & 27--69\,min; 75--87\,min (CPU) & \\
 & G1 stair climb & DreamWaQ-style PPO (rsl\_rl), fine-tuned from a pretrained policy & 24\,min (GPU) & \\
 & G1 terrain locomotion & PPO (rsl\_rl) fine-tuned from a pretrained policy; REINFORCE heads in two scenarios & 28--78\,min (GPU, then CPU) & \\
 & Go2 stair climbing; department stair climbing & DreamWaQ-style asymmetric PPO \cite{Nahrendra2023,Nahrendra2026} & 1.7--2.3\,h; 3.7--4.1\,h (GPU, then CPU) & \\
 & Underwater navigation (BlueROV2, OceanSim) & BC/DAgger + TD3 on a NumPy replica of the hydrodynamic model & 3--78\,min (CPU) & \\
\midrule
Gym-PyBullet-Drones & Reaching (PID); reaching (RL); landing (PPO, TD3) & DSL-PID; SB3 PPO; SB3 PPO and TD3 & --; 3\,s; 28\,s and 65\,s (CPU) & 360 \\
PyFlyt & Quadrotor and fixed-wing goal reaching & SB3 PPO & 17\,min; 4\,min (CPU) & \\
\midrule
Unity & One-gate drone racing & ML-Agents PPO + cascaded attitude control & 14\,min (CPU) & 60 \\
\bottomrule
\end{tabular}
\end{table}
\begin{table}[!tb]
\centering
\caption{Controller per simulated task: the reference generator
(the classical reference law, or the learned policy with its action and
rate), the low-level controller that turns the reference into motor
commands, and the rate at which the executions were recorded.}
\label{tab:supp_controller_per_task}
\footnotesize\setlength{\tabcolsep}{3pt}
{\begin{tabular}{>{\raggedright\arraybackslash}p{2.0cm}>{\raggedright\arraybackslash}p{3.6cm}>{\raggedright\arraybackslash}p{5.3cm}>{\raggedright\arraybackslash}p{4.4cm}>{\raggedright\arraybackslash}p{1.4cm}}
\toprule
\textbf{Platform} & \textbf{Task} & \textbf{Reference generator} & \textbf{Low-level controller} & \textbf{Recording} \\
\midrule
Isaac Sim, classical & Franka reaching, insertion, stacking, drawer opening & Tool-pose sequence; gripper aperture & Lula IK + joint PD & 120\,Hz \\
 & AMR navigation & Pose feedback on differential-drive kinematics & Wheel allocation + wheel velocity PD & 120\,Hz \\
 & Drone reaching & Outer position/velocity PD & Attitude PD + rotor allocation & 120\,Hz \\
 & G1 box transfer; G1 stair climbing & Paired hand poses; foot trajectories, with pelvis reference & Bimanual IK / analytic leg IK + joint PD; pelvis harness & 120\,Hz \\
 & Go2 stair climbing & Contact-gated foot targets & Leg IK + joint PD; base-assistance wrench & 120\,Hz \\
 & Husky--Franka pick-and-place & Pose feedback (base); tool-pose sequence (arm) & Wheel velocity PD; Lula IK + joint PD & 120\,Hz \\
 & BlueROV2 navigation & Cascaded PID (position, velocity, line-of-sight heading) & Roll/pitch PD + thrust allocation (8 thrusters) & 120\,Hz \\
\midrule
Isaac Lab, learned policies & Franka reaching, drawer opening & PPO, 20\,Hz: tool velocity ($\le0.18$\,m/s) + aperture & Workspace projection, Lula IK + joint PD & 120\,Hz \\
 & Drone reaching, disturbance, landing & PPO (landing also TD3), 20\,Hz: world-frame velocity ($\le0.65$\,m/s) & Velocity loop + attitude PD + rotor allocation & 120\,Hz \\
 & Husky--Franka pick-and-place (Earth, Mars) & PPO, 20\,Hz: base twist ($\le0.30$\,m/s, $0.65$\,rad/s), arm velocity ($\le0.15$\,m/s), aperture & Wheel allocation + wheel velocity PD; IK + joint PD & 120\,Hz \\
 & BlueROV2 navigation & TD3, 20\,Hz: body velocity fraction + yaw rate & PID velocity/attitude loops + thrust allocation & 120\,Hz \\
 & G1 stair climb, G1 terrain locomotion & PPO (rsl\_rl), 50\,Hz: joint-position offsets & Joint PD & 200\,Hz \\
 & Go2 stair climbing, department stair climbing & Asymmetric PPO, 40\,Hz: joint-position offsets & Joint PD & 120\,Hz \\
\midrule
MuJoCo & KUKA reaching, stacking & Joint-waypoint sequence & Joint PD & 1\,kHz \\
 & KUKA insertion & Tool-pose sequence & Cartesian force/impedance control & 1\,kHz \\
 & G1 box transfer, G1 and Go2 stair climbing & Hand/foot trajectories & Whole-body joint impedance (PD) & 500\,Hz \\
\midrule
Gym-PyBullet-Drones & Reaching (PID) & Goal pose & DSL-PID cascade & 60\,Hz \\
 & Reaching (RL); landing (PPO, TD3) & SB3 policy: progress rate of a smooth reference & DSL-PID cascade & 60; 30\,Hz \\
PyFlyt & Quadrotor, fixed-wing reaching & SB3 PPO: waypoint-environment actions & PyFlyt built-in flight control & 30\,Hz \\
\midrule
Unity & One-gate drone racing & ML-Agents PPO, 30\,Hz: body velocity + yaw rate & Cascaded attitude + rotor-thrust control & 120\,Hz \\
\bottomrule
\end{tabular}}
\end{table}

Table~\ref{tab:supp_data_collection} lists the platforms, tasks,
controllers, and the number of executions of every dataset, and
Table~\ref{tab:supp_controller_per_task} gives, for every simulated task, the
reference generator, the low-level controller that turns the reference into
motor commands, and the recording rate. The rest of this appendix specifies the
classical controllers (Sec.~\ref{subsec:isaac_controller_math}), the reinforcement-learning (RL)
pipeline and the interface between each learned policy and its low-level
controller (Sec.~\ref{subsec:rl_controller_math}), and the training procedure,
the reward, and the qualification and recording protocol of every learned
policy (Sec.~\ref{subsec:rl_training_rewards}).

\subsection{Classical Controllers}
\label{subsec:isaac_controller_math}

The Isaac Sim experiments use task-dependent reference generators followed
by explicit feedback controllers. Manipulation references are converted
into joint targets through inverse kinematics (IK); mobile-base references
are converted into wheel velocities; and flight references are converted
into attitude, thrust, and rotor commands. All joint-level
feedback is a saturated joint-position proportional--derivative (PD) law
with feedforward compensation,
$\tau_q=\operatorname{sat}_{\tau_{\max}}\!\left(K_p(q_d-q)+K_d(\dot q_d-\dot q)+\tau_{\mathrm{ff}}\right)$;
wheel drives use the same law with zero position stiffness, so that they
track a velocity rather than a wheel angle.
Franka reaching, insertion, stacking, and drawer opening all use
\emph{Lula IK followed by joint-position PD control}; Lula
\cite{NVIDIALulaKinematics} computes a joint configuration for the desired
tool pose, and the joint reference is advanced toward it by a bounded
increment per step. The four tasks differ in their reference sequences:
reaching specifies a target tool pose; insertion specifies approach,
alignment, and insertion poses; stacking specifies pickup, lift, transport,
and placement poses; and drawer opening specifies handle approach and pulling
motion. Gripper aperture is commanded separately.
The autonomous mobile robot (AMR) and the Husky base use measured planar
position and heading to generate forward velocity and yaw-rate
commands through pose-feedback control on differential-drive
kinematics\cite{Kanayama1990Tracking}: the forward velocity is
gated by the bearing error, a terminal heading loop with anti-windup integral
action takes over once the position is captured, and the limited twist is
allocated to the wheel velocities. The Husky--Franka arm uses the same Lula IK
and joint PD as the Franka tasks, with the arm-local target transformed
through the moving base pose.
The deterministic drone controller uses an outer position/velocity PD loop
and an inner attitude PD loop, with the standard separation
between translational force and attitude control \cite{Lee2010Quadrotor}:
the outer loop requests a world-frame force, the desired attitude aligns the
thrust axis with it, the inner loop computes a body moment from the rotation
error and the angular rate, and thrust and moment are allocated to the four
rotors through the inverse allocation matrix, with a first-order motor lag
and a quadratic speed--thrust map.
The G1 box-transfer and stair-climbing controllers convert
paired hand poses (bimanual IK) or stance- and swing-foot trajectories
(analytic leg IK) into joint references tracked by joint PD, with a pelvis
harness, a saturated and rate-limited PD law on the pelvis pose, supplying
bounded assistance; Go2 stair climbing advances between foot-target stages
only when every supporting foot reports contact with a normal force above
its threshold, and realizes each stage with leg IK, joint PD, and a bounded
base-assistance wrench of the same form.

The BlueROV2 Heavy model and the barometer come from OceanSim
\cite{Song2025OceanSim}. PhysX integrates the rigid body with gravity at
120\,Hz, and every step one aggregated body wrench is applied,
\begin{equation}
 \tau = \tau_{\mathrm{thr}} + g_B(\eta) - D(\nu_r)\nu_r - M_A\dot\nu_r - C_A(\nu_r)\nu_r ,
 \label{eq:sim_rov_wrench}
\end{equation}
where $\nu_r$ is the body velocity relative to the water current, $g_B$ is
the buoyancy $\rho V g$ acting at the center of buoyancy (reduced when the
hull breaks the surface), $D(\nu_r)=D_l+D_q|\nu_r|$ contains the linear and
quadratic damping, and $M_A$, $C_A$ are the added-mass and Coriolis terms
with the BlueROV2 coefficients of \cite{Wu2018BlueROV}. Eight T200 thrusters
(four vectored horizontal and four vertical) have a 0.05\,s motor lag and a
quadratic RPM--thrust map; a body wrench is allocated to them by the
pseudo-inverse of the $6\times8$ allocation matrix. The classical controller
is a cascaded proportional--integral--derivative (PID) controller: the position error gives a desired velocity
$v_d=\min(0.45,0.6\lVert e\rVert)\,e/\lVert e\rVert$, a velocity proportional--integral (PI) loop with
damping feed-forward gives the force, the heading follows the line of sight
during transit and the goal yaw near the goal, and a PD loop holds roll and
pitch. Each recorded row contains ground-truth pose and twist, noisy inertial measurement unit (IMU) and
barometer readings, the buoyancy, drag, and added-mass wrenches, and the
commanded thrust, thrust, RPM, and force vector of each thruster.

\subsection{RL Pipeline: Learned Policies and Low-Level Controllers}
\begin{figure}[!tb]
    \centering
    \includegraphics[width=\textwidth]{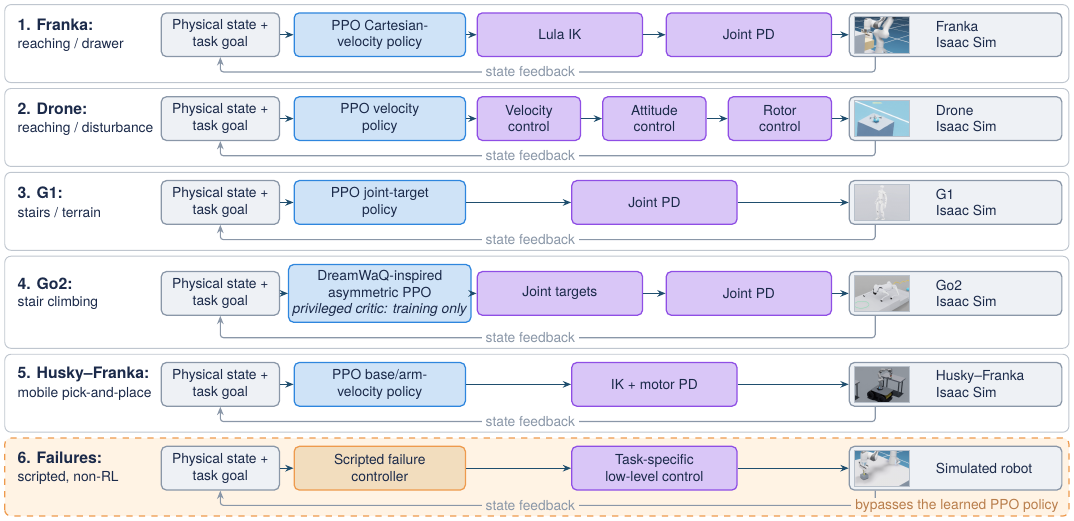}
    \caption{RL pipeline used in our simulated RL experiments.}
    \label{fig:rl_pipeline}
\end{figure}
\label{subsec:rl_controller_math}

The RL pipeline uses learned policies to generate motion commands while
retaining the task's low-level feedback controller. The policies are
trained with proximal policy optimization (PPO)\cite{Schulman2017PPO},
except where Table~\ref{tab:supp_data_collection} names twin delayed
deep deterministic policy gradient (TD3) \cite{Fujimoto2018TD3}.
For observation $o_k$, controller memory $\eta_k$, and policy parameters
$\theta$, the hierarchy is
\begin{equation}
 a_k\sim\pi_\theta(\cdot\mid o_k,\eta_k),\qquad
 u_n=\mathcal K_i(a_{k(n)},\chi(t_n)).
 \label{eq:rl_selected_hierarchy}
\end{equation}
The task-dependent map $\mathcal K_i$ includes command integration, IK,
wheel or rotor allocation, and motor feedback as appropriate. A Cartesian
velocity action is therefore distinct from a joint target, and neither
is automatically a directly commanded motor torque. Fig.~\ref{fig:rl_pipeline} shows the resulting pipeline for every learned task.

For the principal Franka, Husky, and drone-reaching policies, the actor
and critic are separate multilayer perceptrons with two 64-unit hidden
layers and hyperbolic-tangent activations; the actor outputs the
mean of a diagonal Gaussian over normalized observations, the sampled action
is squashed by $\tanh$ into $[-1,1]$, and deterministic collection uses the
actor mean. Each policy observes the task state, its previous action, and
the elapsed episode fraction; the actions and their limits are listed in
Table~\ref{tab:supp_controller_per_task}. The Franka velocity action is
integrated into a pose reference projected onto the permitted workspace,
Lula IK converts the integrated pose reference into joint targets, and
joint-position PD produces the motor response. The drone policy
velocity replaces the position-restoring term of the outer loop and is
tracked by the velocity loop, the attitude loop, and the rotor allocation of
the classical controller; in the disturbance task, an applied disturbance
changes the physical motion to which the feedback loops respond; it is not
an additional policy action. The Husky--Franka base twist passes
through differential-drive allocation, and the arm velocity is integrated in
the arm-base frame and converted by IK into joint targets; unlike the
deterministic mobile controller, the base-velocity reference originates
from the PPO policy rather than the wheel pose-feedback reference law.
G1 locomotion uses a PPO policy that directly specifies joint-position
offsets, added to the nominal posture and tracked by joint PD.
This is a learned joint-target architecture: analytic leg IK and the pelvis
harness of the deterministic stair controller are not inserted between the
policy and the joint drives.
Go2 uses a DreamWaQ-inspired locomotion policy with a history-based context
estimator and asymmetric actor--critic training
\cite{Nahrendra2023},\cite{Pinto2018Asymmetric},\cite{Nahrendra2026}. The
deployed actor uses proprioceptive history and estimated context, whereas
the training critic also receives privileged physical information from
simulation; the privileged input is used during training only.
The BlueROV2 TD3 policy outputs a body velocity fraction and a
yaw-rate command at 20\,Hz; the velocity is scaled by the speed
limit $\mathrm{clip}(0.6d,0.06,0.5)$\,m/s and tracked by the same velocity
and attitude loops as the PID controller, followed by the same thrust
allocation. The failures of this task are produced by the same fault
injections as for the PID controller.

\emph{Failures.} The deliberately non-RL failure executions use scripted
failure controllers, not PPO inference. A script selects the prescribed
incorrect motion or action sequence for its failure scenario:
\begin{equation}
 a_k^{\mathrm{fail}}=\pi_{\mathrm{script}}(o_k,\sigma_k,t_k),
 \qquad u_n=\mathcal K_i(a_{k(n)}^{\mathrm{fail}},\chi(t_n)).
 \label{eq:rl_scripted_failure_controller}
\end{equation}
Here $\sigma_k$ is script memory or its current stage. The task's actuator
interface remains active, so the scripted commands still generate a
physical execution through IK, joint or wheel feedback, or flight control
as appropriate. These trajectories are distinguished from failures of a
learned policy: the former are generated by scripted controllers, while
the latter arise during policy-controlled execution.

\subsection{Training Procedures, Rewards, and Recording Protocol}
\label{subsec:rl_training_rewards}
\begin{table}[!tb]
\centering
\caption{Hyperparameters of the RL algorithms used for data collection; $^{a}$landing / BlueROV2; GAE: generalized advantage estimation.}
\label{tab:rl_hyperparameters}
\scriptsize\setlength{\tabcolsep}{3pt}
\begin{tabular}{lcccccc}
\toprule
 & \multicolumn{2}{c}{\textbf{Isaac Sim / Isaac Lab}} & \multicolumn{3}{c}{\textbf{PyBullet (SB3)}} & \textbf{Unity} \\
\cmidrule(lr){2-3}\cmidrule(lr){4-6}\cmidrule(lr){7-7}
\textbf{Hyperparameter} & PPO & TD3 & Landing PPO & Landing TD3 & PyFlyt PPO & ML-Agents PPO \\
\midrule
Policy network & $2\times64$, tanh & $2\times256$, ReLU & $2\times32$ & $2\times32$ & $2\times64$ & $3\times256$ \\
Learning rate & $3\!\times\!10^{-4}$ & $3\!\times\!10^{-4}$ & $5\!\times\!10^{-4}$ & $8\!\times\!10^{-4}$ & $3\!\times\!10^{-4}$ & $3\!\times\!10^{-4}$ (linear) \\
Discount $\gamma$ & 0.99 & 0.99 & 0.99 & 0.99 & 0.995 & 0.995 \\
GAE $\lambda$ & 0.95 & -- & 0.95 & -- & 0.95 & 0.95 \\
Clip ratio & 0.2 & -- & 0.2 & -- & 0.2 & 0.2 \\
Epochs / minibatches & 4 / 128 samples & -- & 8 / 128 samples & -- & 10 / 128 samples & 3 / 1024 samples \\
Rollout length & 256 & -- & 512 & -- & 1024 & 128 \\
Entropy coefficient & $10^{-3}$ & -- & 0 & -- & 0 & $2\!\times\!10^{-3}$ \\
Replay buffer / batch & -- & $5\!\times\!10^{5}$ / $4\!\times\!10^{5}$$^{a}$, 256 & -- & $6\!\times\!10^{4}$ / 128 & -- & -- \\
Target update $\tau$ / policy delay & -- & 0.005 / 2 & -- & 0.005 / 2 & -- & -- \\
Target noise / clip & -- & 0.2 / 0.5 & -- & 0.2 / 0.5 & -- & -- \\
Parallel environments & 1 & 1 & 2 & 1 & 2 & 1 \\
Training budget & 10--880 updates & $\approx2\!\times\!10^{5}$ / $2\!\times\!10^{3}$--$1.1\!\times\!10^{5}$ steps$^{a}$ & $3\!\times\!10^{4}$ steps & $3\!\times\!10^{4}$ steps & $3\!\times\!10^{5}$--$10^{6}$ steps & $5\!\times\!10^{5}$ steps \\
\bottomrule
\end{tabular}
\end{table}
\begin{table}[!tb]
\centering
\caption{Training of every learned policy: initialization and
algorithm, what the reward rewards, and what ends an episode.}
\label{tab:supp_training_summary}
\scriptsize\setlength{\tabcolsep}{3pt}
\setlength{\aboverulesep}{0.15ex}\setlength{\belowrulesep}{0.25ex}
{\begin{tabular}{>{\raggedright\arraybackslash}p{2.0cm}>{\raggedright\arraybackslash}p{6.3cm}>{\raggedright\arraybackslash}p{5.4cm}>{\raggedright\arraybackslash}p{3.6cm}}
\toprule
\textbf{Platform and policy} & \textbf{Initialization and algorithm} & \textbf{Reward} & \textbf{Termination and time limit} \\
\midrule
Isaac Sim: Franka reaching and drawer opening (PPO) &
Behavior cloning from a scripted teacher, then PPO; the drawer policy adds one or two rounds of DAgger relabeling. &
Progress-potential increase (reaching: end-effector--goal distance; drawer: hand--handle distance, drawer travel, verified grasp, release); small action, speed, and time costs; settling bonus near the goal; $+20$ success, $-5$ leaving the safe workspace, $-1$ timeout. &
Reaching: success after $0.8$\,s within $0.035$\,m of the goal below $0.025$\,m/s; 20\,s limit. Drawer: travel of at least $0.16$\,m with the drawer at rest for $0.5$\,s; 40\,s limit. \\
\midrule
Isaac Sim: drone reaching, landing, and disturbance (PPO; landing also TD3) &
Reaching: behavior cloning, DAgger, PPO. Landing: from scratch, once with PPO and once with TD3 (the same task, robot, and scenarios under two algorithms). Disturbance: frozen wind-aware baseline plus a zero-initialized linear residual on the six wind channels; gusts of $0.004$--$0.012$\,N after $0.8$\,s during training. &
Decrease of the position error; proximity bonus; small speed, action, and tilt costs; settling bonus; $+10$ success, $-10$ crash or escape. Disturbance adds two training-only terms: a capped position cost per step and a terminal-hold rule that withholds the success bonus until a fresh $0.8$\,s hold is verified ($+10$) or lost ($-10$). &
Success: 1\,s within $0.08$\,m, tilt below $0.18$\,rad, speed below $0.1$\,m/s, angular speed below $0.2$\,rad/s. Crash: $z<0.06$\,m ($0.025$\,m for landing) or tilt above $1.35$\,rad. Escape: 6\,m radius or 4\,m height. 24\,s limit. \\
\midrule
Isaac Sim: Husky--Franka pick-and-place on Earth and on Mars (PPO) &
Earth: behavior cloning, one to three DAgger rounds, then PPO; seven stages (navigate to the pickup, approach, grasp, lift, transport, place, release). Mars: from the Earth-qualified policy of the same scenario, DAgger rounds labeled by the scripted controller on Mars, then PPO; scenario 3 (no docking under Mars traction) was re-initialized from the Mars-qualified scenario-2 policy and refit on all its Mars DAgger data. &
Increase of a stage-indexed potential (three per completed stage minus the distance the current stage still has to close); small action and tilt costs; a cost keeping the base still while the arm works; $+15$ success, $-10$ failure. Same reward on Mars, in a scene with regolith ground (friction $0.75/0.65$), rocks outside the workspace, and gravity $3.721$\,m/s$^2$. &
Success: cube on target (within $0.035$\,m horizontally, $0.025$\,m vertically), gripper released, base stable for 1\,s. Failure: grasp or lift before docking, tilt above $0.55$\,rad, dropped cube, base over 5\,m from its start. 90\,s limit. \\
\midrule
Isaac Sim: BlueROV2 underwater navigation (TD3), trained on a NumPy replica of the hydrodynamic model &
Random horizontal currents (0--0.10\,m/s) and thruster gains (standard deviation 4\,\%, clipped to $\pm10$\,\%). Actor: behavior cloning of the navigation law in the action space and five DAgger rounds; critic warmed up for 20,000 updates with the actor frozen; TD3 (Isaac Sim TD3 column of Table~\ref{tab:rl_hyperparameters}) then fine-tunes the actor at a reduced learning rate: $10^{-5}$ in scenarios 1 and 2 (qualified after $1.05\times10^5$ and $1.1\times10^5$ steps), $10^{-6}$ in scenario 3 (qualified after $2\times10^3$ steps; larger actor updates destabilized it). TD3 from scratch did not learn to stop at the goal. &
Decrease of the goal distance; proximity and heading-alignment bonuses; small action and time costs; $+1$ per step at the goal (within 0.15\,m, below 0.05\,m/s, within $10^\circ$ of the goal yaw); $+100$ success, $-50$ escape. &
Success: 1.5\,s at the goal. Escape: leaving the water column or moving more than 12\,m from the goal. \\
\midrule
Isaac Lab: G1 stair climbing and terrain locomotion (PPO in rsl\_rl at 50\,Hz; physics at 200\,Hz) &
Stairs: from a pretrained DreamWaQ-style G1 phase policy (actor mean weights, encoder frozen), fine-tuned with continuous-clock PPO on scenario~1, then adapted per scenario with a command-gated gait clock. Terrain: from the qualified stair policy, with pelvis pushes of 12--20\,N; in scenarios~2 and~3 a frozen PPO actor plus a small REINFORCE head that selects, once near the goal, a terminal feedback gain (11 options) or a stopping amplitude (3 options), trained on the undiscounted return of the same reward. &
Stairs: tracks a forward command of $0.2$\,m/s with lateral and yaw correction; rewards the advance of base and feet over the three treads and a quiet, upright stance on the top step; penalizes tilt and lateral drift; $+50$ success, $-10$ failure. Terrain: tracking of a goal-directed velocity command limited to $0.25$\,m/s; decrease of the goal distance; quiet stop at the goal; small action-rate cost; $+50$ success, $-25$ failure. &
Stairs: 60\,s limit; failure on a fall ($z<0.35$\,m or tilt above $1.05$\,rad), leaving the stair area, or stair contact by any link other than a foot. Terrain: success requires a $0.8$\,s hold; 45\,s limit. \\
\midrule
Isaac Lab: Go2 stair and department-stair climbing (asymmetric PPO at 40\,Hz) &
DreamWaQ-style asymmetric actor--critic PPO \cite{Nahrendra2023,Nahrendra2026,Pinto2018Asymmetric}: the actor sees a history of five proprioceptive frames and 187 terrain heights; the critic additionally sees privileged velocity, height-scan, foot-force, and foothold information (303 inputs). The department policy starts from the Go2 stair policy and adds a base-height reward term. &
Tracks commanded planar velocity and yaw rate; rewards the advance of base and feet over three risers and every new stair level a foot reaches (at most 12 per episode); penalizes tilt, flight phases, torques, joint velocities, and action changes; asks for a supported, quiet, upright stance with final footholds inside the top tread; $+20$ success (paid once after a 2--3\,s hold), $-5$ failure. &
20\,s limit. A fall (tilt above $1.10$\,rad or base below $0.11$\,m), leaving the corridor, or stair contact by any link other than a foot. \\
\midrule
Gym-PyBullet-Drones: landing (PPO and TD3) and reaching (PPO) &
Stable-Baselines3 \cite{Raffin2021SB3}; the policy outputs a scalar $a\in[-1,1]$ that sets how fast a smooth reference advances from the start to the goal; the DSL-PID controller tracks the reference (under wind for landing). &
Progress of the reference minus small time, tracking-error, and speed costs. Landing: $+30$ touchdown, $-30$ crash, collision, or escape. Reaching: $+8$ when the reference reaches the goal; penalty proportional to the missing progress at the limit. &
Landing: touchdown within $0.13$\,m of the pad below $0.4$\,m/s held for $0.25$\,s; crash, collision, or escape; 10\,s limit. Reaching: 100-step limit. \\
\midrule
PyFlyt: quadrotor and fixed-wing waypoints (PPO) &
Stable-Baselines3 \cite{Raffin2021SB3} on the PyFlyt waypoint environments \cite{Tai2023PyFlyt} with one fixed target per scenario and a mild wind field. Quadrotor: $10^6$ steps with a goal-tolerance curriculum from $0.5$\,m to $0.1$\,m; fixed wing: $3\times10^5$ steps. &
Decrease of the target distance plus a proximity term, minus a small time cost (and a yaw-rate penalty for the quadrotor); $+100$ reaching the target, $-100$ collision or leaving the flight dome. &
Collision or leaving the flight dome. \\
\midrule
Unity: drone racing (ML-Agents PPO \cite{Juliani2018Unity,Ghanbarnejad2025QuadUnity} at 30\,Hz) &
Lateral, forward, and vertical velocity and yaw-rate commands to a cascaded attitude and rotor-thrust controller; $5\times10^5$ steps, with a light wind in 35\% of the episodes. &
Per 120\,Hz physics tick: decrease of the distance to the gate center and an upright body axis, minus a small time cost and an angular-rate cost; $+10$ gate crossed inside its aperture, $-4$ outside, $-5$ any collision. &
Crossing the gate inside its aperture. \\
\bottomrule
\end{tabular}}
\end{table}

This subsection gives the training procedure and the reward function of every
learned policy used for data collection. Every reward is the one
in the training code and is summarized here by what it rewards and by what
terminates an episode; the policy period in Isaac Sim is $0.05$\,s (physics at
120\,Hz, policy at 20\,Hz). Every
policy had to pass ten of ten clean, deterministic evaluation episodes per
scenario, each success holding for a further $0.8$\,s while the policy keeps
acting, before its frozen checkpoint was used to record data.
Table~\ref{tab:rl_hyperparameters} lists the hyperparameters of all algorithms.

Table~\ref{tab:supp_training_summary} summarizes the training of
every learned policy.

\emph{Recording protocol.} Every simulated dataset was recorded
with the controller or the frozen, qualified checkpoint of
Table~\ref{tab:supp_controller_per_task}, in the scenarios of the task
(different start and goal configurations), at the recording rate of that
table. Successes are the executions in which the controller or policy
completed its task; failures were produced by the scripted failure
controllers of Sec.~\ref{subsec:rl_controller_math}, by the fault injections
of the BlueROV2 task, and by the perturbations listed in Section~\ref{subsec:sim_setup}
(pushes or gusts while a policy is running, reduced actuator strength, and
obstacles on the path). The recorded signals, the tracked frame, and the
measurement noise of every dataset are documented with the released dataset.

\section{Simulated Tasks}
\label{sec:appendix_environments}
\begin{figure}[!htb]
    \centering
    \includegraphics[width=\textwidth]{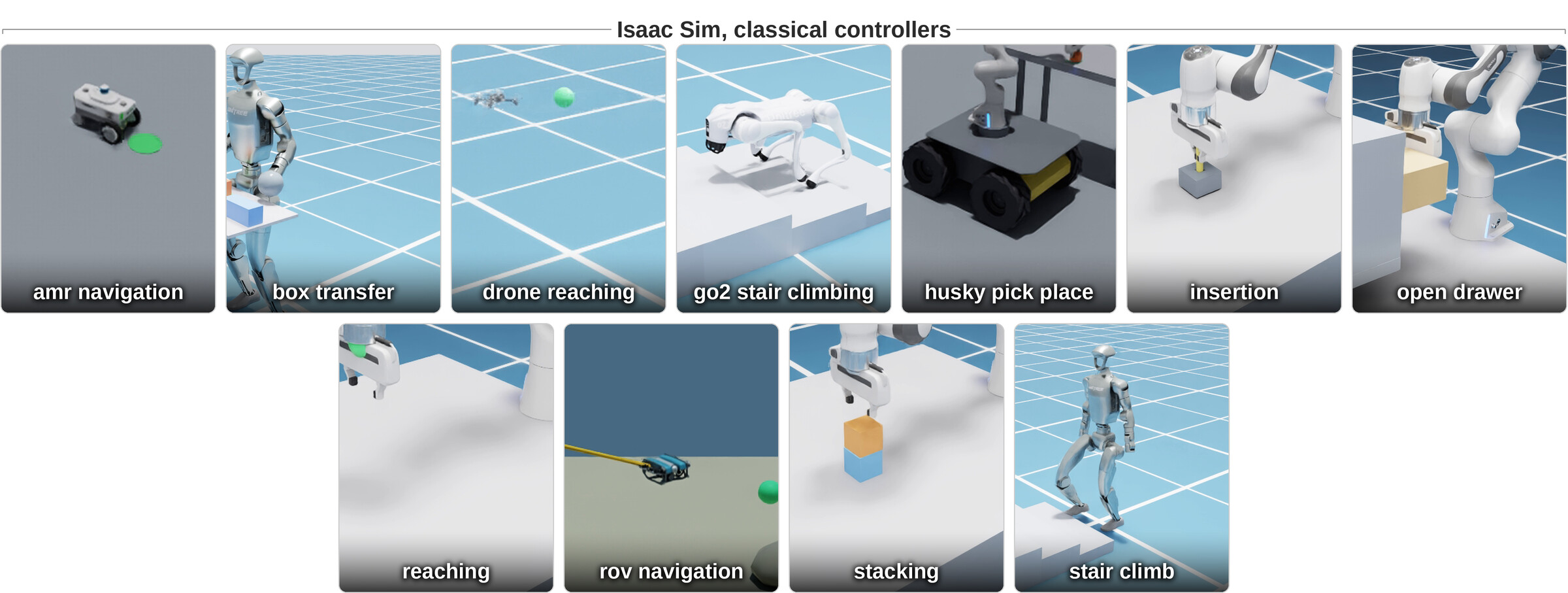}
    \caption{Isaac Sim, classical controllers: one frame of a successful execution of each task.}
    \label{fig:supp_tasks_isaac_sim}
\end{figure}

\begin{figure}[!htb]
    \centering
    \includegraphics[width=\textwidth]{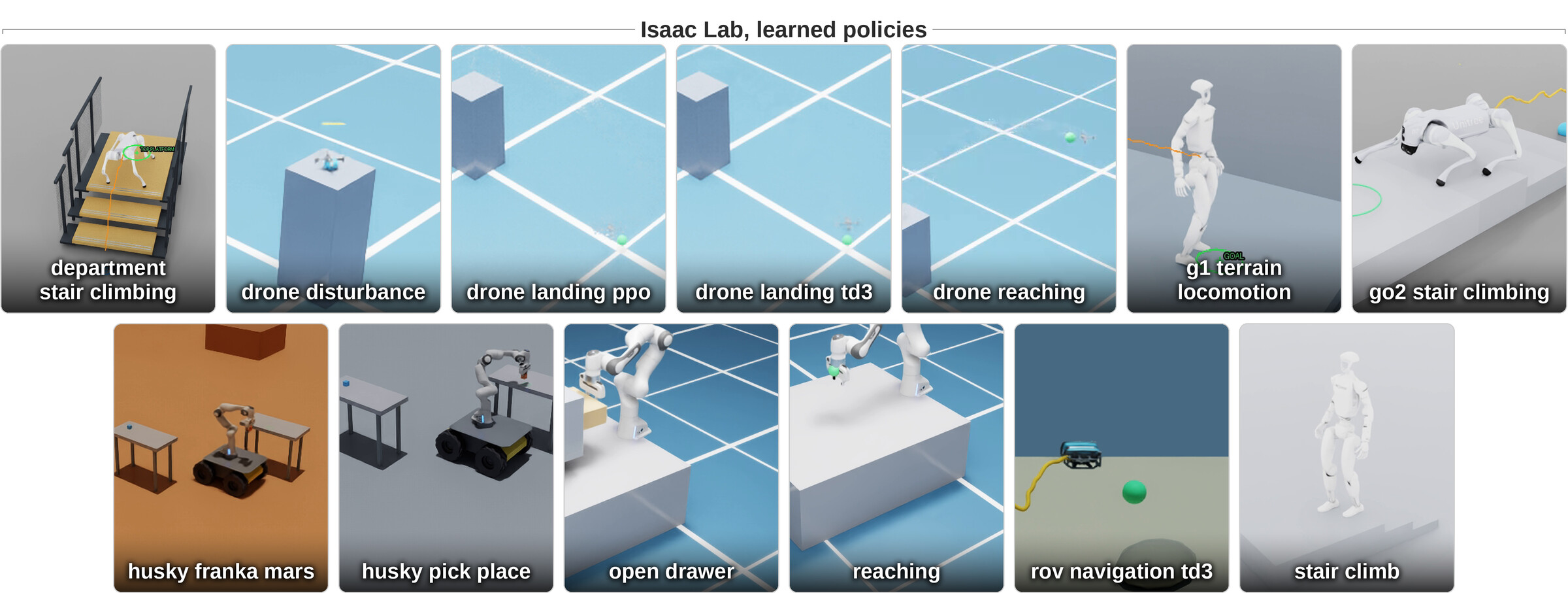}
    \caption{Isaac Lab, learned policies: one frame of a successful execution of each task.}
    \label{fig:supp_tasks_isaac_lab}
\end{figure}

\begin{figure}[!htb]
    \centering
    \includegraphics[width=\textwidth]{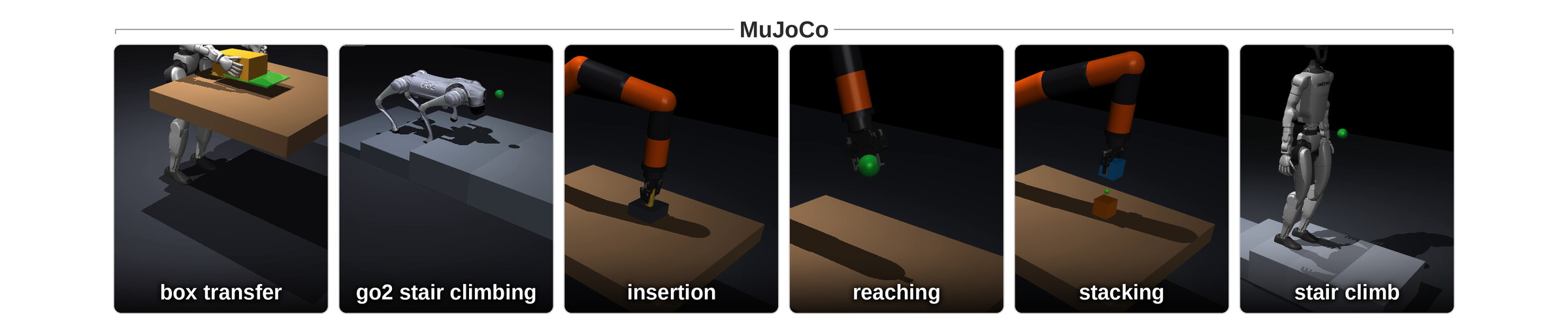}
    \caption{MuJoCo: one frame of a successful execution of each task.}
    \label{fig:supp_tasks_mujoco}
\end{figure}

\begin{figure}[!htb]
    \centering
    \includegraphics[width=\textwidth]{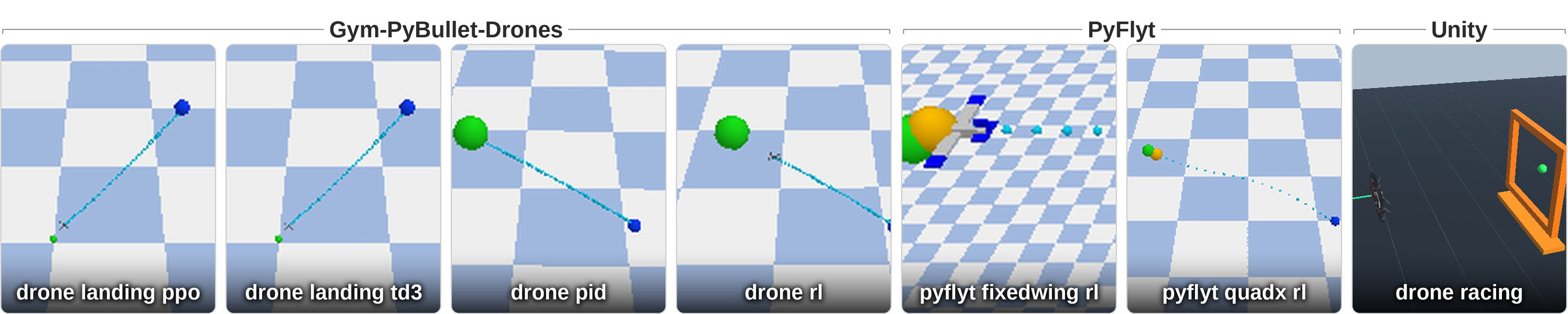}
    \caption{Gym-PyBullet-Drones, PyFlyt, and Unity: one frame of a successful execution of each task.}
    \label{fig:supp_tasks_drones}
\end{figure}

Figures~\ref{fig:supp_tasks_isaac_sim}--\ref{fig:supp_tasks_drones}
show one frame of a successful scenario-1 execution of every simulated task,
grouped by platform (the real-robot environments are in Fig.~\ref{fig:real_environments}). The frames are taken from the recordings of the executions in the
dataset; the information panel that the Isaac Sim recorder draws over the scene
is cropped out, and nothing else is altered.

\section{Classification Results per Platform}
\label{sec:appendix_classification}
\begin{figure}[!tb]
    \centering
    \subfloat[Precision of every metric (rows) at every similarity threshold (columns) on each platform; the fixed threshold $\tau_k$ of each metric is outlined.\label{fig:supp_precision}]{\includegraphics[width=0.9\textwidth]{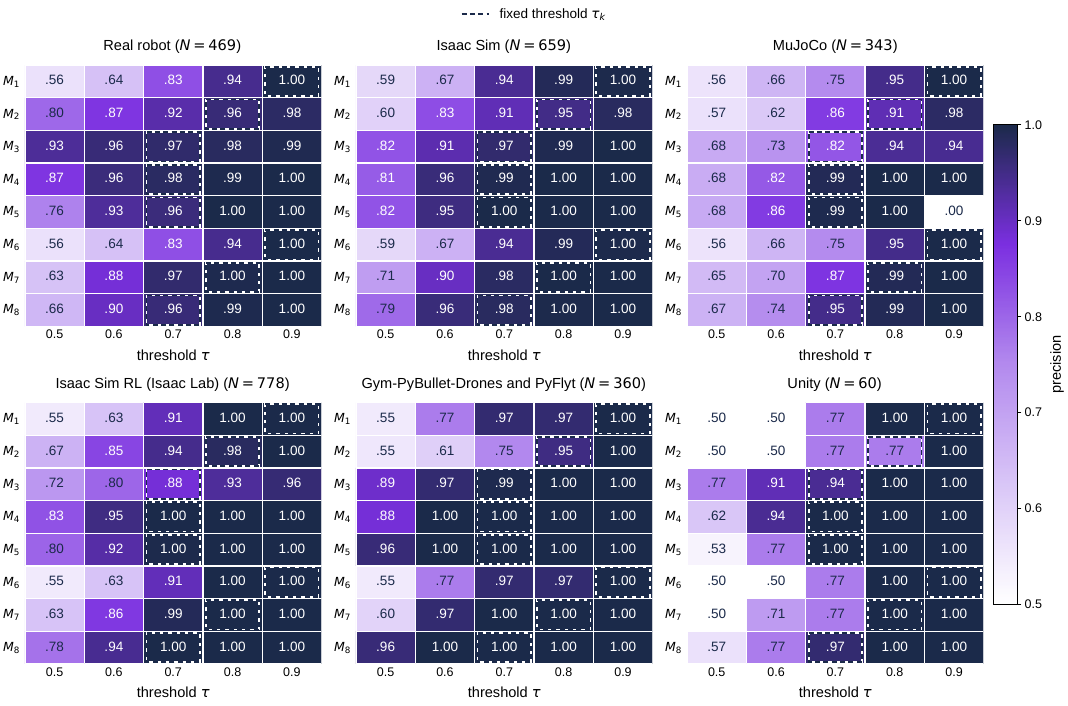}}\\[0.2ex]
    \subfloat[F1 score of every metric (rows) at every similarity threshold (columns) on each platform; the fixed threshold $\tau_k$ of each metric is outlined.\label{fig:supp_f1}]{\includegraphics[width=0.9\textwidth]{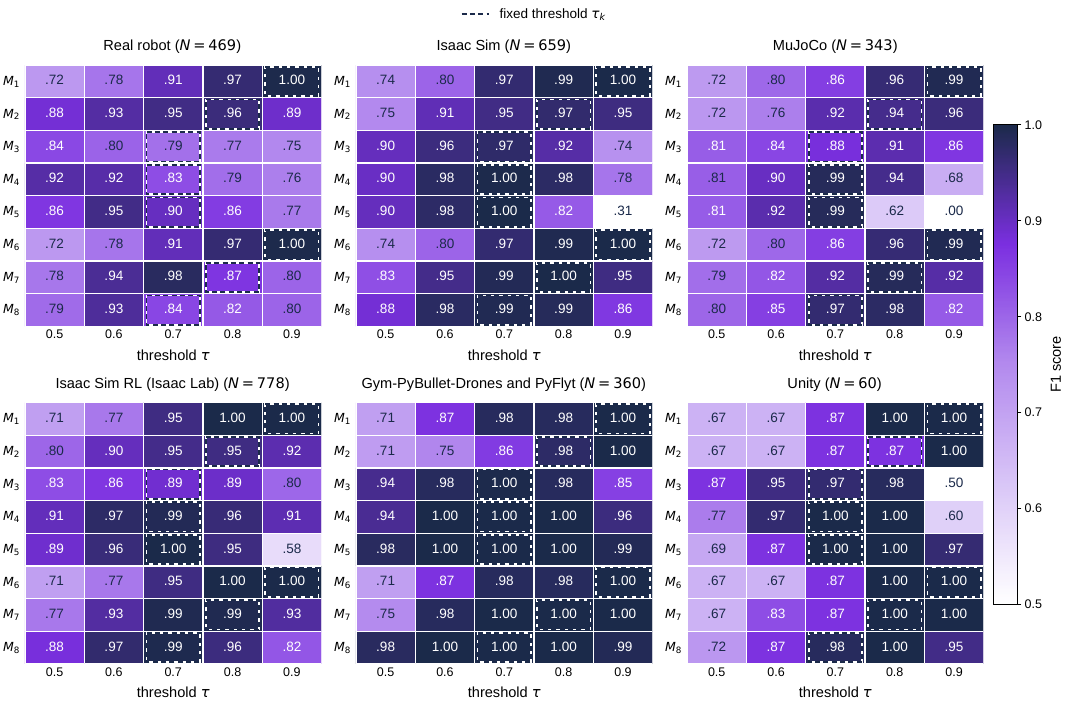}}
    \caption{Precision and F1 score of every metric at every threshold on each platform.}
    \label{fig:supp_precision_f1}
\end{figure}

\begin{figure}[!tb]
\centering
\includegraphics[width=0.95\textwidth]{Final_Plots/results/spread/real.pdf}
\caption{Real robot: mean (marker) and range (bar) of the similarity of successful (blue) and failed (orange) executions per task for metrics $M_1$--$M_8$; dashed: fixed threshold $\tau_k$ (Fig.~\ref{fig:similarity_ranges}, repeated here).}
\label{fig:supp_var_real}
\vspace{1ex}
\includegraphics[width=0.95\textwidth]{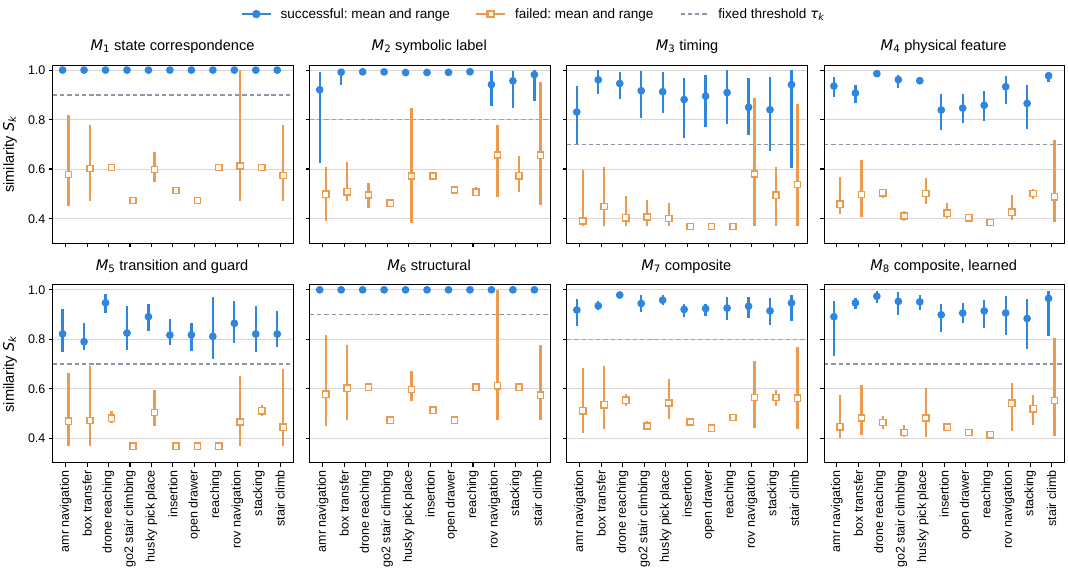}
\caption{Isaac Sim, classical controllers: mean (marker) and range (bar) of the similarity of successful (blue) and failed (orange) executions per task for metrics $M_1$--$M_8$; dashed: fixed threshold $\tau_k$.}
\label{fig:supp_var_isaac}
\end{figure}

\begin{figure}[!tb]
\centering
\includegraphics[width=0.95\textwidth]{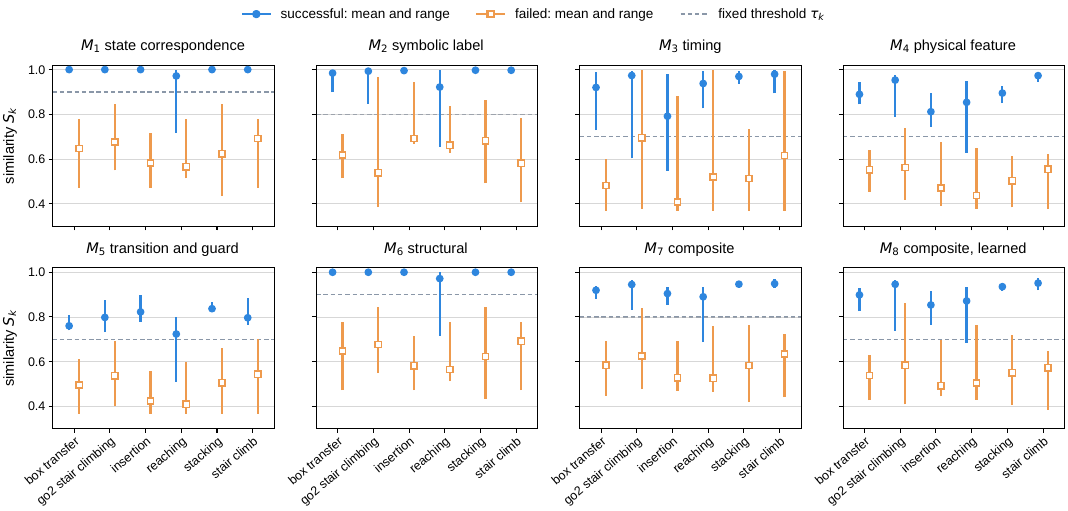}
\caption{MuJoCo: mean (marker) and range (bar) of the similarity of successful (blue) and failed (orange) executions per task for metrics $M_1$--$M_8$; dashed: fixed threshold $\tau_k$.}
\label{fig:supp_var_mujoco}
\vspace{1ex}
\includegraphics[width=0.95\textwidth]{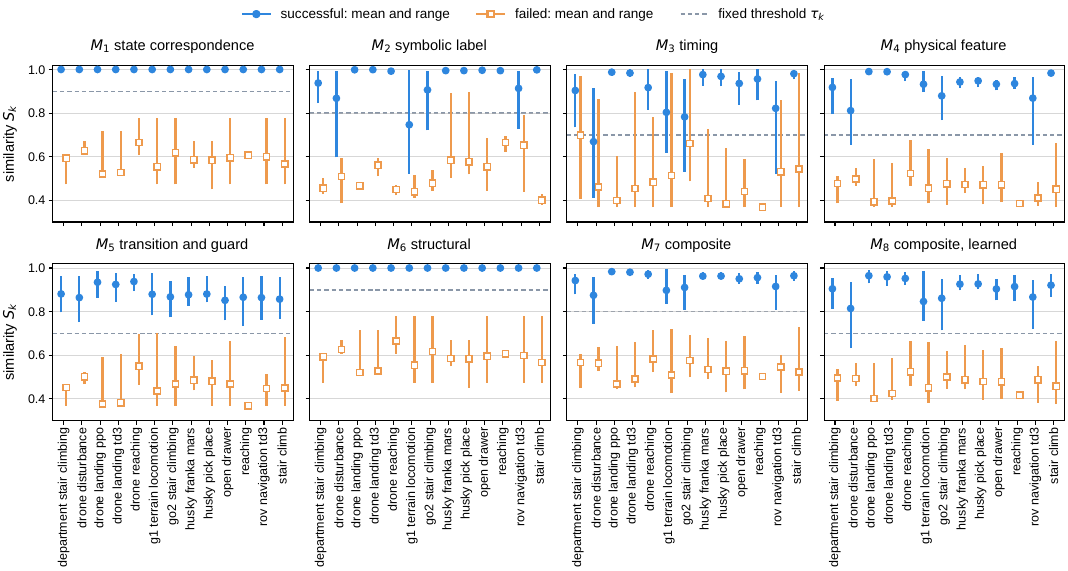}
\caption{Isaac Sim and Isaac Lab, learned policies: mean (marker) and range (bar) of the similarity of successful (blue) and failed (orange) executions per task for metrics $M_1$--$M_8$; dashed: fixed threshold $\tau_k$.}
\label{fig:supp_var_rl}
\end{figure}

\begin{figure}[!tb]
\centering
\includegraphics[width=0.95\textwidth]{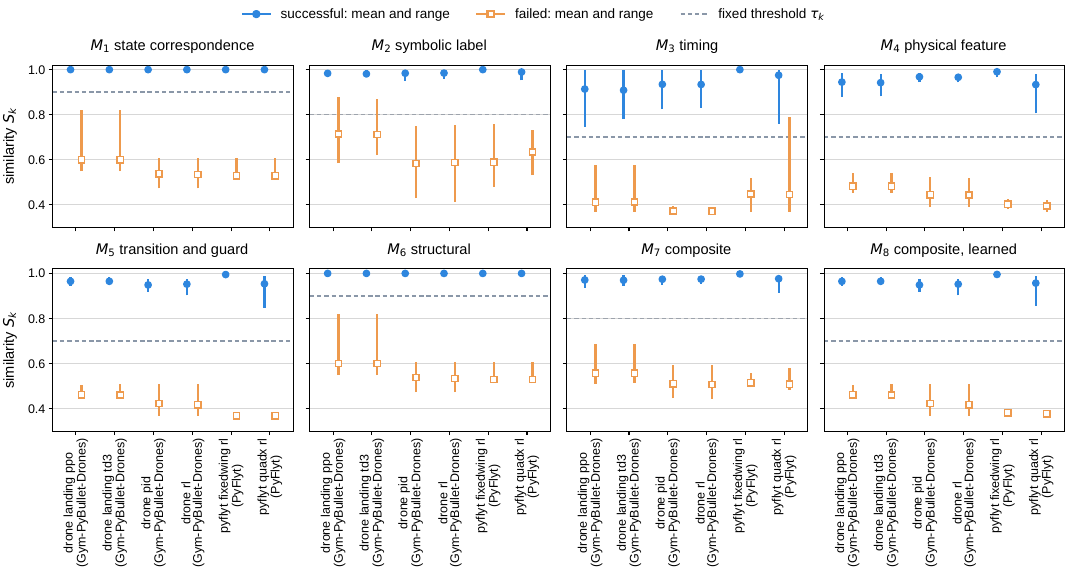}
\caption{Gym-PyBullet-Drones and PyFlyt: mean (marker) and range (bar) of the similarity of successful (blue) and failed (orange) executions per task for metrics $M_1$--$M_8$; dashed: fixed threshold $\tau_k$.}
\label{fig:supp_var_gym}
\vspace{1ex}
\includegraphics[width=0.95\textwidth]{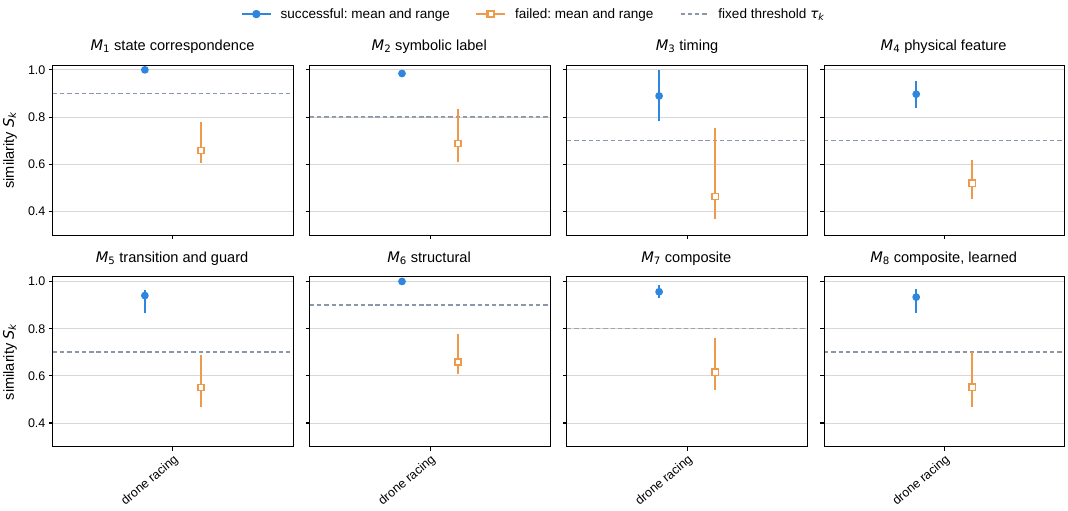}
\caption{Unity: mean (marker) and range (bar) of the similarity of successful (blue) and failed (orange) executions per task for metrics $M_1$--$M_8$; dashed: fixed threshold $\tau_k$.}
\label{fig:supp_var_unity}
\end{figure}

The tables and figures in this appendix are regenerated with the released code.
Table~\ref{tab:supp_class_fixed} gives, for every platform group,
the accuracy, precision, recall, F1 score, and confusion counts of each metric
at its fixed threshold $\tau_k$. Figure~\ref{fig:supp_precision_f1} gives the
precision (Fig.~\ref{fig:supp_precision}) and the F1 score
(Fig.~\ref{fig:supp_f1}) of every metric at all five similarity thresholds
$\tau_k\in\{0.50,0.60,0.70,0.80,0.90\}$ in the format of Fig.~\ref{fig:classification_threshold_trends}; where no execution is predicted successful,
precision is undefined and is shown as 0.00. The confusion counts at every threshold are
in the released results (\texttt{results/paper/classification.csv}).
Figures~\ref{fig:supp_var_real}--\ref{fig:supp_var_unity} show the mean and
range of the scores of successful and failed executions per task of the real
robot, Isaac Sim with classical controllers, MuJoCo, Isaac Lab, Gym-PyBullet-Drones
with PyFlyt, and Unity; in every spread figure, the dashed line is $\tau_k$.

Table~\ref{tab:supp_grid_best} gives, for sensitivity, the best
accuracy of every metric on each platform over the five thresholds; the main text reports the accuracy at the fixed thresholds. On the real robot the
structural metrics reach 0.996 (printed as 1.00 in the table) at $\tau_1=\tau_6=0.90$ and $M_7$
0.98 at $\tau_7=0.70$, a lower threshold than its fixed one because
many composite scores of the teleoperated G1 successes lie between 0.70 and
0.80. In MuJoCo, accuracy peaks at 0.99 ($M_1$ and $M_6$ at
$0.90$, $M_4$ and $M_5$ at $0.70$, $M_7$ at $0.80$), each at its fixed
threshold. On the other simulated platforms the best accuracy of $M_1$, $M_4$,
$M_5$, $M_6$, and $M_7$ lies within 0.01 of its value at the fixed
threshold.

\begin{table}[!tb]
\centering
\caption{Classification of every metric at its fixed threshold
$\tau_k$ (in parentheses) on each platform group. The results at all
thresholds are in the heatmaps (Fig.~\ref{fig:classification_threshold_trends} for accuracy,
Fig.~\ref{fig:supp_precision_f1} for precision and F1) and in the released
results. Best value per column within each platform in bold (ties included).}
\label{tab:supp_class_fixed}
\scriptsize\setlength{\tabcolsep}{5pt}\renewcommand{\arraystretch}{0.95}
\begin{tabular}{llccccrrrrr}
\toprule
\textbf{Platform} & \textbf{Metric ($\tau_k$)} & \textbf{Accuracy} & \textbf{Precision} & \textbf{Recall} & \textbf{F1} & \textbf{TP} & \textbf{TN} & \textbf{FP} & \textbf{FN} & \textbf{N} \\
\midrule
Real robot & $M_{1}$ (0.9) & \textbf{1.00} & \textbf{1.00} & \textbf{0.99} & \textbf{1.00} & 260 & 207 & 0 & 2 & 469 \\
 & $M_{2}$ (0.8) & 0.95 & 0.96 & 0.95 & 0.96 & 250 & 197 & 10 & 12 & 469 \\
 & $M_{3}$ (0.7) & 0.80 & 0.97 & 0.66 & 0.79 & 173 & 202 & 5 & 89 & 469 \\
 & $M_{4}$ (0.7) & 0.84 & 0.98 & 0.73 & 0.83 & 190 & 203 & 4 & 72 & 469 \\
 & $M_{5}$ (0.7) & 0.90 & 0.96 & 0.85 & 0.90 & 223 & 197 & 10 & 39 & 469 \\
 & $M_{6}$ (0.9) & \textbf{1.00} & \textbf{1.00} & \textbf{0.99} & \textbf{1.00} & 260 & 207 & 0 & 2 & 469 \\
 & $M_{7}$ (0.8) & 0.87 & \textbf{1.00} & 0.77 & 0.87 & 201 & 206 & 1 & 61 & 469 \\
 & $M_{8}$ (0.7) & 0.84 & 0.96 & 0.75 & 0.84 & 197 & 199 & 8 & 65 & 469 \\
\midrule
Isaac Sim & $M_{1}$ (0.9) & \textbf{1.00} & \textbf{1.00} & \textbf{1.00} & \textbf{1.00} & 330 & 328 & 1 & 0 & 659 \\
 & $M_{2}$ (0.8) & 0.97 & 0.95 & 0.99 & 0.97 & 327 & 311 & 18 & 3 & 659 \\
 & $M_{3}$ (0.7) & 0.97 & 0.97 & 0.98 & 0.97 & 323 & 319 & 10 & 7 & 659 \\
 & $M_{4}$ (0.7) & \textbf{1.00} & 0.99 & \textbf{1.00} & \textbf{1.00} & 330 & 327 & 2 & 0 & 659 \\
 & $M_{5}$ (0.7) & \textbf{1.00} & \textbf{1.00} & \textbf{1.00} & \textbf{1.00} & 330 & 329 & 0 & 0 & 659 \\
 & $M_{6}$ (0.9) & \textbf{1.00} & \textbf{1.00} & \textbf{1.00} & \textbf{1.00} & 330 & 328 & 1 & 0 & 659 \\
 & $M_{7}$ (0.8) & \textbf{1.00} & \textbf{1.00} & \textbf{1.00} & \textbf{1.00} & 330 & 329 & 0 & 0 & 659 \\
 & $M_{8}$ (0.7) & 0.99 & 0.98 & \textbf{1.00} & 0.99 & 330 & 323 & 6 & 0 & 659 \\
\midrule
MuJoCo & $M_{1}$ (0.9) & \textbf{0.99} & \textbf{1.00} & 0.98 & \textbf{0.99} & 177 & 163 & 0 & 3 & 343 \\
 & $M_{2}$ (0.8) & 0.94 & 0.91 & 0.98 & 0.94 & 176 & 146 & 17 & 4 & 343 \\
 & $M_{3}$ (0.7) & 0.86 & 0.82 & 0.94 & 0.88 & 170 & 126 & 37 & 10 & 343 \\
 & $M_{4}$ (0.7) & \textbf{0.99} & 0.99 & 0.98 & \textbf{0.99} & 177 & 161 & 2 & 3 & 343 \\
 & $M_{5}$ (0.7) & \textbf{0.99} & 0.99 & 0.98 & \textbf{0.99} & 176 & 162 & 1 & 4 & 343 \\
 & $M_{6}$ (0.9) & \textbf{0.99} & \textbf{1.00} & 0.98 & \textbf{0.99} & 177 & 163 & 0 & 3 & 343 \\
 & $M_{7}$ (0.8) & \textbf{0.99} & 0.99 & 0.98 & \textbf{0.99} & 177 & 161 & 2 & 3 & 343 \\
 & $M_{8}$ (0.7) & 0.97 & 0.95 & \textbf{0.99} & 0.97 & 178 & 153 & 10 & 2 & 343 \\
\midrule
Isaac Sim RL (Isaac Lab) & $M_{1}$ (0.9) & \textbf{1.00} & \textbf{1.00} & \textbf{1.00} & \textbf{1.00} & 390 & 388 & 0 & 0 & 778 \\
 & $M_{2}$ (0.8) & 0.95 & 0.98 & 0.93 & 0.95 & 361 & 381 & 7 & 29 & 778 \\
 & $M_{3}$ (0.7) & 0.89 & 0.88 & 0.89 & 0.89 & 349 & 341 & 47 & 41 & 778 \\
 & $M_{4}$ (0.7) & 0.99 & \textbf{1.00} & 0.98 & 0.99 & 382 & 388 & 0 & 8 & 778 \\
 & $M_{5}$ (0.7) & \textbf{1.00} & \textbf{1.00} & \textbf{1.00} & \textbf{1.00} & 390 & 387 & 1 & 0 & 778 \\
 & $M_{6}$ (0.9) & \textbf{1.00} & \textbf{1.00} & \textbf{1.00} & \textbf{1.00} & 390 & 388 & 0 & 0 & 778 \\
 & $M_{7}$ (0.8) & 0.99 & \textbf{1.00} & 0.98 & 0.99 & 384 & 388 & 0 & 6 & 778 \\
 & $M_{8}$ (0.7) & 0.99 & \textbf{1.00} & 0.99 & 0.99 & 386 & 388 & 0 & 4 & 778 \\
\midrule
Gym-PyBullet-Drones and PyFlyt & $M_{1}$ (0.9) & \textbf{1.00} & \textbf{1.00} & \textbf{1.00} & \textbf{1.00} & 180 & 180 & 0 & 0 & 360 \\
 & $M_{2}$ (0.8) & 0.98 & 0.95 & \textbf{1.00} & 0.98 & 180 & 171 & 9 & 0 & 360 \\
 & $M_{3}$ (0.7) & \textbf{1.00} & 0.99 & \textbf{1.00} & \textbf{1.00} & 180 & 179 & 1 & 0 & 360 \\
 & $M_{4}$ (0.7) & \textbf{1.00} & \textbf{1.00} & \textbf{1.00} & \textbf{1.00} & 180 & 180 & 0 & 0 & 360 \\
 & $M_{5}$ (0.7) & \textbf{1.00} & \textbf{1.00} & \textbf{1.00} & \textbf{1.00} & 180 & 180 & 0 & 0 & 360 \\
 & $M_{6}$ (0.9) & \textbf{1.00} & \textbf{1.00} & \textbf{1.00} & \textbf{1.00} & 180 & 180 & 0 & 0 & 360 \\
 & $M_{7}$ (0.8) & \textbf{1.00} & \textbf{1.00} & \textbf{1.00} & \textbf{1.00} & 180 & 180 & 0 & 0 & 360 \\
 & $M_{8}$ (0.7) & \textbf{1.00} & \textbf{1.00} & \textbf{1.00} & \textbf{1.00} & 180 & 180 & 0 & 0 & 360 \\
\midrule
Unity & $M_{1}$ (0.9) & \textbf{1.00} & \textbf{1.00} & \textbf{1.00} & \textbf{1.00} & 30 & 30 & 0 & 0 & 60 \\
 & $M_{2}$ (0.8) & 0.85 & 0.77 & \textbf{1.00} & 0.87 & 30 & 21 & 9 & 0 & 60 \\
 & $M_{3}$ (0.7) & 0.97 & 0.94 & \textbf{1.00} & 0.97 & 30 & 28 & 2 & 0 & 60 \\
 & $M_{4}$ (0.7) & \textbf{1.00} & \textbf{1.00} & \textbf{1.00} & \textbf{1.00} & 30 & 30 & 0 & 0 & 60 \\
 & $M_{5}$ (0.7) & \textbf{1.00} & \textbf{1.00} & \textbf{1.00} & \textbf{1.00} & 30 & 30 & 0 & 0 & 60 \\
 & $M_{6}$ (0.9) & \textbf{1.00} & \textbf{1.00} & \textbf{1.00} & \textbf{1.00} & 30 & 30 & 0 & 0 & 60 \\
 & $M_{7}$ (0.8) & \textbf{1.00} & \textbf{1.00} & \textbf{1.00} & \textbf{1.00} & 30 & 30 & 0 & 0 & 60 \\
 & $M_{8}$ (0.7) & 0.98 & 0.97 & \textbf{1.00} & 0.98 & 30 & 29 & 1 & 0 & 60 \\
\bottomrule
\end{tabular}

\end{table}

\begin{table}[!tb]
\centering
\caption{Best accuracy of each metric on each platform over the
five similarity thresholds (all scenarios); the threshold(s) attaining it are
given in parentheses, and the best metric per platform is in bold.}
\label{tab:supp_grid_best}
\scriptsize\setlength{\tabcolsep}{4pt}
\resizebox{\textwidth}{!}{%
\begin{tabular}{lcccccc}
\toprule
\textbf{Metric} & \textbf{Real robot} & \textbf{Isaac Sim} & \textbf{MuJoCo} & \textbf{Isaac Sim RL (Isaac Lab)} & \textbf{Gym-PyBullet-Drones / PyFlyt} & \textbf{Unity} \\
 & ($N=469$) & ($N=659$) & ($N=343$) & ($N=778$) & ($N=360$) & ($N=60$) \\
\midrule
$M_1$ State correspondence & \textbf{1.00} (0.90) & \textbf{1.00} (0.90) & \textbf{0.99} (0.90) & \textbf{1.00} (0.80--0.90) & \textbf{1.00} (0.90) & \textbf{1.00} (0.80--0.90) \\
$M_2$ Symbolic label & 0.95 (0.80) & 0.97 (0.80) & 0.96 (0.90) & 0.95 (0.80) & \textbf{1.00} (0.90) & \textbf{1.00} (0.90) \\
$M_3$ Timing & 0.84 (0.50) & 0.97 (0.70) & 0.91 (0.80) & 0.90 (0.80) & \textbf{1.00} (0.70) & 0.98 (0.80) \\
$M_4$ Physical feature & 0.91 (0.60) & \textbf{1.00} (0.70) & \textbf{0.99} (0.70) & 0.99 (0.70) & \textbf{1.00} (0.60--0.80) & \textbf{1.00} (0.70--0.80) \\
$M_5$ Transition and guard & 0.94 (0.60) & \textbf{1.00} (0.70) & \textbf{0.99} (0.70) & \textbf{1.00} (0.70) & \textbf{1.00} (0.60--0.80) & \textbf{1.00} (0.70--0.80) \\
$M_6$ Structural & \textbf{1.00} (0.90) & \textbf{1.00} (0.90) & \textbf{0.99} (0.90) & \textbf{1.00} (0.80--0.90) & \textbf{1.00} (0.90) & \textbf{1.00} (0.80--0.90) \\
$M_7$ Composite (fixed weights) & 0.98 (0.70) & \textbf{1.00} (0.80) & \textbf{0.99} (0.80) & 0.99 (0.70) & \textbf{1.00} (0.70--0.90) & \textbf{1.00} (0.80--0.90) \\
$M_8$ Composite (learned weights) & 0.92 (0.60) & 0.99 (0.70) & 0.98 (0.80) & 0.99 (0.70) & \textbf{1.00} (0.60--0.80) & \textbf{1.00} (0.80) \\
\bottomrule
\end{tabular}}
\end{table}

\FloatBarrier
\section{Per-Task Accuracy of Every Metric}
\label{sec:appendix_per_task_per_case_real}
\begin{figure}[!tb]
    \centering
    \subfloat[\textsc{open drawer}: franka panda, ik joint pd; idle $\to$ reach $\to$ grasp $\to$ opening $\to$ opened (10 successful, 10 failed)\label{fig:percase_real_open_drawer}]{%
        \includegraphics[width=0.49\textwidth]{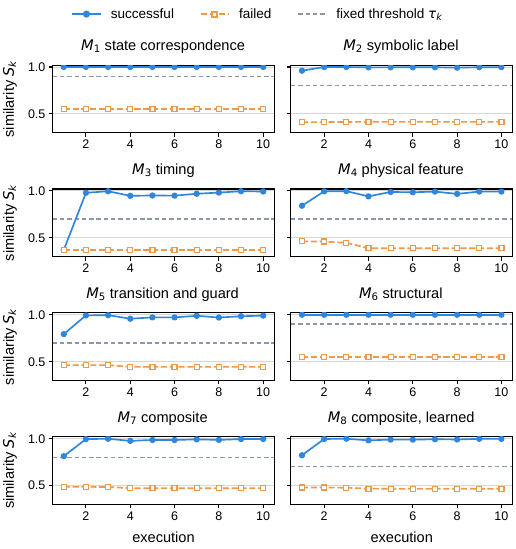}}
    \hfill
    \subfloat[\textsc{microwave door}: franka panda, ik joint pd; idle $\to$ reach $\to$ grasp $\to$ opening $\to$ opened (10 successful, 10 failed)\label{fig:percase_real_open_left_cabinet}]{%
        \includegraphics[width=0.49\textwidth]{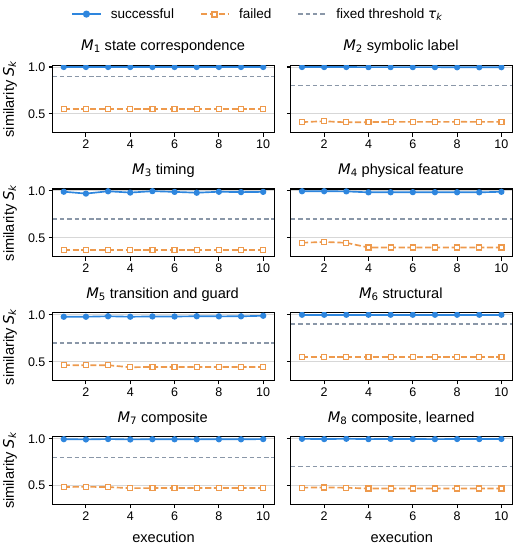}}
    \caption{Per-execution similarity scores (scenario~1) of two real-robot tasks; one panel per metric. The plots of every task are produced by the released code.}
    \label{fig:supp_per_execution_example}
\end{figure}

Regenerated with the released code.
Table~\ref{tab:supp_per_task} gives, for every task, the best
accuracy of each metric over the five similarity thresholds and the threshold
attaining it (in parentheses); every execution is scored against the single
successful reference of its scenario. Figure~\ref{fig:supp_per_execution_example}
shows, for two real-robot tasks, the eight similarity scores $M_1$--$M_8$ of
each execution of scenario~1 against the reference of that scenario
(successful executions blue, failed executions orange, dashed gray: the fixed
threshold $\tau_k$). The per-execution plots of every task are produced by the
released code (\texttt{scripts/17\_paper\_figures.py}, written to
\texttt{results/paper/per\_case/}).

\begin{table}[!tb]
\centering
\caption{Best accuracy of each metric per task over the five
similarity thresholds, with the threshold attaining it in parentheses;
Succ./Fail.: successful and failed executions, references excluded; best
metric per task in bold (ties included).}
\label{tab:supp_per_task}
\scriptsize\setlength{\tabcolsep}{3pt}\renewcommand{\arraystretch}{0.95}
\begin{tabular}{llrrcccccccc}
\toprule
\textbf{Platform} & \textbf{Task} & \textbf{Succ.} & \textbf{Fail.} & $M_{1}$ & $M_{2}$ & $M_{3}$ & $M_{4}$ & $M_{5}$ & $M_{6}$ & $M_{7}$ & $M_{8}$ \\
\midrule
Real & bag picking & 72 & 22 & \textbf{1.00} (.8) & 0.89 (.7) & 0.47 (.5) & 0.97 (.5) & 0.89 (.6) & \textbf{1.00} (.8) & \textbf{1.00} (.7) & 0.90 (.6) \\
 & grasping & 10 & 8 & \textbf{1.00} (.7) & \textbf{1.00} (.7) & \textbf{1.00} (.5) & \textbf{1.00} (.6) & \textbf{1.00} (.6) & \textbf{1.00} (.7) & \textbf{1.00} (.6) & \textbf{1.00} (.6) \\
 & insertion & 30 & 30 & 0.97 (.8) & \textbf{1.00} (.6) & 0.97 (.5) & \textbf{1.00} (.6) & \textbf{1.00} (.6) & 0.97 (.8) & 0.97 (.7) & 0.97 (.7) \\
 & open drawer & 30 & 30 & \textbf{1.00} (.9) & 0.90 (.9) & 0.93 (.6) & 0.97 (.7) & 0.98 (.8) & \textbf{1.00} (.9) & 0.95 (.8) & 0.95 (.8) \\
 & microwave door & 30 & 29 & \textbf{1.00} (.9) & 0.97 (.8) & \textbf{1.00} (.9) & \textbf{1.00} (.8) & \textbf{1.00} (.8) & \textbf{1.00} (.9) & \textbf{1.00} (.8) & \textbf{1.00} (.8) \\
 & reaching & 30 & 30 & \textbf{1.00} (.7) & \textbf{1.00} (.6) & \textbf{1.00} (.8) & \textbf{1.00} (.5) & \textbf{1.00} (.6) & \textbf{1.00} (.7) & \textbf{1.00} (.6) & \textbf{1.00} (.6) \\
 & stacking & 30 & 29 & \textbf{1.00} (.8) & \textbf{1.00} (.6) & 0.83 (.5) & 0.98 (.6) & \textbf{1.00} (.7) & \textbf{1.00} (.8) & \textbf{1.00} (.7) & \textbf{1.00} (.7) \\
 & wiping & 30 & 29 & \textbf{1.00} (.7) & \textbf{1.00} (.5) & \textbf{1.00} (.5) & \textbf{1.00} (.5) & \textbf{1.00} (.5) & \textbf{1.00} (.7) & \textbf{1.00} (.6) & \textbf{1.00} (.6) \\
\midrule
Isaac Sim & amr navigation & 30 & 30 & \textbf{1.00} (.9) & 0.98 (.6) & \textbf{1.00} (.6) & \textbf{1.00} (.6) & \textbf{1.00} (.7) & \textbf{1.00} (.9) & \textbf{1.00} (.7) & \textbf{1.00} (.6) \\
 & box transfer & 30 & 29 & \textbf{1.00} (.8) & \textbf{1.00} (.7) & \textbf{1.00} (.7) & \textbf{1.00} (.7) & \textbf{1.00} (.7) & \textbf{1.00} (.8) & \textbf{1.00} (.7) & \textbf{1.00} (.7) \\
 & drone reaching & 30 & 30 & \textbf{1.00} (.7) & \textbf{1.00} (.6) & \textbf{1.00} (.5) & \textbf{1.00} (.6) & \textbf{1.00} (.6) & \textbf{1.00} (.7) & \textbf{1.00} (.6) & \textbf{1.00} (.5) \\
 & go2 stair climbing & 30 & 30 & \textbf{1.00} (.5) & \textbf{1.00} (.5) & \textbf{1.00} (.5) & \textbf{1.00} (.5) & \textbf{1.00} (.5) & \textbf{1.00} (.5) & \textbf{1.00} (.5) & \textbf{1.00} (.5) \\
 & husky pick place & 30 & 30 & \textbf{1.00} (.7) & \textbf{1.00} (.9) & \textbf{1.00} (.5) & \textbf{1.00} (.6) & \textbf{1.00} (.6) & \textbf{1.00} (.7) & \textbf{1.00} (.7) & \textbf{1.00} (.7) \\
 & insertion & 30 & 30 & \textbf{1.00} (.6) & \textbf{1.00} (.6) & \textbf{1.00} (.5) & \textbf{1.00} (.5) & \textbf{1.00} (.5) & \textbf{1.00} (.6) & \textbf{1.00} (.5) & \textbf{1.00} (.5) \\
 & open drawer & 30 & 30 & \textbf{1.00} (.5) & \textbf{1.00} (.6) & \textbf{1.00} (.5) & \textbf{1.00} (.5) & \textbf{1.00} (.5) & \textbf{1.00} (.5) & \textbf{1.00} (.5) & \textbf{1.00} (.5) \\
 & reaching & 30 & 30 & \textbf{1.00} (.7) & \textbf{1.00} (.6) & \textbf{1.00} (.5) & \textbf{1.00} (.5) & \textbf{1.00} (.5) & \textbf{1.00} (.7) & \textbf{1.00} (.5) & \textbf{1.00} (.5) \\
 & rov navigation & 30 & 30 & 0.98 (.8) & \textbf{1.00} (.8) & 0.97 (.7) & \textbf{1.00} (.5) & \textbf{1.00} (.7) & 0.98 (.8) & \textbf{1.00} (.8) & \textbf{1.00} (.7) \\
 & stacking & 30 & 30 & \textbf{1.00} (.7) & \textbf{1.00} (.7) & 0.97 (.6) & \textbf{1.00} (.6) & \textbf{1.00} (.6) & \textbf{1.00} (.7) & \textbf{1.00} (.6) & \textbf{1.00} (.6) \\
 & stair climb & 30 & 30 & \textbf{1.00} (.8) & 0.90 (.8) & 0.90 (.8) & \textbf{1.00} (.8) & \textbf{1.00} (.7) & \textbf{1.00} (.8) & \textbf{1.00} (.8) & 0.98 (.8) \\
\midrule
MuJoCo & box transfer & 30 & 21 & \textbf{1.00} (.8) & \textbf{1.00} (.8) & \textbf{1.00} (.7) & \textbf{1.00} (.7) & \textbf{1.00} (.7) & \textbf{1.00} (.8) & \textbf{1.00} (.7) & \textbf{1.00} (.7) \\
 & go2 stair climbing & 30 & 26 & \textbf{1.00} (.9) & 0.96 (.7) & 0.95 (.8) & 0.98 (.8) & \textbf{1.00} (.7) & \textbf{1.00} (.9) & 0.98 (.9) & 0.98 (.9) \\
 & insertion & 30 & 30 & \textbf{1.00} (.8) & 0.97 (.7) & 0.95 (.5) & \textbf{1.00} (.7) & \textbf{1.00} (.6) & \textbf{1.00} (.8) & \textbf{1.00} (.7) & \textbf{1.00} (.7) \\
 & reaching & 30 & 27 & \textbf{0.95} (.8) & 0.91 (.8) & 0.89 (.7) & \textbf{0.95} (.7) & 0.93 (.6) & \textbf{0.95} (.8) & \textbf{0.95} (.8) & 0.93 (.8) \\
 & stacking & 30 & 30 & \textbf{1.00} (.9) & \textbf{1.00} (.9) & \textbf{1.00} (.8) & \textbf{1.00} (.7) & \textbf{1.00} (.7) & \textbf{1.00} (.9) & \textbf{1.00} (.8) & \textbf{1.00} (.8) \\
 & stair climb & 30 & 29 & \textbf{1.00} (.8) & \textbf{1.00} (.8) & 0.98 (.8) & \textbf{1.00} (.7) & 0.98 (.7) & \textbf{1.00} (.8) & \textbf{1.00} (.8) & \textbf{1.00} (.7) \\
\midrule
Isaac Lab & department stair climbing & 30 & 30 & \textbf{1.00} (.7) & \textbf{1.00} (.5) & 0.83 (.8) & \textbf{1.00} (.6) & \textbf{1.00} (.5) & \textbf{1.00} (.7) & \textbf{1.00} (.7) & \textbf{1.00} (.6) \\
 & drone disturbance & 30 & 29 & \textbf{1.00} (.7) & 0.98 (.6) & 0.75 (.5) & \textbf{1.00} (.6) & \textbf{1.00} (.6) & \textbf{1.00} (.7) & \textbf{1.00} (.7) & \textbf{1.00} (.6) \\
 & drone landing ppo & 30 & 30 & \textbf{1.00} (.8) & \textbf{1.00} (.5) & \textbf{1.00} (.7) & \textbf{1.00} (.6) & \textbf{1.00} (.6) & \textbf{1.00} (.8) & \textbf{1.00} (.7) & \textbf{1.00} (.6) \\
 & drone landing td3 & 30 & 30 & \textbf{1.00} (.8) & \textbf{1.00} (.6) & \textbf{1.00} (.9) & \textbf{1.00} (.6) & \textbf{1.00} (.7) & \textbf{1.00} (.8) & \textbf{1.00} (.7) & \textbf{1.00} (.6) \\
 & drone reaching & 30 & 30 & \textbf{1.00} (.8) & \textbf{1.00} (.5) & \textbf{1.00} (.8) & \textbf{1.00} (.7) & \textbf{1.00} (.7) & \textbf{1.00} (.8) & \textbf{1.00} (.8) & \textbf{1.00} (.7) \\
 & g1 terrain locomotion & 30 & 30 & \textbf{1.00} (.8) & 0.98 (.5) & 0.82 (.6) & \textbf{1.00} (.7) & 0.98 (.7) & \textbf{1.00} (.8) & \textbf{1.00} (.8) & \textbf{1.00} (.7) \\
 & go2 stair climbing & 30 & 30 & \textbf{1.00} (.8) & \textbf{1.00} (.6) & 0.73 (.8) & \textbf{1.00} (.6) & \textbf{1.00} (.7) & \textbf{1.00} (.8) & \textbf{1.00} (.7) & \textbf{1.00} (.7) \\
 & husky franka mars & 30 & 30 & \textbf{1.00} (.7) & \textbf{1.00} (.9) & \textbf{1.00} (.8) & \textbf{1.00} (.6) & \textbf{1.00} (.6) & \textbf{1.00} (.7) & \textbf{1.00} (.7) & \textbf{1.00} (.7) \\
 & husky pick place & 30 & 29 & \textbf{1.00} (.7) & \textbf{1.00} (.9) & \textbf{1.00} (.7) & \textbf{1.00} (.6) & \textbf{1.00} (.6) & \textbf{1.00} (.7) & \textbf{1.00} (.7) & \textbf{1.00} (.7) \\
 & open drawer & 30 & 30 & \textbf{1.00} (.8) & \textbf{1.00} (.7) & \textbf{1.00} (.6) & \textbf{1.00} (.7) & \textbf{1.00} (.7) & \textbf{1.00} (.8) & \textbf{1.00} (.7) & \textbf{1.00} (.7) \\
 & reaching & 30 & 30 & \textbf{1.00} (.7) & \textbf{1.00} (.7) & \textbf{1.00} (.5) & \textbf{1.00} (.5) & \textbf{1.00} (.5) & \textbf{1.00} (.7) & \textbf{1.00} (.6) & \textbf{1.00} (.5) \\
 & rov navigation td3 & 30 & 30 & \textbf{1.00} (.8) & 0.97 (.8) & 0.85 (.7) & \textbf{1.00} (.5) & \textbf{1.00} (.6) & \textbf{1.00} (.8) & \textbf{1.00} (.7) & \textbf{1.00} (.6) \\
 & stair climb & 30 & 30 & \textbf{1.00} (.8) & \textbf{1.00} (.5) & 0.97 (.9) & \textbf{1.00} (.7) & \textbf{1.00} (.7) & \textbf{1.00} (.8) & \textbf{1.00} (.8) & \textbf{1.00} (.7) \\
\midrule
Gym-PyBullet-Drones & drone landing ppo & 30 & 30 & \textbf{1.00} (.9) & \textbf{1.00} (.9) & \textbf{1.00} (.6) & \textbf{1.00} (.6) & \textbf{1.00} (.6) & \textbf{1.00} (.9) & \textbf{1.00} (.7) & \textbf{1.00} (.6) \\
 & drone landing td3 & 30 & 30 & \textbf{1.00} (.9) & \textbf{1.00} (.9) & \textbf{1.00} (.6) & \textbf{1.00} (.6) & \textbf{1.00} (.6) & \textbf{1.00} (.9) & \textbf{1.00} (.7) & \textbf{1.00} (.6) \\
 & drone pid & 30 & 30 & \textbf{1.00} (.7) & \textbf{1.00} (.8) & \textbf{1.00} (.5) & \textbf{1.00} (.6) & \textbf{1.00} (.6) & \textbf{1.00} (.7) & \textbf{1.00} (.6) & \textbf{1.00} (.6) \\
 & drone rl & 30 & 30 & \textbf{1.00} (.7) & \textbf{1.00} (.8) & \textbf{1.00} (.5) & \textbf{1.00} (.6) & \textbf{1.00} (.6) & \textbf{1.00} (.7) & \textbf{1.00} (.6) & \textbf{1.00} (.6) \\
\midrule
PyFlyt & pyflyt fixedwing rl & 30 & 30 & \textbf{1.00} (.7) & \textbf{1.00} (.8) & \textbf{1.00} (.6) & \textbf{1.00} (.5) & \textbf{1.00} (.5) & \textbf{1.00} (.7) & \textbf{1.00} (.6) & \textbf{1.00} (.5) \\
 & pyflyt quadx rl & 30 & 30 & \textbf{1.00} (.7) & \textbf{1.00} (.8) & 0.98 (.7) & \textbf{1.00} (.5) & \textbf{1.00} (.5) & \textbf{1.00} (.7) & \textbf{1.00} (.6) & \textbf{1.00} (.5) \\
\midrule
Unity & drone racing & 30 & 30 & \textbf{1.00} (.8) & \textbf{1.00} (.9) & 0.98 (.8) & \textbf{1.00} (.7) & \textbf{1.00} (.7) & \textbf{1.00} (.8) & \textbf{1.00} (.8) & \textbf{1.00} (.8) \\
\bottomrule
\end{tabular}

\end{table}

\FloatBarrier
\section{Controller Invariance: PPO Against TD3, PID Against Learned Policies}
\label{sec:appendix_bluerov_controllers}
Regenerated with the released code.
Table~\ref{tab:supp_controllers} compares the reference automata of the same task under two controllers and verifies the executions of controller B against the reference of controller A, with A's task specification and the fixed thresholds: drone landing with PPO against TD3 in Gym-PyBullet-Drones and in Isaac Lab, drone reaching with the DSL-PID cascade against a PPO policy in Gym-PyBullet-Drones, and BlueROV2 navigation with the cascaded PID controller against the TD3 policy (means over the three scenarios). Table~\ref{tab:bluerov_controller_comparison} lists the BlueROV2 pair per scenario.

\begin{table}[!htb]
\centering
\caption{Controller pairs: similarity between the references of controllers A and B ($M_6$ structure, $M_3$ timing, $M_4$ physical features, $M_7$ composite) and accuracy at the fixed thresholds when the executions of B are verified against the reference of A or against their own reference B; means over the three scenarios.}
\label{tab:supp_controllers}
\footnotesize
\begin{tabular}{lccccccc}
\toprule
 & \multicolumn{4}{c}{\textbf{Similarity of the references}} & \multicolumn{3}{c}{\textbf{Verification accuracy, executions of B}} \\
\cmidrule(lr){2-5}\cmidrule(lr){6-8}
\textbf{Controllers A vs B} & $M_6$ & $M_3$ & $M_4$ & $M_7$ & $M_6$, ref.\ A & $M_7$, ref.\ A & $M_7$, ref.\ B \\
\midrule
landing: PPO vs TD3 (Gym-PyBullet-Drones) & 1.00 & 0.92 & 0.97 & 0.98 & 1.00 & 1.00 & 1.00 \\
landing: PPO vs TD3 (Isaac Lab) & 1.00 & 0.43 & 0.61 & 0.76 & 1.00 & 0.50 & 1.00 \\
reaching: PID vs PPO (Gym-PyBullet-Drones) & 1.00 & 0.78 & 0.94 & 0.95 & 1.00 & 1.00 & 1.00 \\
ROV: PID (Isaac Sim) vs TD3 (Isaac Lab) & 1.00 & 0.51 & 0.66 & 0.78 & 0.98 & 0.67 & 1.00 \\
\bottomrule
\end{tabular}

\end{table}

\begin{table}[!htb]
\centering
\caption{BlueROV2 navigation, cascaded PID against TD3, per scenario: similarity between the two reference automata ($M_1$--$M_7$) and accuracy of verifying the TD3 executions against the PID reference at the fixed thresholds of $M_1$ and $M_7$.}
\label{tab:bluerov_controller_comparison}
\footnotesize
\begin{tabular}{lccccccccc}
\toprule
\textbf{Pair} & $M_1$ & $M_2$ & $M_3$ & $M_4$ & $M_5$ & $M_6$ & $M_7$ & Acc.\ $M_1$ & Acc.\ $M_7$ \\
\midrule
S01 PID--TD3 & 1.00 & 0.72 & 0.42 & 0.52 & 0.68 & 1.00 & 0.72 & 0.95 & 0.50 \\
S02 PID--TD3 & 1.00 & 0.81 & 0.38 & 0.58 & 0.67 & 1.00 & 0.73 & 1.00 & 0.50 \\
S03 PID--TD3 & 1.00 & 0.86 & 0.74 & 0.89 & 0.84 & 1.00 & 0.90 & 1.00 & 1.00 \\
\bottomrule
\end{tabular}
\end{table}

\FloatBarrier
\section{Similarity Between Task References}
\label{sec:appendix_task_similarity}
\begin{figure}[!tb]
    \centering
    \includegraphics[width=\textwidth]{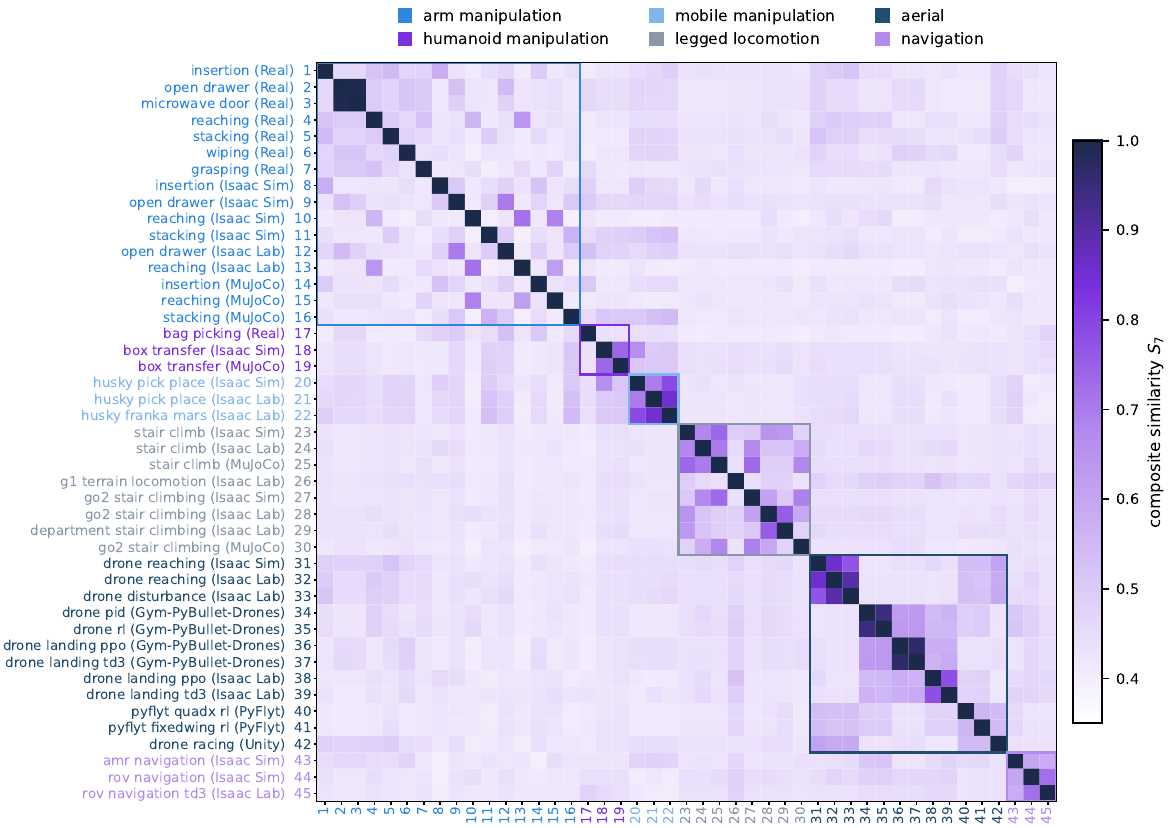}
    \caption{Composite similarity $S_7$ between all 45 task references, grouped and colored by task family; columns are numbered as the rows.}
    \label{fig:supp_cross_task}
\end{figure}

Regenerated with the released code. Figure~\ref{fig:supp_cross_task} gives the composite similarity $S_7$ between the scenario-1 references of all 45 tasks, grouped and colored by task family. References of the same task on two platforms, with two embodiments, or under two controllers are compared under the task specification of the first; references of different tasks are compared as built, each with its own specification; the two directions are averaged. The task numbers are those of Fig.~\ref{fig:cross_task_results}.

\FloatBarrier
\section{Task Overview}
\label{sec:appendix_task_table}
Generated from the released dataset and task specifications. Tables~\ref{tab:supp_tasks} and~\ref{tab:supp_tasks_b} list every task with its robot, controller, tracked frame, recorded signal groups, the phases of the scenario-1 reference automaton, and the number of scenarios and of successful and failed executions (references excluded).

\begin{table}[!p]
\centering
\scriptsize\setlength{\tabcolsep}{2pt}\renewcommand{\arraystretch}{0.9}
\setlength{\aboverulesep}{0.2ex}\setlength{\belowrulesep}{0.2ex}
\caption{Tasks of the study: real robot, Isaac Sim (classical controllers), and MuJoCo.}
\label{tab:supp_tasks}
\begin{tabular}{>{\raggedright\arraybackslash}p{1.3cm}>{\raggedright\arraybackslash}p{2.2cm}>{\raggedright\arraybackslash}p{2.0cm}>{\raggedright\arraybackslash}p{2.4cm}c>{\raggedright\arraybackslash}p{1.9cm}>{\raggedright\arraybackslash}p{4.3cm}rrr}
\toprule
\textbf{Platform} & \textbf{Task} & \textbf{Robot} & \textbf{Controller} & \textbf{Frame} & \textbf{Signals} & \textbf{Phases of the reference} & \textbf{Sc.} & \textbf{Succ.} & \textbf{Fail.} \\
\midrule
Real & bag picking & unitree g1 + dex3 & teleoperation gear sonic & ee & joints, hand & approach $\to$ grasp & 1 & 72 & 22 \\
 & grasping & franka panda + allegro hand & ik joint pd & ee & orientation, joints, hand, tactile & home $\to$ reach $\to$ grasp $\to$ lift & 1 & 10 & 8 \\
 & insertion & franka panda & ik joint pd & ee & orientation, force, torque, joints & idle $\to$ transfer $\to$ insert $\to$ seated & 3 & 30 & 30 \\
 & microwave door & franka panda & ik joint pd & ee & orientation, force, torque, joints & idle $\to$ reach $\to$ grasp $\to$ opening $\to$ opened & 3 & 30 & 29 \\
 & open drawer & franka panda & ik joint pd & ee & orientation, force, torque, joints & idle $\to$ reach $\to$ grasp $\to$ opening $\to$ opened & 3 & 30 & 30 \\
 & reaching & franka panda & ik joint pd & ee & orientation, force, torque, joints & idle $\to$ reach $\to$ near goal $\to$ at goal & 3 & 30 & 30 \\
 & stacking & franka panda & ik joint pd & ee & orientation, force, torque, joints & idle $\to$ transfer $\to$ place $\to$ stacked & 3 & 30 & 29 \\
 & wiping & franka panda & ik joint pd & ee & orientation, force, torque, joints & idle $\to$ descend $\to$ wipe $\to$ retract $\to$ done & 3 & 30 & 29 \\
\midrule
Isaac Sim & amr navigation & amr diff drive & pose feedback diff drive & base & orientation, joints & idle $\to$ transit $\to$ midcourse $\to$ approach $\to$ arrive & 3 & 30 & 30 \\
 & box transfer & unitree g1 & diff ik joint pd & base & orientation, object, joints & stand $\to$ grasp $\to$ carry $\to$ place & 3 & 30 & 29 \\
 & drone reaching & quadrotor & cascaded pd & base & orientation & idle $\to$ depart $\to$ transit $\to$ hover at goal & 3 & 30 & 30 \\
 & go2 stair climbing & unitree go2 & analytic leg ik joint pd & base & orientation, joints & walk $\to$ stair 1 $\to$ stair 2 $\to$ top & 3 & 30 & 30 \\
 & husky pick place & husky + franka panda & wheel pose feedback+lula ik joint pd & ee & orientation, object, joints & idle $\to$ approach $\to$ carry $\to$ place $\to$ retreat & 3 & 30 & 30 \\
 & insertion & franka panda & lula ik joint pd & ee & orientation, force, torque, joints & approach $\to$ insert $\to$ seated & 3 & 30 & 30 \\
 & open drawer & franka panda & lula ik joint pd & ee & orientation, force, torque, joints & approach $\to$ grasp $\to$ pull $\to$ opened & 3 & 30 & 30 \\
 & reaching & franka panda & lula ik joint pd & ee & orientation, joints & reach $\to$ at goal & 3 & 30 & 30 \\
 & rov navigation & bluerov2 heavy & cascaded pid & base & orientation & transit $\to$ midcourse $\to$ approach $\to$ arrive & 3 & 30 & 30 \\
 & stacking & franka panda & lula ik joint pd & ee & orientation, joints & approach $\to$ grasp $\to$ carry $\to$ above stack $\to$ place $\to$ retreat & 3 & 30 & 30 \\
 & stair climb & unitree g1 & analytic leg ik joint pd & base & orientation, joints & lower third $\to$ middle third $\to$ upper third $\to$ top & 3 & 30 & 30 \\
\midrule
MuJoCo & box transfer & unitree g1 & whole body impedance & base & orientation, object, joints & stand $\to$ grasp $\to$ carry $\to$ place & 3 & 30 & 21 \\
 & go2 stair climbing & unitree go2 & quadruped impedance & base & orientation, joints & walk $\to$ stair 1 $\to$ stair 2 $\to$ stair 3 $\to$ top & 3 & 30 & 26 \\
 & insertion & kuka & cartesian force impedance & ee & orientation, force, torque, joints & approach $\to$ insert $\to$ seated & 3 & 30 & 30 \\
 & reaching & kuka & joint waypoint pd & ee & orientation, force, torque, joints & reach $\to$ at goal $\to$ hold & 3 & 30 & 27 \\
 & stacking & kuka & joint waypoint pd & ee & orientation, force, torque, joints & approach $\to$ grasp $\to$ carry $\to$ place $\to$ release $\to$ retreat & 3 & 30 & 30 \\
 & stair climb & unitree g1 & whole body impedance & base & orientation, joints & walk $\to$ stair 1 $\to$ stair 2 $\to$ top & 3 & 30 & 29 \\
\bottomrule
\end{tabular}

\end{table}

\begin{table}[!p]
\centering
\scriptsize\setlength{\tabcolsep}{2pt}\renewcommand{\arraystretch}{0.9}
\setlength{\aboverulesep}{0.2ex}\setlength{\belowrulesep}{0.2ex}
\caption{Tasks of the study (continued): Isaac Lab (learned policies), Gym-PyBullet-Drones, PyFlyt, and Unity.}
\label{tab:supp_tasks_b}
\begin{tabular}{>{\raggedright\arraybackslash}p{1.3cm}>{\raggedright\arraybackslash}p{2.2cm}>{\raggedright\arraybackslash}p{2.0cm}>{\raggedright\arraybackslash}p{2.4cm}c>{\raggedright\arraybackslash}p{1.9cm}>{\raggedright\arraybackslash}p{4.3cm}rrr}
\toprule
\textbf{Platform} & \textbf{Task} & \textbf{Robot} & \textbf{Controller} & \textbf{Frame} & \textbf{Signals} & \textbf{Phases of the reference} & \textbf{Sc.} & \textbf{Succ.} & \textbf{Fail.} \\
\midrule
Isaac Lab & department stair climbing & unitree go2 & ppo & base & orientation, joints & lower third $\to$ middle third $\to$ upper third $\to$ top & 3 & 30 & 30 \\
 & drone disturbance & quadrotor & rl policy & base & orientation & idle $\to$ depart $\to$ transit $\to$ hover at goal & 3 & 30 & 29 \\
 & drone landing ppo & quadrotor & ppo & base & orientation & descend $\to$ final approach $\to$ arrive & 3 & 30 & 30 \\
 & drone landing td3 & quadrotor & td3 & base & orientation & descend $\to$ final approach $\to$ arrive & 3 & 30 & 30 \\
 & drone reaching & quadrotor & rl policy & base & orientation & idle $\to$ depart $\to$ transit $\to$ hover at goal & 3 & 30 & 30 \\
 & g1 terrain locomotion & unitree g1 & rl policy & base & orientation, joints & first third $\to$ middle third $\to$ last third $\to$ arrive & 3 & 30 & 30 \\
 & go2 stair climbing & unitree go2 & ppo & base & orientation, joints & lower third $\to$ middle third $\to$ upper third $\to$ top & 3 & 30 & 30 \\
 & husky franka mars & husky + franka panda & rl policy+ik & ee & orientation, object, joints & idle $\to$ approach $\to$ carry $\to$ place $\to$ retreat & 3 & 30 & 30 \\
 & husky pick place & husky + franka panda & rl policy+ik & ee & orientation, object, joints & idle $\to$ approach $\to$ carry $\to$ place $\to$ retreat & 3 & 30 & 29 \\
 & open drawer & franka panda & rl policy+lula ik & ee & orientation, force, torque, joints & approach $\to$ grasp $\to$ pull $\to$ opened & 3 & 30 & 30 \\
 & reaching & franka panda & rl policy+lula ik & ee & orientation, joints & reach $\to$ at goal & 3 & 30 & 30 \\
 & rov navigation td3 & bluerov2 heavy & td3 & base & orientation & transit $\to$ midcourse $\to$ approach $\to$ arrive & 3 & 30 & 30 \\
 & stair climb & unitree g1 & rl policy & base & orientation, joints & walk $\to$ stair 1 $\to$ stair 2 $\to$ top & 3 & 30 & 30 \\
\midrule
Gym-PyBullet-Drones & drone landing ppo & crazyflie cf2x & ppo+dsl pid & base & orientation & hover $\to$ descend $\to$ final approach $\to$ arrive $\to$ touchdown & 3 & 30 & 30 \\
 & drone landing td3 & crazyflie cf2x & td3+dsl pid & base & orientation & hover $\to$ descend $\to$ final approach $\to$ arrive $\to$ touchdown & 3 & 30 & 30 \\
 & drone pid & crazyflie cf2x & dsl pid & base & orientation & hover $\to$ transit $\to$ final approach $\to$ arrive & 3 & 30 & 30 \\
 & drone rl & crazyflie cf2x & ppo+dsl pid & base & orientation & hover $\to$ transit $\to$ final approach $\to$ arrive & 3 & 30 & 30 \\
\midrule
PyFlyt & pyflyt fixedwing rl & pyflyt fixedwing & ppo & base & orientation & depart $\to$ transit $\to$ arrive & 3 & 30 & 30 \\
 & pyflyt quadx rl & pyflyt quadx & ppo & base & orientation & depart $\to$ transit $\to$ arrive & 3 & 30 & 30 \\
\midrule
Unity & drone racing & quadrotor & ppo & base & orientation & idle $\to$ depart $\to$ transit $\to$ finish & 3 & 30 & 30 \\
\midrule
\multicolumn{7}{l}{\textbf{Total}: 45 tasks} & 131 & 1372 & 1297 \\
\bottomrule
\end{tabular}

\end{table}

\FloatBarrier
\section{Task Specifications}
\label{sec:appendix_task_spec}
Table~\ref{tab:supp_task_spec} lists the 45 task
specifications $\Theta_i$, one per task, with the number of phase labels
(including the initial phase),
whether an ordered template fixes the phase order, and the number of numeric
constants (detection thresholds, timing tolerances $\rho$ and $\delta_{\min}$,
timing-relevance weights, and feature and guard scales and weights; median
26, range 18--32). The specifications were
set from the references of all three scenarios of a task and the
labeled executions of its first scenario; the G1 bag-picking and grasping
specifications, whose tasks have a single scenario, were set with all their
executions visible. One detector serves every task; a specification only
sets the signal, the threshold, and the hold time of each event.

\begin{table}[!htb]
\centering
\caption{Task specifications: number of phase labels, ordered
template, and number of numeric constants.}
\label{tab:supp_task_spec}
\scriptsize\setlength{\tabcolsep}{4pt}\renewcommand{\arraystretch}{0.9}
\begin{tabular}{lccc}
\toprule
\textbf{Task specification} & \textbf{Phases} & \textbf{Ordered template} & \textbf{Numeric constants} \\
\midrule
g1\_trash\_pick & 3 & no & 18 \\
grasping & 4 & yes & 21 \\
gym\_pybullet\_drones\_\_drone\_landing\_ppo & 7 & no & 26 \\
gym\_pybullet\_drones\_\_drone\_landing\_td3 & 7 & no & 26 \\
gym\_pybullet\_drones\_\_drone\_pid & 7 & no & 26 \\
gym\_pybullet\_drones\_\_drone\_rl & 7 & no & 26 \\
isaac\_lab\_\_department\_stair\_climbing & 5 & no & 28 \\
isaac\_lab\_\_drone\_disturbance & 6 & no & 24 \\
isaac\_lab\_\_drone\_landing\_ppo & 5 & no & 22 \\
isaac\_lab\_\_drone\_landing\_td3 & 4 & no & 19 \\
isaac\_lab\_\_drone\_reaching & 6 & no & 24 \\
isaac\_lab\_\_g1\_terrain\_locomotion & 5 & no & 28 \\
isaac\_lab\_\_go2\_stiar\_climbing & 5 & no & 28 \\
isaac\_lab\_\_husky\_franka\_mars & 5 & yes & 28 \\
isaac\_lab\_\_husky\_pick\_place & 5 & yes & 28 \\
isaac\_lab\_\_open\_drawer & 4 & yes & 28 \\
isaac\_lab\_\_reaching & 3 & yes & 21 \\
isaac\_lab\_\_rov\_navigation\_td3 & 4 & yes & 24 \\
isaac\_lab\_\_stair\_climb & 5 & no & 28 \\
isaac\_sim\_\_amr\_navigation & 6 & yes & 28 \\
isaac\_sim\_\_box\_transfer & 4 & yes & 24 \\
isaac\_sim\_\_drone\_reaching & 6 & no & 24 \\
isaac\_sim\_\_go2\_stair\_climb & 5 & no & 28 \\
isaac\_sim\_\_husky\_pick\_place & 5 & yes & 28 \\
isaac\_sim\_\_insertion & 3 & yes & 27 \\
isaac\_sim\_\_open\_drawer & 4 & yes & 28 \\
isaac\_sim\_\_reaching & 4 & yes & 24 \\
isaac\_sim\_\_rov\_navigation & 5 & yes & 27 \\
isaac\_sim\_\_stacking & 6 & yes & 26 \\
isaac\_sim\_\_stair\_climb & 5 & no & 28 \\
mujoco\_\_box\_transfer & 4 & yes & 23 \\
mujoco\_\_go2\_stair\_climb & 6 & no & 30 \\
mujoco\_\_insertion & 5 & no & 32 \\
mujoco\_\_reaching & 5 & yes & 31 \\
mujoco\_\_stacking & 6 & yes & 31 \\
mujoco\_\_stair\_climb & 5 & no & 28 \\
pyflyt\_\_pyflyt\_fixedwing\_rl & 5 & no & 21 \\
pyflyt\_\_pyflyt\_quadx\_rl & 5 & no & 21 \\
real\_\_insertion & 4 & yes & 25 \\
real\_\_open\_drawer & 5 & yes & 28 \\
real\_\_open\_left\_cabinet & 5 & yes & 28 \\
real\_\_reaching & 4 & yes & 24 \\
real\_\_stacking & 4 & yes & 26 \\
real\_\_wiping & 5 & yes & 28 \\
unity\_\_drone\_racing & 6 & no & 24 \\
\bottomrule
\end{tabular}

\end{table}

\FloatBarrier

\end{document}